%% file: main.tex
\RequirePackage{fix-cm}
\documentclass[10pt,twocolumn,letterpaper]{article}

\usepackage{cvpr}
\input{preamble}

\definecolor{cvprblue}{rgb}{0.21,0.49,0.74}
\usepackage[pagebackref,breaklinks,colorlinks,allcolors=cvprblue]{hyperref}

\def\confName{CVPR}
\def\confYear{2027}

\title{Beyond Decodability: Visual-JEV for Auditing Frozen Multimodal Decisions}

\author{
Zhijie Zhu \qquad
Youshan Zhang%
\thanks{Corresponding author: Youshan Zhang
(\texttt{youshan\_zhang@chzu.edu.cn}).
This research was supported by the Research Projects of
Anhui Province Education Department
(Grant No.~2025AHGXZK20009) and Chuzhou University
(Grant No.~2025qd36).}\\
Chuzhou University, Chuzhou, China\\
{\ttfamily\small
2026120210@mail.chzu.edu.cn \qquad
youshan\_zhang@chzu.edu.cn}
}

\begin{document}

\maketitle

\input{sec/0_abstract}
\input{sec/1_intro}
\input{sec/2_method}
\input{sec/3_experiments}
\input{sec/4_discussion}
\input{sec/4_conclusion}


\input{sec/llm_usage}

{
\small
\bibliographystyle{ieeenat_fullname}
\bibliography{main}
}

\clearpage

\appendix
\setcounter{page}{1}
\renewcommand{\thepage}{S\arabic{page}}

\maketitlesupplementary

\setcounter{table}{0}
\renewcommand{\thetable}{A\arabic{table}}

\setcounter{figure}{0}
\renewcommand{\thefigure}{A\arabic{figure}}

\input{sec/5_appendix}

\end{document}

%% file: preamble.tex
\usepackage{amsmath,amssymb,booktabs,graphicx,microtype}
\usepackage{placeins}
\usepackage{iftex}
\ifXeTeX
 \usepackage{fontspec}
\fi

\newcommand{\LN}{\operatorname{LN}}
\newcommand{\CE}{\operatorname{CE}}
\newcommand{\KL}{\operatorname{KL}}

%% file: sec/0_abstract.tex
\begin{abstract}
\frenchspacing
Visual-JEV is a framework for transferring external visual representations into frozen decision models and auditing the resulting judgments. A trainable interface maps encoder features into the image slots of an Open-JEV receiver while preserving its backbone, LoRA, and candidate-scoring head. This design accommodates different visual encoders and produces candidate decisions without autoregressive answer decoding. To evaluate transferability, we combine complete-split benchmarks with fixed-weight spatial interventions, validation-controlled probes, and label-changing image pairs. Comparative experiments on multiple visual question-answering benchmarks demonstrate an average relative accuracy improvement of 40.31\% across four encoders over their original models' outputs. On the full matched timing benchmark, Visual-JEV achieves an 11.61× speedup in mean end-to-end latency over explicit rationale generation. Controlled experiments further show that preserving spatial correspondence improves visual transfer, while successful decisions also depend on how the frozen receiver uses the transferred evidence. Our study provides an experimental basis for diagnosing transfer failures and evaluating visual interfaces for frozen decision models. Source code is available at~\url{https://github.com/staryzj/jev_visual}.
\end{abstract}

%% file: sec/1_intro.tex
\section{Introduction}
Large language models and AI assistants are widely used for information retrieval, content creation, and complex problem solving. However, solving challenging reasoning tasks often involves generating substantial numbers of tokens, increasing computational demands and response latency. For example, Qwen3-VL-4B-Thinking generates an average of approximately 2,844 response tokens per example on MathVista-testmini~\cite{ma2026s}, illustrating the considerable generation overhead associated with extended reasoning.

Autoregressive decoders generate outputs one token at a time, conditioning each prediction on previously generated tokens~\cite{vaswani2017attention}. KV cache reduces repeated computation while leaving attention and memory-access costs~\cite{shi2026multi,hong2024flashdecoding++}. Long contexts can also make relevant evidence harder to use~\cite{liu2024lost}. JEV instead marks structured choices without generating a reasoning trace~\cite{deusser2026evaluating,tang2026typed}, an approach studied in reranking and as a readout for truncated reasoning~\cite{lyu2026decision,wang2026truncated}. Vision--language models provide strong representations for image-grounded tasks~\cite{li2024llava,wang2025internvl3,bai2025qwen3}. Their tokens encode model-specific patch layouts and feature scales. Existing generative interfaces retain the token and latency costs of answer generation. Transferring visual tokens to a frozen decision scorer requires spatial and feature compatibility beyond matching token counts and embedding dimensions.

In this work, we develop Visual-JEV to transfer external visual representations into a frozen Open-JEV decision model. Our interface separates spatial resampling from channel adaptation, aligning image regions and feature scales with the receiver's visual input. Native feature targets and configured decision supervision fit the interface while preserving the released backbone, LoRA, and scoring head. The receiver combines visual evidence with questions and candidates to select an answer without autoregressive decoding (Figs.~\ref{fig:architecture} and~\ref{fig:learning-mechanism}).

Our experiments identify spatial correspondence as a practical transfer requirement and distinguish recoverable visual information from evidence used in decisions. These findings guide interface construction and failure diagnosis. Complete-split comparisons demonstrate accuracy gains over source outputs and matched-question latency savings over explicit rationale generation.

Our contributions can be summarized as follows.

\begin{itemize}[leftmargin=*,nosep]
\item We develop Visual-JEV, a framework for connecting heterogeneous visual encoders to a frozen decision model. It extends perception while retaining the receiving decision mechanism, providing a controlled setting for studying visual transfer.

\item We establish practical guidelines for spatially compatible transfer. Fixed-weight experiments show the importance of inspecting padding and grid correspondence, while comparisons with cropped two-dimensional resampling identify when additional coordinate detail provides limited benefit.

\item We provide an intervention-based protocol for diagnosing transfer failures. Geometry-controlled probes and label-changing visual interventions distinguish feature decodability, score sensitivity, and correct answer revision, guiding separate evaluations of available visual information and its downstream use.

\item We characterize the accuracy--latency trade-off of visual decision scoring and report output-token counts separately, providing evidence for readout selection and demonstrating an $11.61\times$ mean speedup over explicit rationale generation.
\end{itemize}

\section{Related Work}
\subsection{Visual Interfaces for Frozen Models}
Vision--language systems differ in where they connect visual features to language computation. Flamingo resamples variable-length vision features and introduces gated cross-attention into a frozen language model. Its ablation compares where the new layers read the visual stream~\cite{alayrac2022flamingo}. BLIP-2 trains a query transformer between frozen vision and language backbones and evaluates the resulting interface on zero-shot visual question answering and image-to-text generation~\cite{li2023blip}. LLaVA instead learns a visual projection followed by multimodal instruction tuning~\cite{liu2023visual}. LLaVA Steering reaches comparable visual-task performance to LoRA with fewer trainable parameters~\cite{bi2025llava}. These comparisons isolate aspects of adaptation cost.

Visual-JEV uses the input slots of an existing multimodal decision receiver. The external interface supplies embeddings at those slots, while the receiver's backbone, released LoRA, and scalar head remain fixed. This setup gives two references for a successful transfer. We compared each source model's output to measure the utility of the resulting system. 

\subsection{Spatial Correspondence and Visual Evidence}
Visual token sequences carry the spatial assumptions of the model that produced them. LLaVA-OneVision uses an any-resolution image representation to handle detail across visual scenarios~\cite{li2024llava}. Qwen3-VL combines spatially structured positional encoding with features from multiple vision layers~\cite{bai2025qwen3}. Transferring features between them also requires us to know which source regions contribute to the receiver's slots. We trace those contributions, compare 1D and 2D resampling, and intervene on slot placement with the feature vectors and marking weights need fixed. The resulting changes in candidate scores test how geometric errors affect decisions.

Evaluation also needs to establish when a prediction depends on the image. VQA v2 constructs complementary images that give different answers to the same question and shows that ordinary VQA accuracy can reward language priors~\cite{goyal2017making}. Vision head and layer interventions trace how vision reaches text states in existing multimodal models~\cite{bi2025unveiling,kaduri2025s}. Causal tracing also localizes object representations and tests their role in hallucination~\cite{li2026causal}. Our interventions instead audit the interface between a substituted encoder and a fixed receiver, where recoverable evidence in the source and preserved decisions downstream are separate outcomes. Our image-pair evaluation holds the question and candidate order fixed. Changed-label pairs test correct answer revision, while same-label pairs test consistency when visual details vary. These outcome checks complement the slot-level audit by testing whether the receiver acts on the evidence carried by the interface.

\subsection{Decision Readouts and Inference Cost}
A constrained choice can be obtained directly from candidate scores or after generating text. Wang et al.\ evaluate JEV as a reader of truncated reasoning traces across multiple language-model reasoners and benchmarks~\cite{wang2026truncated}. Yu and Yao's \emph{JEV} model adapts a vision--language backbone, shares an image prefix across questions, and reads options from its language-model head~\cite{yu2026visual}. Our study instead changes the source of the image embeddings in the 9B and 27B JEV models, then audits how that substitution affects individual decisions. FastVLM studies another source of cost, showing how vision encoding and visual token counts affect accuracy and time to first token~\cite{vasu2025fastvlm}. These experiments measure different workloads and stages of inference.

Our timing starts with the image and ends when the final option is available for one question. We compare short answers, explicit rationale generation, and direct candidate scoring on the same questions. The released scorer performs one forward pass per candidate, so its inference cost includes repeated input processing even with zero generated answer tokens. Reporting generated tokens, cumulative input positions, and stage times separately distinguishes the work removed by direct scoring from the work that remains. Conditioning on questions that both systems answer correctly provides a complementary comparison at matched successful decisions.

%% file: sec/2_method.tex
\begin{figure*}[t]
\centering
\includegraphics[width=\textwidth]{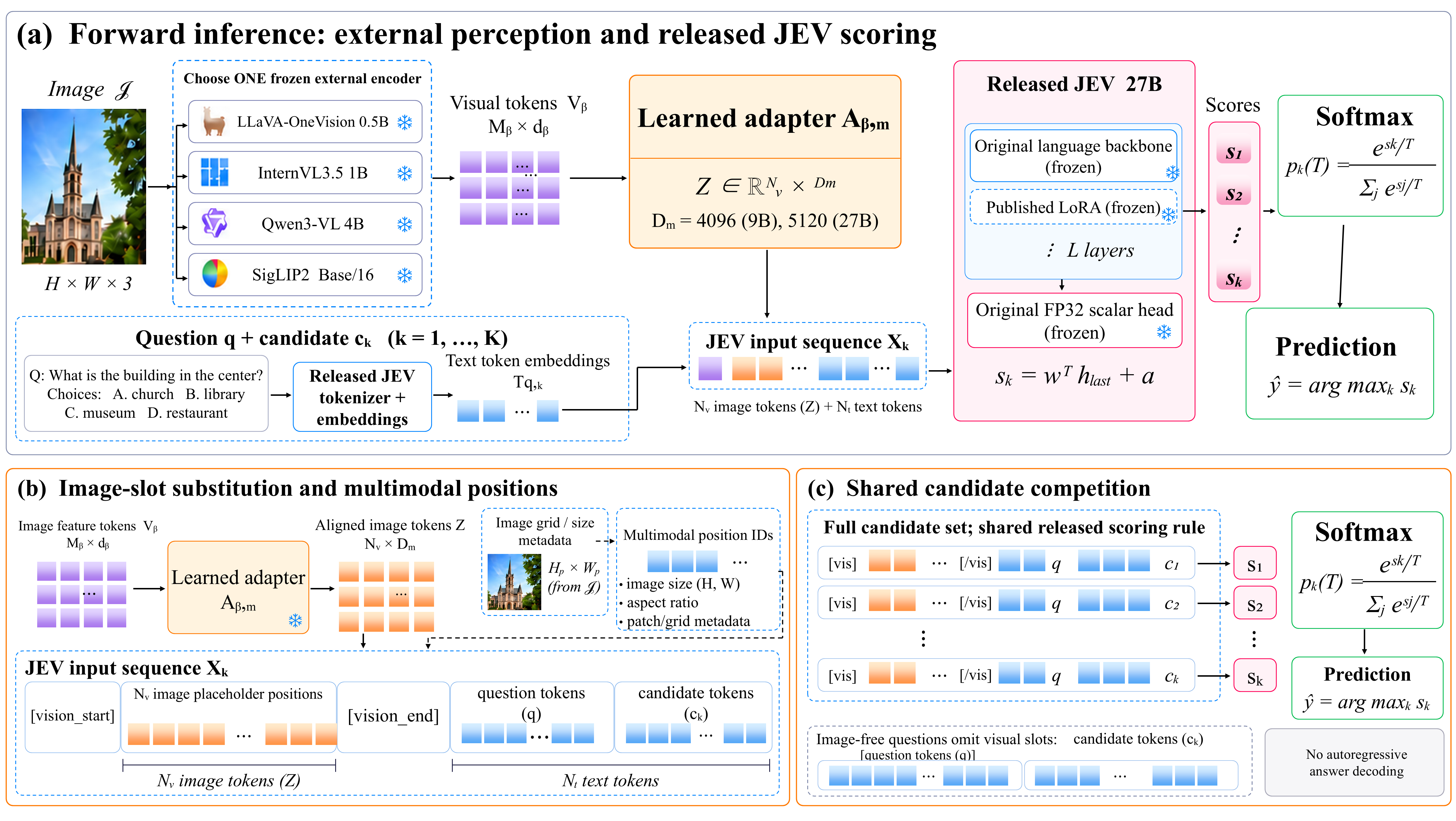}
\caption{Visual-JEV inference. A frozen external encoder supplies features through a learned interface. The frozen JEV backbone, LoRA and scalar head score candidates with shared weights. The four encoders are alternative sources.}
\label{fig:architecture}
\end{figure*}

\section{Method}\label{sec:method}
Visual-JEV connects a frozen visual encoder to a frozen JEV decision scorer through a trainable interface (Fig.~\ref{fig:architecture}). The interface first aligns image locations and feature channels with the receiver's visual input; the scorer then compares candidate answers using its released decision rule. Native visual targets initialize this interface, and configured decision supervision tests compatibility with downstream judgments. Only interface parameters are updated. 

\subsection{Visual Interface}\label{sec:visual-interface}
This section shows how we define interface. Let $I$ be an image, $q$ a question and $\mathcal C=\{c_k\}_{k=1}^{K}$ its $K$ candidate answers. Indices $b$ and $m$ identify the external encoder and receiving model. At the selected feature tap $t_b$, frozen encoder $E_b^{}$ produces $M_b$ tokens of width $d_b$:
\begin{equation}
\begin{aligned}
V_b &= E_b^{(t_b)}(I),\\
Z &= A_{b,m}\bigl(V_b,g(I)\bigr).
\end{aligned}
\label{eq:vjev-source-features}
\end{equation}
Here $V_b\in\mathbb R^{M_b\times d_b}$ is the source representation, $g(I)$ is the receiver's image-grid metadata, and $A_{b,m}$ is the learned interface. Its output $Z\in\mathbb R^{N_v\times D_m}$ fills $N_v$ image slots with receiver hidden dimension $D_m$ (4,096 for 9B; 5,120 for 27B).

Different patch grids, tiling and merge operations make sequence indices spatially incompatible. We therefore separate spatial sampling from channel fitting. Fixed operator $\mathcal R_b$ maps recorded source locations to the receiver's grid, excluding class tokens and padding-only positions. Applying this operator requires a model-specific visual-transplantation method. Qwen uses its merge layout, InternVL and SigLIP2 their patch grids, and LLaVA its tile/padding metadata. Overlapping LLaVA overview and local-tile contributions are averaged. Using tokens as rows, the interface computes
\begin{equation}
\begin{aligned}
X &= \mathcal R_b\bigl(\LN(V_b)\bigr),\\
\widetilde Z &= XW_{b,m}^{\top}+\mathbf 1a_{b,m}^{\top}+R_{b,m}(X),\\
Z &= \widetilde Z\odot\sigma_m+\mu_m.
\end{aligned}
\label{eq:vjev-spatial-interface}
\end{equation}
$\LN$ denotes trainable LayerNorm; $X\in\mathbb R^{N_v\times d_b}$ has $N_v$ image-token rows and $d_b$ feature-channel columns. Projection $W_{b,m}\in\mathbb R^{D_m\times d_b}$ and bias $a_{b,m}\in\mathbb R^{D_m}$ fit receiver channels; $\mathbf 1\in\mathbb R^{N_v}$ broadcasts the bias. Optional residual $R_{b,m}(X)$ has the shape of $Z$ and is zero in affine-only variants. Native-training channel means $\mu_m$ and standard deviations $\sigma_m$ are frozen and broadcast across slots; $\odot$ denotes element-wise multiplication. Calibration anchors feature scale, while separating $\mathcal R_b$ permits fixed-weight geometry tests (Sec.~\ref{sec:token-tracing}). Pair-specific recipes appear in Table~\ref{tab:bridge-config}.

\subsection{Frozen Decision Scorer}\label{sec:inference}
We insert $Z$ into the receiver's existing image-placeholder positions, preserving text embeddings, attention masks and multimodal positions. Native vision fills those same positions in the reference route; external scoring bypasses the native vision tower. Image-free questions bypass the interface, and image-choice tasks retain their composite canvases.

For candidate $c_k$, released template $\Pi_m$ constructs the candidate-conditioned prompt. Frozen backbone and LoRA $H_m$ produce the final prompt-position state $h_k\in\mathbb R^{D_m}$:
\begin{equation}
\begin{aligned}
h_k &= H_m\bigl(\Pi_m(q,c_k),Z\bigr)_{\mathrm{last}},\\
s_k &= w_m^{\top}h_k+a_m.
\end{aligned}
\label{eq:official-score}
\end{equation}
The released head has vector $w_m\in\mathbb R^{D_m}$ and scalar bias $a_m$; larger $s_k$ favors candidate $k$. Sharing these frozen parameters preserves the receiving decision rule. Prediction $\hat y$ and candidate probabilities are
\begin{equation}
\begin{aligned}
\hat y &= \arg\max_{k\in\{1,\ldots,K\}}s_k,\\
p_k(T) &= \frac{\exp(s_k/T)}{\sum_{j=1}^{K}\exp(s_j/T)}.
\end{aligned}
\end{equation}
Positive temperature $T$ controls confidence without changing the ranking. We report raw probabilities at $T=1$ and calibrated probabilities at the saved release temperature. Scoring avoids autoregressive answer decoding, although the released serial implementation evaluates one sequence per candidate; Fig.~\ref{fig:vjev-efficiency-overview} measures this cost.

\subsection{Interface Learning}\label{sec:learning}
Feature similarity provides an initialization, whereas correct decisions require the labelled candidate $y$ to satisfy $s_y>\max_{j\ne y}s_j$. We therefore distinguish feature compatibility from supervision through the frozen scorer.

\noindent\textbf{Feature alignment.} Detached native image embeddings $U\in\mathbb R^{N_v\times D_m}$ supervise corresponding interface slots:
\begin{equation}
\mathcal L_{\mathrm{MSE}}=
\frac{1}{N_vD_m}\sum_{i=1}^{N_v}
\left\|(Z_i-U_i)\oslash\sigma_m\right\|_2^2.
\end{equation}
Index $i$ denotes an image slot, and $Z_i,U_i$ are its channel vectors. Element-wise division $\oslash\sigma_m$ puts channel errors on a common native scale. Relation variants additionally match off-diagonal token cosine similarities. The spatial variant combines token cosine, centered spatial cosine and smooth-$L_1$ terms with weights $0.45$, $0.45$ and $0.10$. We write the configured feature objective as $\mathcal L_{\mathrm{align}}$.

\noindent\textbf{Decision alignment.} Adapted probabilities $p=(p_1(1),\ldots,p_K(1))$ receive label supervision, while detached native-route probabilities $p_N$ anchor trusted native judgments:
\begin{equation}
\begin{aligned}
\mathcal L_{\mathrm{dec}}={}&\CE(p,y)+\gamma\,\KL(p_N\Vert p)\\
&+\mathcal L_{\mathrm{align}}.
\end{aligned}
\label{eq:decision-loss}
\end{equation}
Here $\CE(p,y)=-\log p_y$ rewards the labelled answer, and $\KL$ is Kullback--Leibler divergence. Gate $\gamma$ equals one when the native prediction is correct with $p_N(y)\geq0.7$, and zero otherwise. This restricts teacher imitation to label-consistent, confident predictions.

Let $\phi$ collect trainable normalization, projection, bias and optional residual parameters. Freezing scorer weights retains derivatives with respect to its visual input:
\begin{equation}
\nabla_\phi\mathcal L_{\mathrm{dec}}
=J_{Z\leftarrow\phi}^{\top}\nabla_Z\mathcal L_{\mathrm{dec}}.
\label{eq:gradient-transport}
\end{equation}
$J_{Z\leftarrow\phi}$ is the Jacobian of the flattened interface output with respect to $\phi$. Candidate-wise gradient accumulation updates only $\phi$; encoder/scorer weights, native targets and calibration statistics remain fixed. Feature fitting precedes configured decision alignment, with checkpoint selection locked before evaluation. Figure~\ref{fig:learning-mechanism} details fitting, and Sec.~\ref{sec:alignment-controls} tests supervision under matched budgets.

%% file: sec/3_experiments.tex
\section{Experiments}\label{sec:experiments}
\renewcommand{\dbltopfraction}{0.85}
\renewcommand{\dblfloatpagefraction}{0.75}
\renewcommand{\textfraction}{0.05}
\setcounter{dbltopnumber}{3}
We evaluate accuracy, spatial transfer, evidence use and inference cost, linking system comparisons to fixed-weight controls. We also provide a demo in the GitHub repository.

\subsection{Benchmark}\label{sec:protocol}
\noindent\textbf{Data and systems.} We evaluate 26,325 questions: A-OKVQA validation (1,145), ScienceQA test (4,241; 2,017 image-bearing), IconQA text/image choice (6,316/11,535), and AI2D test (3,088). Four encoders share frozen Open-JEV 27B. Development-selected checkpoints are locked (Table~\ref{tab:bridge-config}); original candidates, labels and pixel policies are retained. Source outputs assess system gains; native receiver vision assesses preservation. Evaluation includes development items, with unaudited model exposure and near-duplicates.

\noindent\textbf{Evaluation.} Source generators use greedy option decoding capped at 64 tokens; invalid answers count as errors. SigLIP2 supports 24,101 image-bearing questions with a 64-token text limit. We report accuracy, paired gains/losses and 2,000-replicate question-cluster bootstrap intervals at fixed checkpoints. Scoring diagnostics appear in Sec.~\ref{sec:score-diagnostics}; published protocols in Sec.~\ref{sec:published}.

\subsection{Performance Comparison}\label{sec:full-split-preservation}
\input{tables/published_extended}
\noindent\textbf{Complete-split accuracy.} Visual-JEV improves over source-model outputs by 11.40--28.97 percentage points on common supported questions. For Qwen, accuracy increases from 76.00\% to 87.40\%, reducing errors by 47.50\%. Gains over Answer SFT~\cite{yu2026visual} and Switch-Reasoner are 10.12 pp ($[9.57,10.70]$) and 5.47 pp ($[4.95,5.98]$). This supports reuse of the frozen scorer; system capacity and training differ.

\begin{figure*}[tp]
\centering
\includegraphics[width=0.80\textwidth]{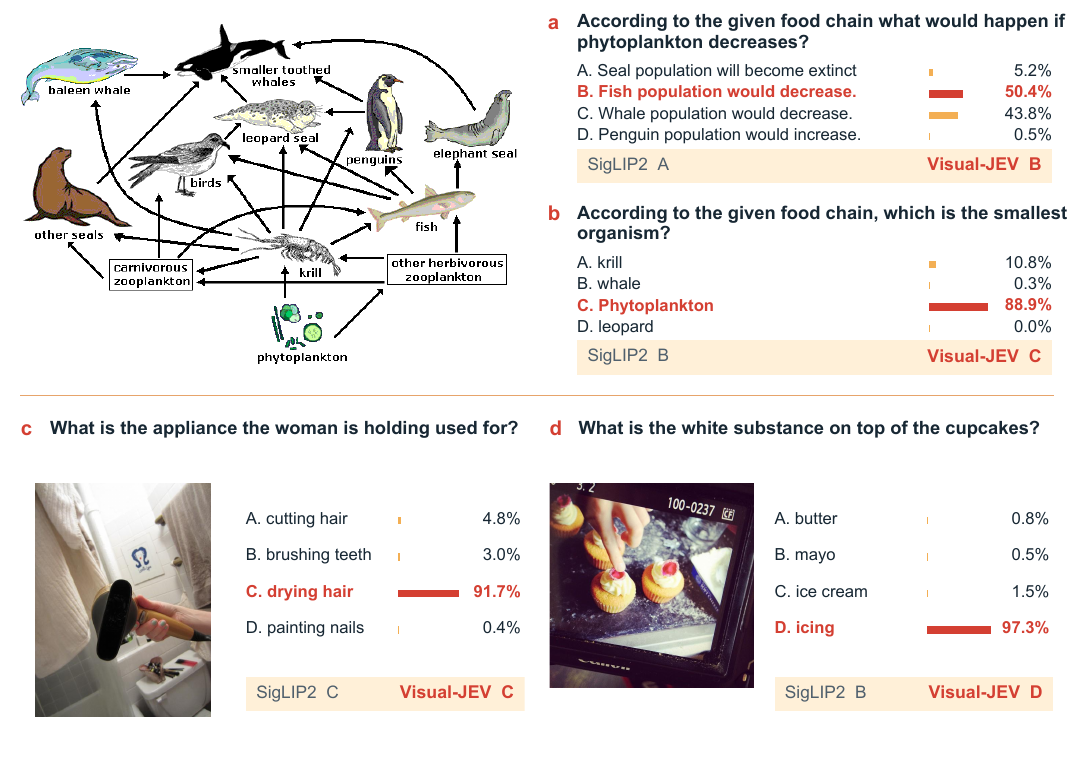}
\caption{\textbf{Visual-JEV corrects source-model errors.} Using the same SigLIP2 encoder, Visual-JEV corrects three source predictions and preserves one correct answer. Bars show Visual-JEV candidate probabilities ($T=1$), with labelled answers in bold.}
\label{fig:visual-cases}
\end{figure*}

\noindent\textbf{Task-dependent improvements} IconQA image-choice and text-choice account for 70.41\% and 21.93\% of Qwen's net improvement over its source output. Its A-OKVQA difference is $+0.17$ pp with an interval spanning zero ($[-1.74,2.18]$). Published comparisons in the table retain their original protocols. Figure~\ref{fig:visual-cases} illustrates corrected and preserved source decisions; the task variation motivates controlled transfer analysis.

\noindent\textbf{Native-decision preservation.} Qwen--27B remains 1.84 pp below the same receiver with native vision. Among image-bearing questions it gains 4.02\% and loses 6.02\% of answers after substitution (Fig.~\ref{fig:transfer-landscape}). Improvement over source outputs therefore coexists with native-decision losses, motivating interface-level analysis.

\subsection{Spatial Mapping}\label{sec:token-tracing}
\noindent\textbf{Spatial placement at fixed weights.} Matching embedding width does not ensure that a token describes the region assigned to its receiving slot. In the reserved LLaVA audit, flat interpolation assigns 20.27\% of mapping weight to padding; grid-aware mapping removes this contribution. Across separately fitted interfaces, grid-aware mapping improves accuracy by 9.17 pp for LLaVA and 8.33 pp for InternVL. SigLIP2's smaller gain is uncertain, while Qwen's corresponding grids yield identical scores (Table~\ref{tab:transfer-mapping}). Geometry is therefore an encoder-dependent requirement.

On 240 additional LLaVA questions, changing only the sampling operator raises accuracy to 82.08\% with cropped bilinear resampling, an 11.67 pp improvement over flat interpolation (95\% CI $[6.67,16.67]$). Processor coordinates reach 81.67\%, comparable to cropping. Shifting the same vectors reduces accuracy by 4.58 pp and the gold margin by 0.278. Fixed parameters isolate spatial sampling: two-dimensional correspondence matters, while coordinate detail provides no uniform advantage over cropping.

\begin{figure*}[!t]
\centering
\includegraphics[width=0.94\textwidth]{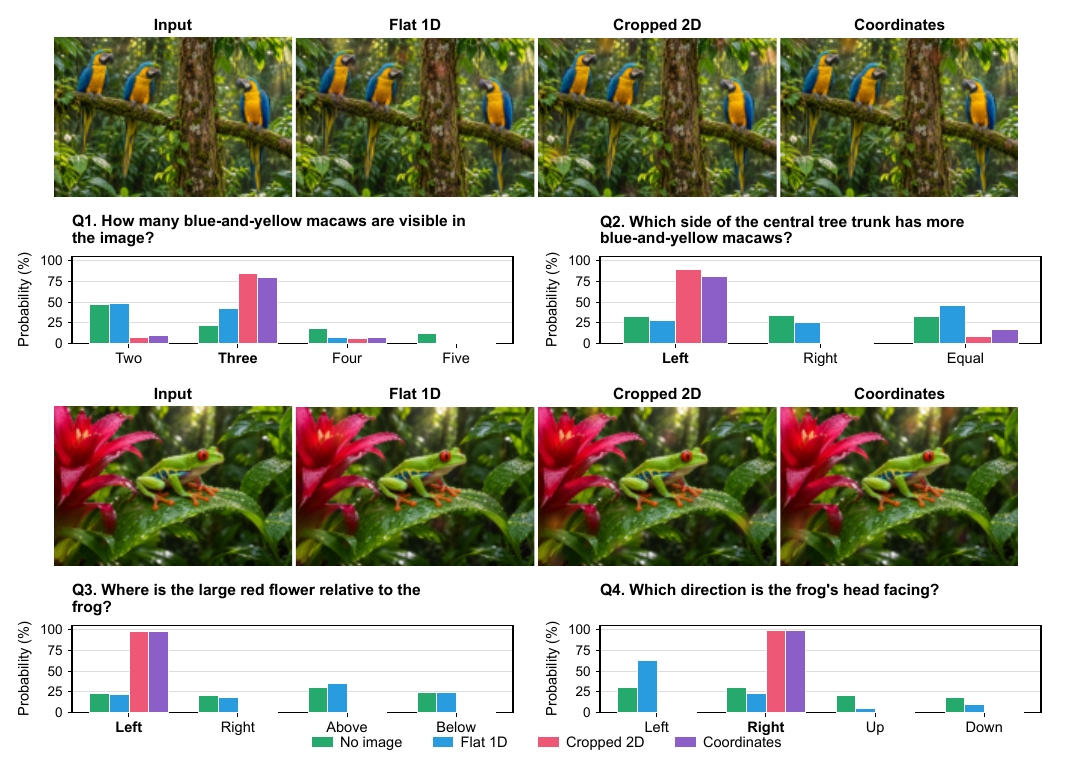}
\caption{\textbf{Spatial mapping changes candidate decisions.}
Input shows the original image.
Flat 1D interpolates the flattened token sequence;
Cropped 2D removes padding from the two-dimensional token grid before bilinear interpolation;
Coordinates maps tokens using the image processor's resizing, padding and tiling information.
With identical images and fixed weights, Cropped 2D and Coordinates recover correct answers where Flat 1D fails.
Bars show candidate probabilities ($T=1$); overlays show receiver attention.}
\label{fig:vjev-spatial-cases}
\label{fig:vjev-transfer-strip-v2}
\label{fig:vjev-candidate-distributions-v2}
\end{figure*}

\begin{figure*}[!t]
\centering
\includegraphics[width=0.88\textwidth]{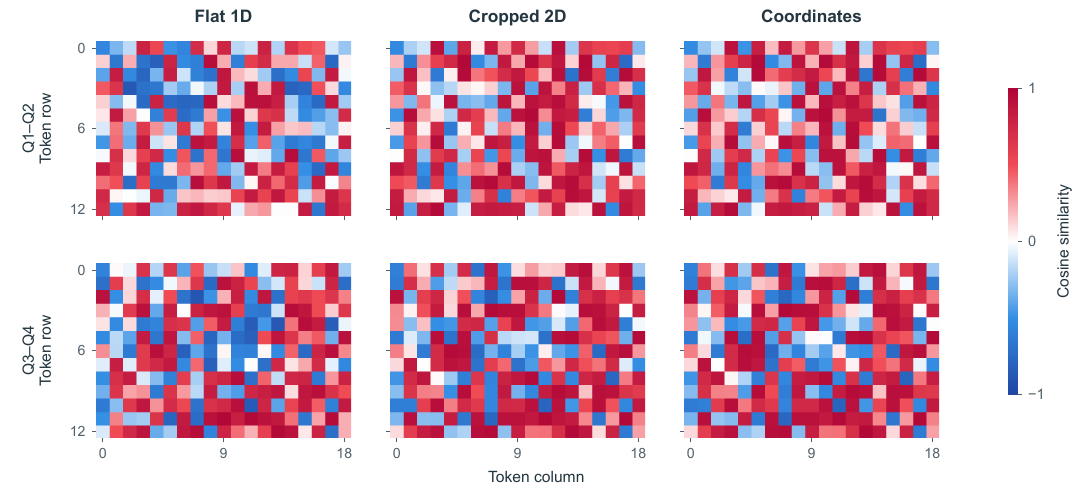}
\caption{\textbf{Spatial mapping affects visual transfer.} For the same macaw (top) and frog (bottom) images, Cropped 2D and Coordinates yield higher mean cosine similarity between transferred and native features at corresponding positions than Flat 1D. This is consistent with the improved candidate decisions in Fig.~\ref{fig:vjev-spatial-cases}.}
\label{fig:vjev-token-correspondence-v2}
\end{figure*}

\noindent\textbf{Relationship between candidate decisions and image features. } This is an important finding when transferring visual capabilities to JEV. Figure~\ref{fig:vjev-spatial-cases} shows that the same LLaVA-OneVision features produce different candidate probabilities and answers in the frozen JEV 27B receiver when only the spatial mapping changes. To investigate these differences, we compare transferred and native visual tokens at corresponding image positions (Fig.~\ref{fig:vjev-token-correspondence-v2}). Both feature sets are centered using the native feature mean before computing cosine similarity. Cropped 2D increases the mean similarity from 0.113 to 0.314 for the macaws and from 0.182 to 0.273 for the frog. Together with the fixed-weight decision results, these observations support preserving spatial correspondence when transferring visual representations.

\subsection{Feature Decodability and Decision Use}\label{sec:count-transfer}
\noindent\textbf{Probe accuracy under geometry change.} Probe accuracy depends on validation geometry. Selecting probes on geometry-shifted validation data improves source-probe accuracy across four encoders on 24 newly rendered scenes. InternVL increases from 58.74\% to 84.32\%, a 25.58 pp gain. Merely changing the original selection metric produces identical choices in all 288 configurations. Geometry, rather than the metric alone, drives this improvement (Fig.~\ref{fig:cross-encoder-count}a).

\noindent\textbf{Local evidence and answer revision.} Reflecting one arrow changes its label while preserving the background and RGB histogram. Swapping target-region slots follows both donor labels in 58.33--85.42\% of pairs for LLaVA, InternVL and SigLIP2. Qwen answers all clean pairs correctly, but only 6.25\% of local swaps follow both donor labels; its local margin effect is 26.31\% of the full-image effect, versus 82.20--86.62\% for the other routes. Background swaps produce no bidirectional donor-following pairs. Thus, score sensitivity and successful answer revision require separate tests.

\noindent\textbf{Natural-photo control.} On 256 new TallyQA photographs~\cite{acharya2019tallyqa}, the joint source cue reaches 26.17\%. Calibration selects zero source-cue weight, yielding 44.53\% for the mixture (Table~\ref{tab:r7-photo}). The procedural advantage does not extend to photographs: probes require target-domain validation before diagnosing missing visual capacity.

\subsection{Decision Quality and Efficiency}\label{sec:visual-evidence}

\noindent\textbf{Image dependence and answer revision.} Removing images reduces accuracy from 70.83\% to 37.50\% on 24 SigLIP2 diagnostic questions (Table~\ref{tab:image-intervention-main}). On differently labelled image pairs with identical questions, Qwen--27B answers both images correctly on 75.44\% of 57 ScienceQA pairs and 93.11\% of 421 IconQA pairs, versus 87.72\% and 94.77\% with native vision. External vision supports image-dependent decisions but does not fully preserve native answer revision.

\noindent\textbf{Readout at identical hidden states.} On identical prompts and hidden states, scalar and LM Yes/No readouts both score 89.39\% with native vision, versus 88.27\% and 89.39\% with Qwen transfer (179 items; Sec.~\ref{sec:matched-readout-state}). This cohort shows no scalar-head advantage.

\begin{figure*}[t]
\centering
\includegraphics[width=\textwidth]{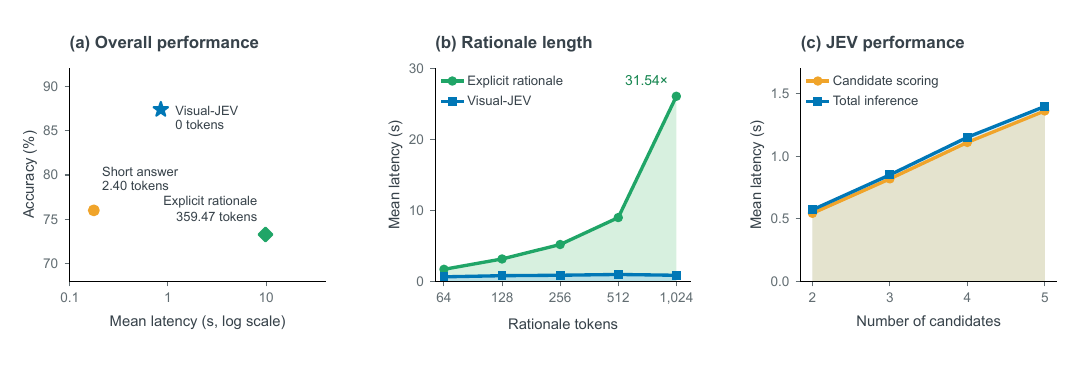}
\caption{\textbf{Accuracy and inference cost on matched questions.} (a) Accuracy versus mean end-to-end latency on 26,325 questions; annotations report mean generated answer tokens. (b) Mean latency within rationale-length groups, with tick labels showing the upper token limits. (c) Visual-JEV latency by candidate count. Shaded areas extend from zero to the measured curves. Qwen3-VL generation uses 4B, while Visual-JEV uses the 27B receiver.}
\label{fig:vjev-efficiency-overview}
\end{figure*}

\noindent\textbf{Accuracy and inference cost.} On 26,325 matched questions, Visual-JEV reaches 87.40\% accuracy at 0.846\,s, versus 73.27\% at 9.826\,s for explicit rationales (Fig.~\ref{fig:vjev-efficiency-overview}(a)). This yields an $11.61\times$ mean speedup with zero generated answer tokens. Short answers are faster at 0.176\,s but reach 76.00\% accuracy.

\noindent\textbf{Effect of rationale length.} Across matched rationale-length groups, generation latency rises from 1.671 to 26.122\,s, while Visual-JEV remains between 0.608 and 0.943\,s (Fig.~\ref{fig:vjev-efficiency-overview}(b)). Speedup increases from $2.75\times$ to $31.54\times$, favoring direct scoring for long responses. The shortest group contains 12 questions.

\noindent\textbf{Visual integration overhead.} Candidate scoring accounts for 95.1--97.4\% of total inference time (Fig.~\ref{fig:vjev-efficiency-overview}(c)). All other processing, including image loading, preprocessing, visual encoding and bridging, takes approximately 28--41\,ms. Visual integration therefore adds limited overhead, leaving candidate scoring as the main efficiency target.

%% file: tables/published_extended.tex
\ifcsname vjPublishedTableBox\endcsname\else
  \newsavebox{\vjPublishedTableBox}
\fi
\begin{table*}[t]
\centering\small
\setlength{\tabcolsep}{3pt}
\renewcommand{\arraystretch}{1.16}
\makeatletter
\def\vjmodelcell#1#2{%
  \begingroup
  \setbox0=\hbox{\shortstack[l]{#2}}%
  \dimen0=\dimexpr\ht\@arstrutbox
    -(\ht\@arstrutbox+\dp\@arstrutbox)*#1/2
    -(\ht0-\dp0)/2\relax
  \raisebox{\dimen0}[0pt][0pt]{\box0}%
  \endgroup
}
\makeatother
\begin{lrbox}{\vjPublishedTableBox}
\begin{tabular}{@{}llrrrrrr@{}}
\toprule
\textbf{Visual model} & \textbf{Method} &
\shortstack{A-OKVQA\\MC $\uparrow$} &
\shortstack{ScienceQA\\all $\uparrow$} &
\shortstack{ScienceQA\\image $\uparrow$} &
\shortstack{IconQA\\text $\uparrow$} &
\shortstack{IconQA\\image $\uparrow$} &
\shortstack{AI2D\\$\uparrow$} \\
\midrule
\vjmodelcell{2}{LLaVA-OneVision\\0.5B}
 & LLaVA-OneVision~\cite{li2024llava} & 79.91 & 62.63 & 67.20$^{\mathrm{P}}$ & 55.46 & 42.23 & 57.10$^{\mathrm{P}}$ \\
 & Visual-JEV & \textbf{82.18} & \textbf{90.00} & \textbf{86.37} & \textbf{73.88} & \textbf{68.50} & \textbf{75.45} \\
\midrule
\vjmodelcell{2}{InternVL3.5\\1B}
 & InternVL3.5~\cite{wang2025internvl3} & 76.51 & 81.37 & 84.10$^{\mathrm{P}}$ & 55.57 & 47.70 & 71.10/\textbf{81.80}$^{\mathrm{P}}$ \\
 & Visual-JEV & \textbf{79.56} & \textbf{91.46} & \textbf{89.44} & \textbf{83.76} & \textbf{67.07} & 73.64 \\
\midrule
\vjmodelcell{6}{Qwen3-VL\\4B}
 & Qwen3-VL~\cite{bai2025qwen3} & 85.41 & 90.17 & 92.36$^{\mathrm{P}}$ & 83.42 & 64.30 & 81.76$^{\mathrm{P}}$ \\
 & Direct SFT~\cite{lan2026convcue} & -- & -- & \textbf{95.74}$^{\mathrm{P}}$ & -- & -- & 81.90$^{\mathrm{P}}$ \\
 & ConvCue~\cite{lan2026convcue} & -- & -- & 95.39$^{\mathrm{P}}$ & -- & -- & \textbf{84.97}$^{\mathrm{P}}$ \\
 & Answer SFT~\cite{yu2026visual} & 85.07 & 89.46 & 90.08 & 83.77 & 67.39 & 81.35 \\
 & Switch-Reasoner & \textbf{86.03} & 90.21 & 90.68 & 93.35 & 72.49$^{\dagger}$ & 80.89 \\
 & Visual-JEV & 85.59 & \textbf{93.30} & 93.31 & \textbf{93.84} & \textbf{82.62} & 84.65 \\
\midrule
\vjmodelcell{2}{SigLIP2\\Base/16-224}
 & Image--text matching~\cite{tschannen2025siglip} & 60.17 & \textit{n/a} & 40.01 & 41.40 & 40.84 & 26.52 \\
 & Visual-JEV & \textbf{79.65} & \textbf{90.50} & \textbf{87.41} & \textbf{78.56} & \textbf{58.40} & \textbf{72.80} \\
\bottomrule
\end{tabular}
\end{lrbox}
\resizebox{0.95\textwidth}{!}{\usebox{\vjPublishedTableBox}}
\caption{\textbf{Accuracy (\%) on visual benchmarks.} $\mathrm{P}$ marks published values; unmarked entries are our measurements. Published protocols differ. Bold marks the highest numerical value per model group and column. InternVL AI2D lists with/without masks. InternVL ScienceQA image is from~\cite{saxena2026limits}; Qwen's published values, Direct SFT and ConvCue are from~\cite{lan2026convcue}. $\dagger$ denotes numeric-candidate rescoring (Sec.~\ref{sec:switch-protocol}). Visual-JEV uses a 27B receiver.}
\label{tab:published-extended}
\par\vspace{2pt}
\end{table*}

%% file: sec/4_discussion.tex
\section{Discussion and Limitations}

\noindent\textbf{Main findings.} We investigated how heterogeneous visual encoders can support a frozen decision scorer and which interface properties affect successful transfer. Combining complete-split evaluation with fixed-weight spatial interventions and image controls, we find that preserving spatial correspondence improves transfer accuracy, while feature decodability alone does not ensure reliable decisions. Visual-JEV improves over source-model outputs, although visual substitution still loses some decisions made correctly with native vision.

\noindent\textbf{Implications for visual transfer.} These findings identify two complementary considerations for transferring visual capabilities. The interface should preserve correspondence between source image regions and receiving token positions, and evaluation should verify whether the receiver uses the transferred evidence appropriately. Together, these checks provide a practical basis for selecting mappings and investigating transfer failures. They help researchers assess spatial compatibility and decision behavior separately when an adapted system performs poorly.

\noindent\textbf{Relation to prior work.} Our results support the feasibility of connecting frozen components through learned interfaces, as demonstrated by BLIP-2~\cite{li2023blip}. They complement attention-head analyses of visual processing~\cite{bi2025unveiling} by examining how controlled changes to transferred evidence affect candidate judgments. FastVLM~\cite{vasu2025fastvlm} improves efficiency through visual encoder design and token reduction; our timing analysis examines the additional costs of candidate scoring and answer generation. These studies address complementary stages of multimodal inference.

\noindent\textbf{Alternative explanations.} Improvements over source outputs can reflect the receiver's greater capacity, prior training and answer readout alongside the contribution of visual transfer. Comparable results from cropped and coordinate-based mappings suggest that two-dimensional resampling accounts for much of the spatial gain, without establishing an advantage for detailed coordinate mapping. Probe failures can also reflect domain or readout mismatch, as indicated by the natural-photo control. Similarly, our latency advantage concerns explicit rationale generation; short-answer generation remains faster. These alternatives motivate separate comparisons of representation, interface and readout.

\noindent\textbf{Limitations.} The complete-split comparison uses locked 27B interfaces and includes previously examined development items, with unknown foundation-model exposure. Several diagnostic controls use  restricted candidate sets, limiting their generalization to natural photographs and open-ended tasks. The current evidence also does not fully separate information missing from source features from information distorted by the interface or used incorrectly by the receiver.

%% file: sec/4_conclusion.tex
\section{Conclusion}
We investigated visual transfer into frozen decision models and found that preserving spatial correspondence improves accuracy, while decodable visual features alone do not guarantee reliable decisions. Fixed-weight controls show that spatial mapping affects the receiver's accuracy. These findings provide an experimental basis for selecting visual interfaces and evaluating transfer through both spatial compatibility and the receiver's use of evidence. Our study complements learned-interface approaches such as BLIP-2~\cite{li2023blip} by examining how transferred representations support candidate judgments under a frozen decision rule. Evaluation within one receiver family and the inclusion of previously examined items limit generalization, while the causes of remaining transfer errors are not fully resolved. In future work, we plan to distinguish source-information loss from interface distortion and receiver failures under matched controls, validate mapping rules on unseen receivers, and reduce repeated candidate computation while preserving decision.

%% file: sec/llm_usage.tex
\section*{LLM Usage Statement}
We conceived the study, designed the experiments, and are responsible for the scientific interpretation and final manuscript. We used  ChatGPT to assist with data format. We undertook the main work in this paper.

%% file: sec/5_appendix.tex
\begingroup
\raggedbottom
\renewcommand{\topfraction}{0.85}
\renewcommand{\bottomfraction}{0.80}
\renewcommand{\textfraction}{0.12}
\renewcommand{\floatpagefraction}{0.70}
\renewcommand{\dbltopfraction}{0.85}
\renewcommand{\dblfloatpagefraction}{0.70}
\setlength{\textfloatsep}{10pt plus 2pt minus 2pt}
\setlength{\floatsep}{8pt plus 2pt minus 2pt}
\setlength{\dbltextfloatsep}{10pt plus 2pt minus 2pt}
\setlength{\dblfloatsep}{8pt plus 2pt minus 2pt}
\makeatletter
\setlength{\@fptop}{0pt}
\setlength{\@fpsep}{10pt}
\setlength{\@fpbot}{0pt plus 1fil}
\setlength{\@dblfptop}{0pt}
\setlength{\@dblfpsep}{10pt}
\setlength{\@dblfpbot}{0pt plus 1fil}
\makeatother
\newsavebox{\vjSupplementTableBox}
\section*{Contents}
\noindent This supplement documents the experiments, controls and reproduction details supporting the main paper. It reports evaluation protocols, paired benchmark results, spatial controls, evidence-use tests, natural-photo validation, inference costs and additional training controls. Locked full-split interfaces and auxiliary diagnostic fits are distinguished throughout.

\begingroup\small
\noindent\hyperref[sec:appendix]{\textbf{A. Implementation and evaluation protocols}}\hfill\pageref{sec:appendix}\par
\noindent\hyperref[sec:supp-full-results]{\textbf{B. Full-split results and decision preservation}}\hfill\pageref{sec:supp-full-results}\par
\noindent\hyperref[sec:token-transfer-audit]{\textbf{C. Spatial mapping and transfer controls}}\hfill\pageref{sec:token-transfer-audit}\par
\noindent\hyperref[sec:supp-probes]{\textbf{D. Feature probes and visual-evidence interventions}}\hfill\pageref{sec:supp-probes}\par
\noindent\hyperref[sec:supp-photos]{\textbf{E. Natural-photo validation}}\hfill\pageref{sec:supp-photos}\par
\noindent\hyperref[sec:supp-efficiency]{\textbf{F. Readout, latency and token accounting}}\hfill\pageref{sec:supp-efficiency}\par
\noindent\hyperref[sec:completed-controls]{\textbf{G. Additional interface-training controls}}\hfill\pageref{sec:completed-controls}\par
\endgroup

\section{Implementation and Evaluation Protocols}\label{sec:appendix}

\label{sec:published}
This section specifies the implementation and evaluation behind the main paper. Diagnostic cohorts are described with their corresponding controls rather than pooled with the complete benchmark.

\subsection{Frozen receiver and selected interfaces}
Our \href{https://github.com/staryzj/jev_visual}{Visual-JEV repository} distributes the trained visual interfaces, receiver packages and reproduction instructions. The receivers originate from the public Open-Jev 27B v1.1 and 9B releases and retain their original provenance and licenses. The backbone, released LoRA, scalar head and candidate templates remain fixed. The complete benchmark uses 27B; 9B measurements are auxiliary studies. Base revisions begin \texttt{1d4bf0f2ff60} and \texttt{c20223623576}. The corresponding LoRA/head SHA256 prefixes are \texttt{1c857224bd36}/\texttt{76e382f122ab} and \texttt{f85650a8fb97}/\texttt{229fe9800384}. These identify the reused receiver separately from our trained visual interfaces.

Table~\ref{tab:bridge-config} records each interface's feature tap, mapping and objective. The selected Qwen--27B checkpoint is identical to its linear baseline, SHA256 prefix \texttt{07e8f896d3e8ab29}; it receives no separate method gain. Native moments remain fixed. Figure~\ref{fig:learning-mechanism} summarizes fitting.

\noindent\textbf{Code and model availability.} Our Visual-JEV implementation, four trained visual-interface checkpoints, benchmark manifests, per-question predictions and original experiment scripts are publicly available at \url{https://github.com/staryzj/jev_visual}. Reproduction instructions identify the required pretrained models and datasets. Run records retain image/checkpoint hashes, ordered prompts, raw scores and analysis settings. Auxiliary diagnostic fits do not replace the locked full-split checkpoints.

\begin{table*}[tp]
\centering\small
\setlength{\tabcolsep}{4pt}
\caption{Selected interface recipes. Parameter counts include trainable normalization, projection and optional residuals; native moments are fixed.}
\label{tab:bridge-config}
\sbox{\vjSupplementTableBox}{%
\begin{tabular}{@{}lllllr@{}}\toprule
JEV & Encoder & Tap & Mapping & Alignment objective & Params (M)\\\midrule
9B & LLaVA-OneVision & native & geometric & mse & 4.72 \\
9B & InternVL3.5 & projected & geometric & mse & 16.79 \\
9B & Qwen3-VL & projected & geometric & mse & 16.79 \\
9B & SigLIP2 & native & geometric & spatial & 3.15 \\
27B & LLaVA-OneVision & projected & geometric & mse+relation & 5.91 \\
27B & InternVL3.5 & raw & geometric & mse+relation & 20.98 \\
27B & Qwen3-VL & native & linear & mse & 13.12 \\
27B & SigLIP2 & raw & geometric & mse & 5.45 \\
\bottomrule\end{tabular}
}
\ifdim\wd\vjSupplementTableBox>\textwidth
\resizebox{\textwidth}{!}{\usebox{\vjSupplementTableBox}}%
\else\usebox{\vjSupplementTableBox}\fi
\end{table*}

\begin{figure*}[tp]
\centering
\newsavebox{\vjLearningFigureBox}
\sbox{\vjLearningFigureBox}{\includegraphics{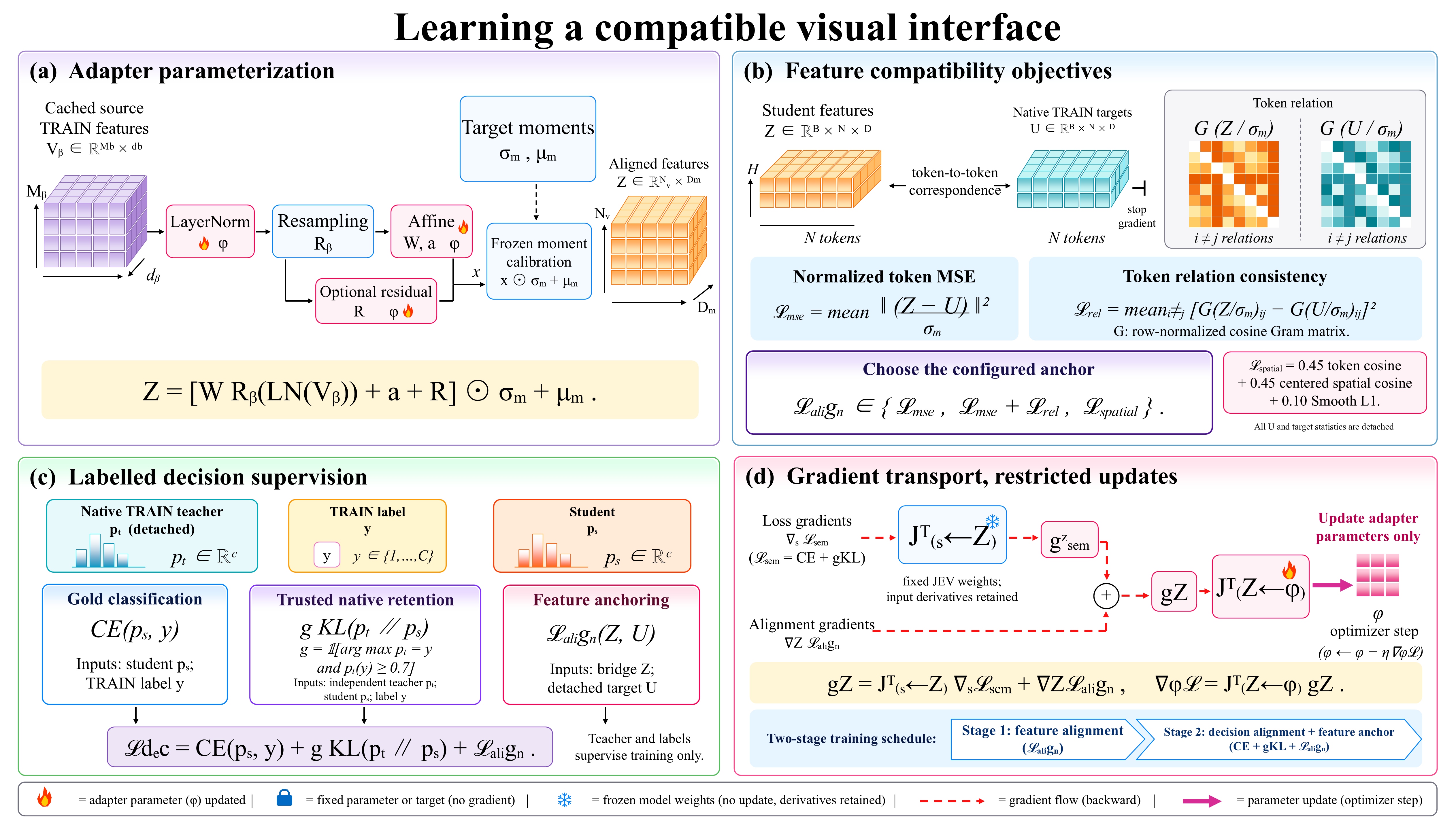}}
\edef\vjLearningTopTrim{\the\dimexpr.06105\ht\vjLearningFigureBox\relax}
\includegraphics[width=0.88\textwidth,trim={0 0 0 \vjLearningTopTrim},clip]{figures/figure2_chatgpt_learning_v4.png}
\caption{\textbf{Interface fitting with a frozen receiver.} Native features initialize visual compatibility; labels and a trusted native teacher supervise candidate decisions. Gradients pass through the frozen scorer, but only interface parameters are updated. Table~\ref{tab:bridge-config} gives the selected recipes.}
\label{fig:learning-mechanism}
\end{figure*}

\subsection{Evaluation populations and statistics}
The benchmark contains 26,325 questions. ScienceQA image is a 2,017-question subset of ScienceQA all, not an additional task in aggregate accuracy. SigLIP2 similarity supports 24,101 image-bearing questions. The 2,224 image-free ScienceQA items bypass the visual interface. Comparisons retain original labels, complete ordered candidates and respective pixel policies. Image-choice tasks retain composite canvases.

Checkpoints are selected before complete-split scoring. These splits contain historical development items; foundation-model exposure and perceptual near-duplicates are not fully audited. Diagnostic cohorts exclude the stated UIDs and exact RGB matches, with additional perceptual checks where reported. Such exclusions do not make previously evaluated public data a project-wide blind test.

Full-split intervals use 2,000 paired question-cluster bootstrap replicates. Natural pairs are resampled by question template and rendered interventions by scene or scene pair. Spatial and probe controls use 10,000 replicates where specified. Fixed-checkpoint intervals quantify item variation, excluding training uncertainty unless paired seeds are also resampled. Secondary contrasts are unadjusted for multiple comparisons. Configuration means and sample SDs describe sensitivity within shared data pools, not independent test-set replications.

\subsection{Published and reproduced baselines}
Published scores retain their original protocols. LLaVA-OneVision OV/SI variants differ~\cite{li2024llava}; InternVL3.5 distinguishes masked and unmasked AI2D evaluation~\cite{wang2025internvl3}. Saxena et al.~\cite{saxena2026limits} evaluate 2,017 image-bearing ScienceQA and 3,088 AI2D items with native preprocessing, greedy answers and a fallback judge. Direct SFT and ConvCue ScienceQA values also concern the image-bearing subset~\cite{lan2026convcue}. These are contextual references rather than paired full-protocol comparisons.

Our source generators use greedy option decoding with a 64-token cap, counting invalid outputs as errors. The gold-independent parser accepts \texttt{C. woman} only when the suffix matches option C. Earlier repairs affected 47 InternVL and 37 Qwen pilot outputs; the corrected rule was retained for full evaluation. Full-split invalid counts are 10 for LLaVA, 12 for InternVL and 457 for Qwen. SigLIP2's 64-token text limit truncates 2,461 candidate texts. Six LLaVA context-guard failures were repaired on their original UIDs without changing pixels, prompts or model weights; original errors remain archived.

\noindent\textbf{Answer SFT.} We use Yu and Yao's fixed root seed-0 LoRA on Qwen3-VL-4B-Instruct, trained on GQA and SNLI-VE~\cite{yu2026visual}. The authors' prompts and 200,704-pixel budget are retained, with option-token logits read at the final \texttt{Answer:} position. All 26,325 UIDs have predictions; all 504 adapter tensors match the release. Replaying one image-bearing item per task with the authors' code gives the same choices, with BF16 score differences up to 0.125.

\noindent\textbf{Switch-Reasoner.}\label{sec:switch-protocol} We use the \href{https://huggingface.co/fuyyy74/Switch-Reasoner-4B/tree/6185748e7584956c7ac5d36f9a7240c9bfe15e3d}{fixed released 4B checkpoint}, retaining direct-answer and optional reasoning stages, greedy BF16 decoding and a 2,048-token cap per stage. For IconQA image-choice, a returned number is accepted only when it exactly identifies a unique supplied candidate. This label-independent, post-hoc parser adjustment resolves 9,939 rejected responses and changes accuracy from 10.07\% to 72.49\%. Its training data contain exact question-and-ordered-option matches for 1,835 IconQA text items, with no exact RGB matches. On the other 4,481 items, Visual-JEV and Switch-Reasoner score 93.68\% and 93.48\%. Capacity, training and preprocessing differences remain part of the system comparison.

\begin{table*}[tp]
\centering\small
\setlength{\tabcolsep}{4pt}
\caption{Published reference accuracy (\%) on the overlapping benchmarks. Each row retains the cited study's evaluation protocol. A dash denotes an unreported value.}
\label{tab:published-literature}
\sbox{\vjSupplementTableBox}{%
\begin{tabular}{@{}llrr@{}}
\toprule
Visual model & Method or source & ScienceQA image & AI2D \\
\midrule
LLaVA-OneVision 0.5B & OV~\cite{li2024llava} & 67.20 & 57.10 \\
 & SI~\cite{li2024llava} & -- & 54.20 \\
\midrule
InternVL3.5 1B & Technical report~\cite{wang2025internvl3} & -- & 71.10 / 81.80 \\
 & Saxena et al.~\cite{saxena2026limits} & 84.10 & 70.50 \\
\midrule
Qwen3-VL 4B & Qwen3-VL~\cite{lan2026convcue} & 92.36 & 81.76 \\
 & Direct SFT~\cite{lan2026convcue} & 95.74 & 81.90 \\
 & ConvCue~\cite{lan2026convcue} & 95.39 & 84.97 \\
\bottomrule
\end{tabular}
}
\ifdim\wd\vjSupplementTableBox>\textwidth
\resizebox{\textwidth}{!}{\usebox{\vjSupplementTableBox}}%
\else\usebox{\vjSupplementTableBox}\fi

\end{table*}
\subsection{Data, checkpoints and reproduction commands}
The complete evaluation contains 26,325 task-specific UIDs and nine recorded routes, giving 236,925 logical predictions. ScienceQA image-bearing items are a subset of ScienceQA all and are counted once. The released paper bundle fixes the UID, question, ordered candidates, label, image RGB hash and original shard assignment for every item. Preparation reconstructs the IconQA image-choice canvas and verifies the sealed RGB hashes. Coverage checks reject missing or duplicate UIDs, changed candidates and incomplete predictions.

The repository provides four selected 27B visual-interface checkpoints, receiver LoRA/head packages, immutable base-model and source-model revisions, file hashes, original training plans and experiment records. Full base weights and benchmark images are obtained separately from their recorded sources. The 9B receiver package is an auxiliary dependency; the four selected 27B interfaces use a different hidden width and cannot be attached to 9B unchanged. The experiment baseline is Python 3.12, BF16 inference, batch-one scoring and SDPA math attention; the 27B runtime was validated on an 80\,GB H100.

\noindent\textbf{Prepare the published resources.} From a repository checkout, the following commands fetch the pinned dependencies and paper bundle. Downloads retain the original model and dataset access conditions.
\noindent\begin{minipage}{\columnwidth}\small
\begin{verbatim}
python -m pip install -e \
  '.[transfer,reproduce]'
python -m visualjev.assets \
  --destination /work/assets \
  --assets base27 openjev27 qwen4 \
  llava internvl siglip2 interfaces
python -m visualjev.reproduce fetch \
  --destination /work/reproduction \
  --include-source
python -m visualjev.reproduce prepare \
  --bundle /work/reproduction/paper \
  --output /work/prepared
\end{verbatim}
\end{minipage}
\par\smallskip

\noindent\textbf{Run and score a selected interface.} The portable command below evaluates the Qwen interface. The other selected routes use encoder names \texttt{llava}, \texttt{internvl} and \texttt{siglip2} with distinct output files. The prepared manifest also supplies eight disjoint shards; pooled predictions must contain every UID exactly once.
\noindent\begin{minipage}{\columnwidth}\small
\begin{verbatim}
python -m visualjev.transfer.infer \
  --assets /work/assets \
  --encoder qwen \
  --input /work/prepared/questions.jsonl \
  --output /work/results/qwen.jsonl
python -m visualjev.reproduce score \
  --bundle /work/reproduction/paper \
  --predictions /work/results/qwen.jsonl \
  --output /work/results/qwen-score.json
\end{verbatim}
\end{minipage}
\par\smallskip

\noindent\textbf{Recompute the archived measurements.} The reference check recomputes all nine recorded routes without new GPU inference:
\noindent\begin{minipage}{\columnwidth}\small
\begin{verbatim}
python -m visualjev.reproduce \
  verify-reference \
  --bundle /work/reproduction/paper \
  --output /work/results/reference.json
\end{verbatim}
\end{minipage}
\par\smallskip
The bundle separates sealed manifests, original per-question predictions, expected summaries and original experiment directories. The portable inference entry evaluates the selected external interfaces; original source-model/native-receiver evaluation, fitting and controlled experiments are retained in the source archive. Historical fitting scripts retain their recorded server paths. Reusing them on another machine requires new resource/output paths and regenerated feature caches, while preserving their manifests, seeds, objectives, budgets and selection rules. Archived-prediction recomputation, the released runtime's real-image replay checks and a fresh complete GPU evaluation are distinct validation operations.

\noindent\textbf{Experiment index.} The full benchmark directory is \texttt{visual-jev-full-benchmark-}\allowbreak\texttt{20261027}. Selected fitting recipes are recorded in the external-token-transfer, tap-relational-ablation, residual-bridge and unified-bridge-confirm experiments. Spatial controls are in processor-geometry and review-evidence; subsequent matched-fit, stage-probe, donor and confirmation studies are in round2 through round9. Matched timing is recorded in \texttt{visual-jev-full-efficiency-}\allowbreak\texttt{20261104}. The reproduction guide in our repository links these directories and their configuration, prediction and analysis records. New executions use fresh output directories, preserving the released results.

\section{Full-Split Results and Decision Preservation}\label{sec:supp-full-results}

\label{sec:score-diagnostics}
\subsection{Paired correctness and task variation}
Table~\ref{tab:paired-preservation} separates gains over each source model from preservation of the receiver's native-vision decisions. SigLIP2 uses its supported image-bearing denominator for the source comparison; other aggregate contrasts use all 26,325 questions. Figure~\ref{fig:transfer-landscape} shows task variation on common image-bearing items.

\begin{table*}[tp]
\centering\small
\setlength{\tabcolsep}{4pt}
\caption{Paired correctness changes at fixed 27B interfaces, with 95\% question-cluster intervals in pp. SigLIP2 versus source uses 24,101 supported items; other contrasts use 26,325.}
\label{tab:paired-preservation}
\sbox{\vjSupplementTableBox}{%
\begin{tabular}{@{}lrrrrrr@{}}
\toprule
& \multicolumn{3}{c}{vs.\ source output} &
\multicolumn{3}{c}{vs.\ Open-Jev native vision}\\
\cmidrule(lr){2-4}\cmidrule(lr){5-7}
Encoder & $\Delta$ pp [95\% CI] & Gained & Lost &
$\Delta$ pp [95\% CI] & Gained & Lost\\
\midrule
LLaVA & $+22.61$ [$21.83$, $23.36$] & 8,628 & 2,675 & $-14.58$ [$-15.09$, $-14.04$] & 842 & 4,679 \\
InternVL & $+17.79$ [$17.04$, $18.48$] & 6,830 & 2,148 & $-12.92$ [$-13.45$, $-12.41$] & 660 & 4,061 \\
Qwen & $+11.40$ [$10.84$, $11.97$] & 4,299 & 1,298 & $-1.84$ [$-2.20$, $-1.46$] & 968 & 1,452 \\
SigLIP2 & $+28.97$ [$28.08$, $29.86$] & 9,722 & 2,741 & $-18.21$ [$-18.79$, $-17.63$] & 674 & 5,469 \\
\bottomrule
\end{tabular}
}
\ifdim\wd\vjSupplementTableBox>\textwidth
\resizebox{\textwidth}{!}{\usebox{\vjSupplementTableBox}}%
\else\usebox{\vjSupplementTableBox}\fi
\end{table*}

\begin{figure*}[tp]
\centering
\includegraphics[width=0.92\textwidth]{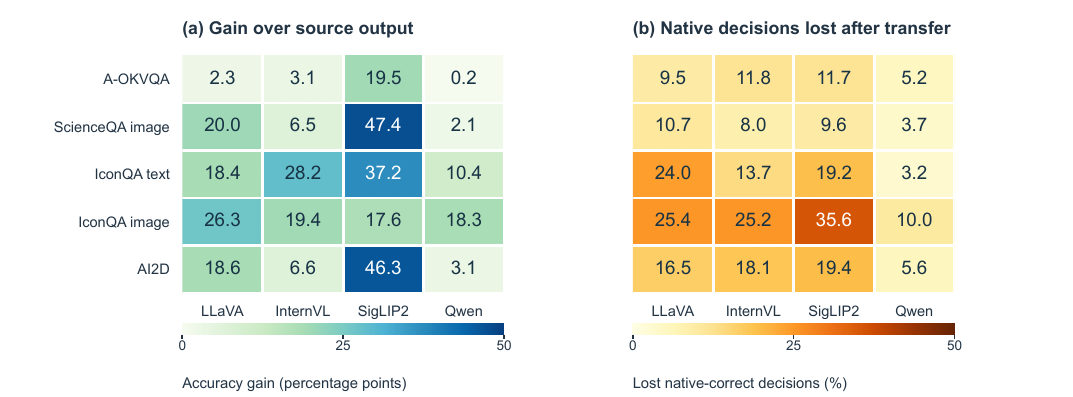}
\caption{\textbf{System gains and native-decision losses.} Cells use common supported image-bearing task splits. Source-output improvements can coexist with native-vision losses.}
\label{fig:transfer-landscape}
\end{figure*}

\subsection{Encoder-level aggregate gains}
For encoder $b$, let $A_b^{S}$ and $A_b^{E}$ be source and external-route accuracies on their common supported questions. The relative change is $g_b=100(A_b^{E}-A_b^{S})/A_b^{S}$. The reported mean relative gain is the equal-weight average of these four encoder-level changes. SigLIP2 uses 24,101 image-bearing questions; the other comparisons use all 26,325 questions. The same denominator is used within each source/external pair.
\begin{table*}[tp]
\centering\small
\setlength{\tabcolsep}{4pt}
\caption{Aggregate source-to-transfer comparisons and the denominators used for the mean relative gain.}
\label{tab:aggregate-relative-gains}
\sbox{\vjSupplementTableBox}{%
\begin{tabular}{@{}lrrrrr@{}}\toprule
Encoder & $N$ & Source (\%) & Transfer (\%) & Gain (pp) & Relative gain (\%)\\\midrule
LLaVA & 26,325 & 52.05 & 74.66 & 22.61 & 43.45 \\
InternVL & 26,325 & 58.53 & 76.32 & 17.79 & 30.38 \\
Qwen & 26,325 & 76.00 & 87.40 & 11.40 & 15.00 \\
SigLIP2 & 24,101 & 40.00 & 68.97 & 28.97 & 72.41 \\
\bottomrule\end{tabular}
}
\ifdim\wd\vjSupplementTableBox>\textwidth
\resizebox{\textwidth}{!}{\usebox{\vjSupplementTableBox}}%
\else\usebox{\vjSupplementTableBox}\fi

\end{table*}
Using the unrounded measurements gives a mean relative gain of 40.31\%. This is an average across encoder-level changes; percentage-point gains and pooled question accuracy are reported separately.

\subsection{Native reference and score diagnostics}
Table~\ref{tab:full-reference} compares Qwen transfer with native vision using identical candidates. Probability metrics use raw candidate probabilities. On image-free ScienceQA, every external route preserves centered candidate scores exactly and answers 2,075 of 2,224 items correctly. This checks the bypass implementation, not language retention in image-containing prompts.

\begin{table*}[tp]
\centering\small
\setlength{\tabcolsep}{4pt}
\caption{Full-split comparison with the same public 27B receiver. CE, GoldP and ECE use raw candidate probabilities.}
\label{tab:full-reference}
\sbox{\vjSupplementTableBox}{%
\begin{tabular}{@{}lrrrrrrrrr@{}}\toprule
Visual input & A-OKVQA & ScienceQA all & IconQA text & IconQA image & AI2D & Overall & CE & GoldP & ECE\\\midrule
External Qwen3-VL & 85.59 & 93.30 & 93.84 & 82.62 & 84.65 & 87.40 & 0.369 & 0.839 & 0.039 \\
Pretrained JEV vision & 87.86 & 93.85 & 95.01 & 85.35 & 86.14 & 89.24 & 0.320 & 0.861 & 0.032 \\
\bottomrule\end{tabular}
}
\ifdim\wd\vjSupplementTableBox>\textwidth
\resizebox{\textwidth}{!}{\usebox{\vjSupplementTableBox}}%
\else\usebox{\vjSupplementTableBox}\fi
\end{table*}

\begin{table}[htbp]
\centering\small
\setlength{\tabcolsep}{4pt}
\caption{Changes relative to native vision on 24,101 image-bearing items. High-confidence losses have native maximum probability at least 0.9.}
\label{tab:score-diagnostics}
\sbox{\vjSupplementTableBox}{%
\begin{tabular}{@{}lrrr@{}}
\toprule
Encoder & Lost & Gained & High-conf.\ lost\\
\midrule
LLaVA & 4,679 & 842 & 3,361\\
InternVL & 4,061 & 660 & 2,818\\
Qwen & 1,452 & 968 & 728\\
SigLIP2 & 5,469 & 674 & 4,064\\
\bottomrule
\end{tabular}
}
\ifdim\wd\vjSupplementTableBox>\columnwidth
\resizebox{\columnwidth}{!}{\usebox{\vjSupplementTableBox}}%
\else\usebox{\vjSupplementTableBox}\fi
\end{table}

\begin{table}[htbp]
\centering\small
\setlength{\tabcolsep}{4pt}
\caption{Image intervention accuracy on 24 common diagnostic items per encoder. All share the same no-image 27B route.}
\label{tab:image-intervention-main}
\sbox{\vjSupplementTableBox}{%
\begin{tabular}{@{}lrrrr@{}}
\toprule
Encoder & Original & White & Wrong & No image\\
\midrule
LLaVA   & 70.83 & 33.33 & 41.67 & 37.50\\
InternVL& 79.17 & 37.50 & 50.00 & 37.50\\
Qwen    & 91.67 & 45.83 & 45.83 & 37.50\\
SigLIP2 & 70.83 & 41.67 & 54.17 & 37.50\\
\bottomrule
\end{tabular}
}
\ifdim\wd\vjSupplementTableBox>\columnwidth
\resizebox{\columnwidth}{!}{\usebox{\vjSupplementTableBox}}%
\else\usebox{\vjSupplementTableBox}\fi
\end{table}

Among 18,264 native-correct answers with raw confidence at least 0.9, retention is 81.60\%, 84.57\%, 96.01\% and 77.75\% for LLaVA, InternVL, Qwen and SigLIP2. IconQA image-choice contributes 608 of Qwen's 728 high-confidence losses. Across its 1,452 native-correct losses, the median gold-minus-best-distractor margin changes from 2.342 to $-1.211$. These post-hoc strata locate remaining failures without identifying their source.

Parsing alone cannot explain Qwen's aggregate source comparison. The external route gains 4,299 answers and loses 1,298, for a net 3,001. Crediting the source with all 457 invalid generated answers still leaves a 9.66 pp gain, while capacity and preprocessing remain uncontrolled.

\noindent\textbf{Image dependence.} Table~\ref{tab:image-intervention-main} compares original, white, mismatched and omitted images with text and candidates fixed. Physical white pixels differ from zero features and omitted prefixes. Mismatched-image accuracy retains original labels and measures sensitivity, not counterfactual correctness. SigLIP2 accuracy drops from 70.83\% to 37.50\% without images.

\subsection{Centered score changes and native margins}
For native and external score vectors $s^N,s^E\in\mathbb R^K$, define centered scores $\widetilde s=s-K^{-1}\sum_k s_k\mathbf 1$, discrepancy $\epsilon=\|\widetilde s^E-\widetilde s^N\|_\infty$, and native top-two gap $\gamma$. If $2\epsilon<\gamma$, the native top candidate is retained: for native winner $a$ and every $j\ne a$, $\widetilde s^E_a-\widetilde s^E_j\geq\gamma-2\epsilon>0$. This sufficient check uses the two already computed score vectors. It holds for 18,908 of Qwen's 24,101 image-bearing questions (78.45\%), and none changes the top candidate. Its failure does not determine whether an answer changes.

The audit is post-hoc at locked checkpoints. It describes the relationship between the realized score discrepancy and native decision margin, rather than certifying an unseen input. For A-OKVQA, Qwen transfer loses 52 native-correct answers and gains 26; seven losses have high native confidence. These native-vision contrasts are separate from the source-generation comparison.

\section{Spatial Mapping and Transfer Controls}\label{sec:token-transfer-audit}

\subsection{Cross-encoder geometry audit}
The original reserved cohort has 80 questions each from A-OKVQA, ScienceQA and IconQA text, excluding known interface-fitting/selection UIDs but drawn from historical TRAIN data. Flat and grid-aware fits share initialization, budget and selection within encoder. LLaVA, InternVL and SigLIP2 start from historical weights previously fitted with geometry; they do not estimate an advantage over a fully optimized linear fit from scratch.

Mean normalized slot distance falls from 0.495 to 0.019 for LLaVA, 0.313 to 0.033 for InternVL and 0.316 to 0.037 for SigLIP2. Qwen's grids coincide and both distances are zero. Table~\ref{tab:transfer-mapping} reports answer accuracy. LLaVA's flat mapping assigns 20.27\% of weight to padding, removed by valid-region geometry.

\begin{table}[htbp]
\centering\small
\setlength{\tabcolsep}{4pt}
\caption{Accuracy on the original 240-question audit. Fits share initialization, budget and selection within encoder. Deltas are paired pp with 95\% cluster intervals.}
\label{tab:transfer-mapping}
\sbox{\vjSupplementTableBox}{%
\begin{tabular}{@{}lrrr@{}}
\toprule
Encoder & Flat 1D & Grid-aware & $\Delta$ [95\% CI] \\
\midrule
LLaVA    & 71.25 & \textbf{80.42} & $+9.17$ [4.17, 14.17] \\
InternVL & 72.92 & \textbf{81.25} & $+8.33$ [3.75, 12.92] \\
SigLIP2  & 71.25 & 75.00          & $+3.75$ [$-0.42$, 7.92] \\
Qwen     & 92.50 & 92.50          & $0.00$ [0.00, 0.00] \\
\bottomrule
\end{tabular}
}
\ifdim\wd\vjSupplementTableBox>\columnwidth
\resizebox{\columnwidth}{!}{\usebox{\vjSupplementTableBox}}%
\else\usebox{\vjSupplementTableBox}\fi
\end{table}

\begin{table*}[tp]
\centering\small
\setlength{\tabcolsep}{4pt}
\caption{Geometry audit on the same 240 items. Distance is the per-image mean of the slot distances, averaged over images. Accuracy changes compare selected geometry and linear checkpoints. Intervals are paired cluster-bootstrap intervals, unadjusted.}
\label{tab:token-distance}
\sbox{\vjSupplementTableBox}{%
\begin{tabular}{@{}lrrrr@{}}
\toprule
Encoder & Linear distance & Geometry distance & Gained/lost & Accuracy change (pp) \\
\midrule
Qwen & 0.000 & 0.000 & 0/0 & 0.00 [0.00, 0.00] \\
LLaVA & 0.495 & 0.019 & 30/8 & +9.17 [4.17, 14.17] \\
InternVL & 0.313 & 0.033 & 27/7 & +8.33 [3.75, 12.92] \\
SigLIP2 & 0.316 & 0.037 & 19/10 & +3.75 [$-0.42$, 7.92] \\
\bottomrule
\end{tabular}
}
\ifdim\wd\vjSupplementTableBox>\textwidth
\resizebox{\textwidth}{!}{\usebox{\vjSupplementTableBox}}%
\else\usebox{\vjSupplementTableBox}\fi

\end{table*}

\subsection{Fixed-weight replication}\label{sec:fixed-weight-replication}\label{sec:two-dimensional-controls}
We hash-select another 80 image-bearing items each from AI2D, ScienceQA and IconQA text, excluding listed fitting and earlier diagnostic UIDs and RGB hashes. All mappings share LLaVA features, normalization, affine weights, receiver slots, candidates and the frozen 27B scorer. Padded bilinear uses the stitched grid; cropping restricts it to valid centers; processor coordinates use resize/tile metadata and overview fallback. The shifted arm permutes processor-mapped vectors horizontally without changing their values.

\begin{table*}[tp]
\centering\small
\setlength{\tabcolsep}{4pt}
\caption{Fixed-weight LLaVA controls on 240 questions. Margin is gold minus strongest distractor; displacement uses normalized image coordinates; overlap compares eight nearest neighbors.}
\label{tab:fixed-weight-replication}
\sbox{\vjSupplementTableBox}{%
\begin{tabular}{@{}lrrrr@{}}
\toprule
Mapping & Acc.\ (\%) & Margin & Displ. & Overlap \\
\midrule
Flat 1D & 70.42 & 2.242 & 0.484 & 0.086 \\
Padded bilinear & 79.17 & 3.170 & 0.070 & 0.248 \\
Cropped bilinear & 82.08 & 3.384 & 0.020 & 0.275 \\
Processor coords. & 81.67 & 3.357 & 0.019 & 0.277 \\
Shifted processor & 77.08 & 3.079 & 0.499 & 0.155 \\
\bottomrule
\end{tabular}
}
\ifdim\wd\vjSupplementTableBox>\textwidth
\resizebox{\textwidth}{!}{\usebox{\vjSupplementTableBox}}%
\else\usebox{\vjSupplementTableBox}\fi
\end{table*}

Cropping exceeds flat 1D by 11.67 pp ($[6.67,16.67]$). Processor coordinates differ from cropping by $-0.42$ pp ($[-2.92,2.08]$), providing no measured advantage over ordinary 2D cropping. Shifting the same vectors loses 4.58 pp ($[1.25,8.33]$) and reduces the mean gold margin by 0.278. Intervals resample question-image clusters at fixed weights.

A DCT-hash screen against 2,452 historical images flags matches at Hamming distance at most six, confirmed when mean RGB distance at $32\times32$ is at most 0.05 on a unit scale. Forty-six items meet both thresholds. On the other 194, cropping exceeds flat 1D by 12.89 pp ($[7.22,18.56]$), while shifting lowers the margin by 0.272 ($[0.114,0.455]$). This post-hoc check covers listed full-frame images, not foundation-model pretraining.

\subsection{Matched interface fitting and held-out tests}\label{sec:prospective-transfer}
We fixed the test manifest, feature taps, maps, seeds, training order rule, and analysis contrasts before scoring. The procedural test comprises 60 label-changing image pairs. In each pair, the question and ordered choices stay fixed and one image property changes the answer. Each of relative position, object count, and text recognition contributes ten regular and ten stress pairs. The stress images have aspect ratios between 2.4 and 3.7, alternating between landscape and portrait. This group tests the full input condition, which includes smaller relative objects or type as well as changes in the tile and padding layout. Separately, we select a balanced 80-item VSR test subset by UID hash~\cite{liu2023spatial}. We exclude previously listed UIDs and exact RGB matches and screen against 4,166 available historical fitting and evaluation images for near-duplicates. The VSR subset uses public labels. Historical V3 evaluations and foundation-model exposure are outside the independence claim for this public dataset.

\noindent\textbf{Matched interface fitting.} Each encoder uses its locked feature tap and the same 256 training images. We fit new affine projections to the frozen native 27B target embeddings using normalized MSE, with 64 AdamW updates, batch size four, and learning rate 0.001. The arms within each of seeds 13, 29, and 47 share initialization and example order. We score the final update. For LLaVA, the additional learned arm starts from cropped bilinear and adds a shared nine-weight local kernel and a bounded scalar residual coefficient. This arm has ten extra trainable scalars. The crop-versus-coordinate comparison changes only the mapping operator and uses the same parameter count. All readouts share the receiver and candidate prompts. We batch views in groups of four and use the same group size for every method. For the fixed-weight perturbation, we freeze the seed-13 cropped fit and either change its sampler or permute the existing vectors horizontally.

On stress images, processor coordinates improve over cropped bilinear in all three seeds. The mean difference is 3.33 pp (95\% CI $[1.67,5.00]$). Both-correct accuracy on the stress pairs increases by 4.44 pp (CI $[1.11,7.78]$). The ordinary-aspect and VSR accuracy differences are $+0.56$ pp (CI $[-1.67,2.78]$) and $-2.50$ pp (CI $[-5.42,0.42]$). In a secondary analysis, the stress-minus-regular difference in the mapping effect is 2.78 pp (CI $[0.00,5.56]$). The learned local blend changes stress accuracy by $+1.67$ pp (CI $[0.00,3.33]$). Intervals resample paired image clusters within task and hold the three fits fixed.

\noindent\textbf{Slot intervention at fixed weights.} Substituting processor coordinates into the seed-13 cropped fit changes stress accuracy by $+3.33$ pp (CI $[0.00,8.33]$). Shifting the existing vectors changes its accuracy by 0.00 pp (CI $[-5.00,5.00]$) and reduces the gold score margin by 0.491 (CI $[0.144,0.976]$). Figure~\ref{fig:prospective-slot-shift} shows the first stress relation pair in the locked manifest. In its first image, the mean source-to-slot distance increases from 0.017 to 0.499, and overlap with the eight nearest native feature neighbors decreases from 14.56\% to 11.88\%. The scorer retains both correct choices for this example, while both margins decline.
\begin{table}[htbp]
\centering\small
\setlength{\tabcolsep}{4pt}
\caption{LLaVA accuracy (\%) averaged over three matched fits. The stress group contains 30 image pairs. Table~\ref{tab:stress-seeds} separates the fits and shows their paired transitions.}
\label{tab:prospective-geometry}
\sbox{\vjSupplementTableBox}{%
\begin{tabular}{@{}lrrrr@{}}
\toprule
Subset & Flat & Crop & Coords. & Learned \\
\midrule
Regular & 45.56 & 75.00 & 75.56 & 75.56 \\
Stress & 50.00 & 72.78 & 76.11 & 74.44 \\
VSR & 52.08 & 69.58 & 67.08 & 69.17 \\
\bottomrule
\end{tabular}
}
\ifdim\wd\vjSupplementTableBox>\columnwidth
\resizebox{\columnwidth}{!}{\usebox{\vjSupplementTableBox}}%
\else\usebox{\vjSupplementTableBox}\fi

\end{table}
\begin{figure*}[tp]
\centering
\includegraphics[width=\textwidth]{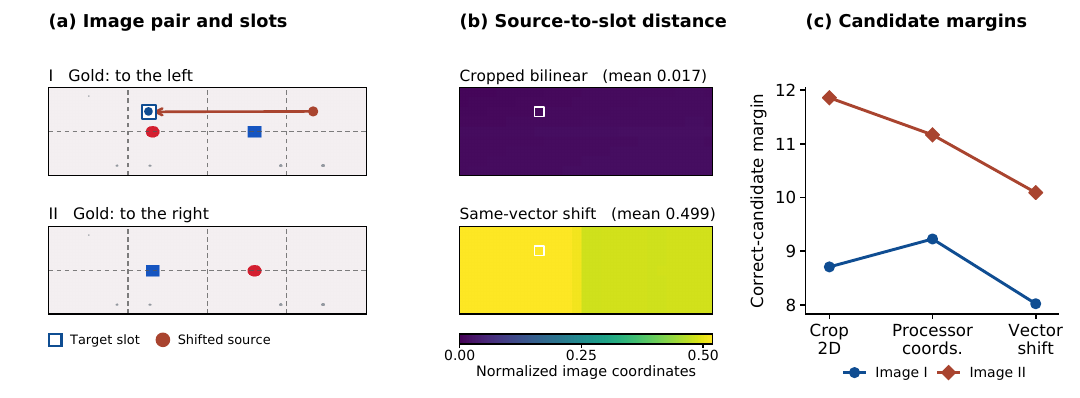}
\caption{Measured LLaVA slot intervention. Both images ask whether the red circle is to the left or right of the blue square. Dashed lines show source tile boundaries. The arrow connects a shifted weighted source location to its assigned slot in Image I. The heatmaps measure mean weighted distance per slot using the actual token maps. The candidate margins use the same fitted projection and frozen receiver across conditions.}
\label{fig:prospective-slot-shift}
\end{figure*}

\subsection{Seed sensitivity and per-pair outcomes}\label{sec:stress-seed-sensitivity}
Table~\ref{tab:stress-seeds} reports the same 60 images and 30 image pairs for every fit. Across three seeds, six distinct images change from incorrect to correct and none change in the opposite direction. All six gains occur on text recognition items. The two-image criterion improves in four seed--pair evaluations. The image-pair bootstrap in Sec.~\ref{sec:prospective-transfer} holds the three fitted interfaces fixed. As a sensitivity check, we additionally draw three paired fitted seeds with replacement per bootstrap replicate, sharing the drawn seed indices across all sampled images, and resample whole image pairs within task. Over 10,000 replicates, the 95\% percentile interval is $[0.56,6.67]$ pp for image accuracy and $[0.00,10.00]$ pp for the both-correct rate. Leaving out one seed at a time gives image-accuracy gains between 2.50 and 4.17 pp. The three observed seeds provide a limited estimate of fit variability.
\begin{table*}[tp]
\centering\small
\setlength{\tabcolsep}{4pt}
\caption{Matched LLaVA fits on the original stress set. Gains and losses compare processor coordinates with cropped bilinear. Accuracies use 60 images. Pair transitions use the both-correct criterion over 30 pairs.}
\label{tab:stress-seeds}
\sbox{\vjSupplementTableBox}{%
\begin{tabular}{@{}rrrrrrr@{}}
\toprule
Seed & Crop (\%) & Coords. (\%) & Gain & Loss & Pair gain & Pair loss \\
\midrule
13 & 71.67 & 75.00 & 2 & 0 & 1 & 0 \\
29 & 75.00 & 76.67 & 1 & 0 & 1 & 0 \\
47 & 71.67 & 76.67 & 3 & 0 & 2 & 0 \\
\bottomrule
\end{tabular}
}
\ifdim\wd\vjSupplementTableBox>\textwidth
\resizebox{\textwidth}{!}{\usebox{\vjSupplementTableBox}}%
\else\usebox{\vjSupplementTableBox}\fi

\end{table*}
\begin{table}[htbp]
\centering\small
\setlength{\tabcolsep}{4pt}
\caption{LLaVA processor coordinates versus cropped bilinear on the original matched-fit test. Accuracy is averaged over three fits. Intervals resample image clusters at fixed fits.}
\label{tab:spatial-stress-main}
\sbox{\vjSupplementTableBox}{%
\begin{tabular}{@{}lrrr@{}}
\toprule
Subset & Crop (\%) & Coords. (\%) & $\Delta$ pp [95\% CI] \\
\midrule
Regular & 75.00 & 75.56 & $+0.56$ [$-1.67$, 2.78] \\
Stress & 72.78 & 76.11 & $+3.33$ [1.67, 5.00] \\
VSR & 69.58 & 67.08 & $-2.50$ [$-5.42$, 0.42] \\
\bottomrule
\end{tabular}
}
\ifdim\wd\vjSupplementTableBox>\columnwidth
\resizebox{\columnwidth}{!}{\usebox{\vjSupplementTableBox}}%
\else\usebox{\vjSupplementTableBox}\fi

\end{table}
\begin{table*}[tp]
\centering\small
\setlength{\tabcolsep}{4pt}
\caption{All 30 original stress pairs. Each entry gives the correctness bits for image variants 0 and 1 before and after replacing cropped bilinear with processor coordinates. A star marks a changed pair.}
\label{tab:stress-pair-record}
\sbox{\vjSupplementTableBox}{%
\begin{tabular}{@{}rccc@{\hspace{10pt}}ccc@{\hspace{10pt}}ccc@{}}
\toprule
& \multicolumn{3}{c}{Relation} & \multicolumn{3}{c}{Counting} & \multicolumn{3}{c}{Text recognition} \\
\cmidrule(lr){2-4}\cmidrule(lr){5-7}\cmidrule(lr){8-10}
Pair & 13 & 29 & 47 & 13 & 29 & 47 & 13 & 29 & 47 \\
\midrule
00 & $11\to11$ & $11\to11$ & $11\to11$ & $01\to01$ & $01\to01$ & $01\to01$ & $01\to01$ & $11\to11$ & $10\to11^{*}$ \\
01 & $11\to11$ & $11\to11$ & $11\to11$ & $01\to01$ & $01\to01$ & $01\to01$ & $11\to11$ & $11\to11$ & $01\to11^{*}$ \\
02 & $11\to11$ & $11\to11$ & $11\to11$ & $01\to01$ & $01\to01$ & $01\to01$ & $00\to10^{*}$ & $01\to01$ & $01\to01$ \\
03 & $11\to11$ & $11\to11$ & $11\to11$ & $01\to01$ & $01\to01$ & $01\to01$ & $00\to00$ & $01\to01$ & $00\to01^{*}$ \\
04 & $11\to11$ & $11\to11$ & $11\to11$ & $01\to01$ & $01\to01$ & $01\to01$ & $11\to11$ & $11\to11$ & $11\to11$ \\
05 & $11\to11$ & $11\to11$ & $11\to11$ & $01\to01$ & $01\to01$ & $01\to01$ & $11\to11$ & $01\to11^{*}$ & $11\to11$ \\
06 & $11\to11$ & $11\to11$ & $11\to11$ & $01\to01$ & $01\to01$ & $01\to01$ & $01\to11^{*}$ & $01\to01$ & $10\to10$ \\
07 & $11\to11$ & $11\to11$ & $11\to11$ & $01\to01$ & $01\to01$ & $01\to01$ & $11\to11$ & $11\to11$ & $11\to11$ \\
08 & $11\to11$ & $11\to11$ & $11\to11$ & $01\to01$ & $01\to01$ & $01\to01$ & $11\to11$ & $11\to11$ & $10\to10$ \\
09 & $11\to11$ & $11\to11$ & $11\to11$ & $01\to01$ & $01\to01$ & $01\to01$ & $10\to10$ & $01\to01$ & $11\to11$ \\
\bottomrule
\end{tabular}
}
\ifdim\wd\vjSupplementTableBox>\textwidth
\resizebox{\textwidth}{!}{\usebox{\vjSupplementTableBox}}%
\else\usebox{\vjSupplementTableBox}\fi

\end{table*}

\label{sec:round3-controls}
\subsection{Crossed canvas and scale controls}\label{sec:factorial-geometry}
We render 16 new scene clusters per task for relative position, object count, and text recognition, with two answer-changing variants per scene. Each task crosses two canvas conditions ($384\times384$ and $1216\times384$) with two object or font sizes. At a fixed size the wide canvas preserves the content geometry and object size in pixels, translates that content horizontally, and adds an asymmetric border. The resulting change in relative size and processor tiling is part of this treatment. The separate scale factor varies circle/square radii from 32 to 17 pixels, triangle half-widths from 21 to 12 pixels, and nominal font sizes from 58 to 32 pixels. We reuse all three fitted cropped and processor-coordinate affine interfaces from Sec.~\ref{sec:prospective-transfer} with no further training. The three tasks share the design, while each uses distinct scene clusters.

For the photo control, 48 photographs are selected by seeded UID hash from the earlier VSR cohort. Each image is resized within a $640\times512$ box before creating two views. The tight view contains the complete resized content. The bordered view adds asymmetric grey side margins. The shared content pixels are identical. This tests framing on the same photographs, without removing scene content or forming a new independent VSR split.

Accuracy and margin contrasts pair each scene across all conditions. The crossed intervals resample scenes and the three paired fits. A degenerate accuracy interval for relation or count reflects zero observed differences in this cohort. The OCR interaction between the aspect and font-size contrasts is $-11.46$ pp (95\% crossed interval $[-23.96,1.04]$). For relation, the wide-minus-square change in the margin effect is $+0.197$ (interval $[-0.001,0.444]$). On photographs, tight-view crop and coordinate accuracies are both 75.00\%, and the bordered-view accuracies are 69.44\% and 70.14\%. The border-minus-tight effect is $+0.69$ pp (interval $[-6.25,9.72]$), with a margin change of $+0.051$ (interval $[-0.113,0.213]$). These secondary contrasts are descriptive and unadjusted for multiplicity.
\begin{table*}[tp]
\centering\small
\setlength{\tabcolsep}{4pt}
\caption{Crossed layout and scale test. Each square/wide and large/small cell shows cropped-bilinear/processor-coordinate accuracy (\%). The final columns report how the advantage of processor coordinates changes with canvas or size, in pp, with 95\% sensitivity intervals. Each task has 16 scene clusters with two answers per cell.}
\label{tab:factorial-geometry}
\sbox{\vjSupplementTableBox}{%
\begin{tabular}{@{}lrrrrrr@{}}
\toprule
Task & Square/large & Square/small & Wide/large & Wide/small & Wide minus square & Small minus large \\
\midrule
Relation & 100.00/100.00 & 100.00/100.00 & 100.00/100.00 & 100.00/100.00 & +0.00 $[0.00,0.00]$ & +0.00 $[0.00,0.00]$ \\
Count & 50.00/50.00 & 50.00/50.00 & 50.00/50.00 & 50.00/50.00 & +0.00 $[0.00,0.00]$ & +0.00 $[0.00,0.00]$ \\
Text recognition & 75.00/71.88 & 71.88/75.00 & 70.83/72.92 & 70.83/67.71 & -0.52 $[-8.33,7.81]$ & +0.52 $[-7.29,9.90]$ \\
\bottomrule
\end{tabular}
}
\ifdim\wd\vjSupplementTableBox>\textwidth
\resizebox{\textwidth}{!}{\usebox{\vjSupplementTableBox}}%
\else\usebox{\vjSupplementTableBox}\fi

\end{table*}

\subsection{Decision retention across external encoders}\label{sec:prospective-retention}
Table~\ref{tab:prospective-retention} compares the four locked transfer checkpoints with the same 27B receiver using native vision. The native scores reproduce exactly across all four evaluations. Native vision reaches 99.17\% on the procedural set and 81.25\% on VSR. The same receiver without images reaches 50.00\% and 57.50\%. Retention measures the fraction of native-correct answers that the locked interface preserves. On the procedural set, the four locked interfaces gain one answer each and lose 17, 11, one, and nine, respectively, in table order. On VSR, their gained/lost counts are 3/3, 2/3, 1/2, and 1/6.

The Qwen source and receiver grids agree on all 200 questions, and flat and 2D fitting give the same accuracy in each seed. On the procedural set, 2D fits improve over flat fits by 26.11, 27.50, and 23.89 pp for LLaVA, InternVL, and SigLIP2, respectively. On VSR, the corresponding gains are 17.50, 17.50, and 16.67 pp. These contrasts hold the fitting budget and receiver fixed. The locked LLaVA route answers every relation item correctly but only 65.00\% of counting items, compared with 100\% for native vision. This separates successful spatial-order transfer from preservation of the local evidence needed for counting.
\begin{table*}[tp]
\centering\small
\setlength{\tabcolsep}{4pt}
\caption{Decision retention (\%) on the locked prospective and VSR tests. \emph{Locked} is the checkpoint used in the main benchmark. Retention and both-correct rates use the locked checkpoint. The independently fitted 2D columns report the accuracy mean and sample SD over three seeds.}
\label{tab:prospective-retention}
\sbox{\vjSupplementTableBox}{%
\begin{tabular}{@{}lrrrrrrr@{}}
\toprule
& \multicolumn{4}{c}{Procedural (120 images, 60 pairs)} & \multicolumn{3}{c}{VSR (80 images)} \\
\cmidrule(lr){2-5}\cmidrule(lr){6-8}
Encoder & Locked & Retention & Both correct & 2D fit & Locked & Retention & 2D fit \\
\midrule
LLaVA & 85.83 & 85.71 & 71.67 & 73.89 $\pm$ 0.96 & 81.25 & 95.38 & 69.58 $\pm$ 1.91 \\
InternVL & 90.83 & 90.76 & 81.67 & 86.67 $\pm$ 4.41 & 80.00 & 95.38 & 76.67 $\pm$ 0.72 \\
Qwen & 99.17 & 99.16 & 98.33 & 98.06 $\pm$ 0.96 & 80.00 & 96.92 & 82.08 $\pm$ 1.44 \\
SigLIP2 & 92.50 & 92.44 & 85.00 & 78.89 $\pm$ 1.73 & 75.00 & 90.77 & 72.50 $\pm$ 1.25 \\
\bottomrule
\end{tabular}
}
\ifdim\wd\vjSupplementTableBox>\textwidth
\resizebox{\textwidth}{!}{\usebox{\vjSupplementTableBox}}%
\else\usebox{\vjSupplementTableBox}\fi

\end{table*}

\subsection{Encoders excluded from rule development}\label{sec:heldout-encoder}\label{sec:vsr-replication}
DINOv2 flat and 2D ridge interfaces~\cite{oquab2023dinov2} share 256 fitting images, 45,457 native slots and regularization. Differing full-image grids select 2D resampling before pair scores are read. On 128 natural ScienceQA/IconQA pairs, both-correct accuracy rises from 27.34\% to 51.56\%; on 64 same-label pairs it rises from 43.75\% to 57.81\%. These public splits were previously evaluated.

We also test DINOv2 and SmolVLM-500M on 120 hash-selected VSR statements, balanced by label with distinct RGB hashes. This is a subset: the server lacks images for 133 official statements. No selected image triggers the stated perceptual screen. SmolVLM uses frozen 768-dimensional pre-connector features and $512\times512$ inputs. Within encoder/seed, both mappings share 256 fitting images, parameter count, initialization, order and 64 updates of batch four. Native moments standardize the MSE loss; final steps and mapping rules are fixed before scoring.

\begin{table}[htbp]
\centering\small
\setlength{\tabcolsep}{4pt}
\caption{Three-seed VSR accuracy on 120 statements. Native and no-image 27B score 84.17\% and 46.67\%.}
\label{tab:vsr-replication}
\sbox{\vjSupplementTableBox}{%
\begin{tabular}{@{}lrrrr@{}}
\toprule
Encoder & Seed & Flat 1D & Bilinear 2D & $\Delta$ (pp) \\
\midrule
DINOv2 & 13 & 54.17 & 66.67 & $+12.50$ \\
       & 29 & 55.83 & 69.17 & $+13.33$ \\
       & 47 & 55.83 & 68.33 & $+12.50$ \\
\midrule
SmolVLM & 13 & 58.33 & 70.83 & $+12.50$ \\
        & 29 & 55.83 & 67.50 & $+11.67$ \\
        & 47 & 57.50 & 71.67 & $+14.17$ \\
\bottomrule
\end{tabular}
}
\ifdim\wd\vjSupplementTableBox>\columnwidth
\resizebox{\columnwidth}{!}{\usebox{\vjSupplementTableBox}}%
\else\usebox{\vjSupplementTableBox}\fi
\end{table}

Mean 2D gain is 12.78 pp for each encoder, with paired item-bootstrap intervals $[5.83,19.72]$ for DINOv2 and $[5.00,20.56]$ for SmolVLM. All six 2D fits exceed no-image scoring and remain below native vision. This is a common feature-only protocol, separate from the four locked full-benchmark recipes.

\subsection{An archived token-to-decision trace}\label{sec:token-fingerprint}
Figure~\ref{fig:token-fingerprint} uses one of the five previously exported examples. We select the example to illustrate a correction after cropping, rather than to estimate aggregate accuracy. The native-image feature mean is subtracted from both native and transferred embeddings before computing the displayed cosine matrices. The same centre and colour scale are used in all arms. Attention is averaged over 24 heads at layer 63, from the final prompt position for the labelled candidate, and normalized over image tokens. It is a descriptive readout, not an attribution of causal importance.

Cropping changes the recorded prediction from bucket to the labelled boat. The native-centred same-slot cosine increases from 0.310 to 0.387. Coordinate mapping reaches 0.390. Permuting the coordinate-mapped vectors lowers this cosine to $-0.016$, while preserving a correct answer with gold probability 0.994. We verify exact equality between the shifted features and the saved permutation of coordinate features. Thus the illustration links changes in correspondence to the scored decisions and also shows why lower correspondence alone need not imply a wrong answer.
\begin{figure*}[tp]
\centering
\includegraphics[width=\textwidth]{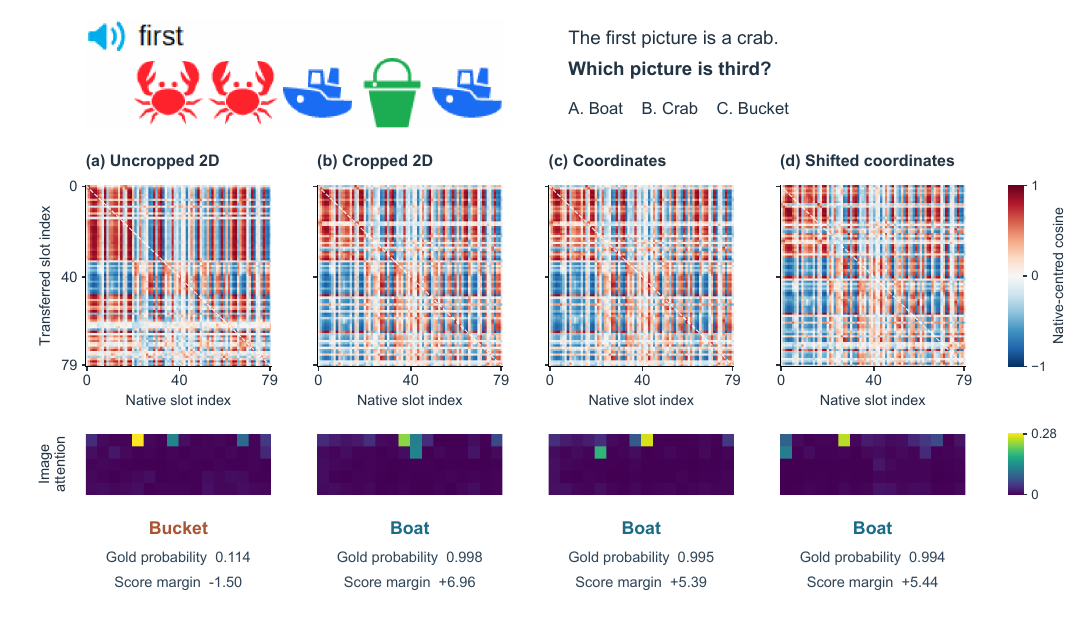}
\caption{\textbf{Spatial correspondence, internal readout and candidate decisions.} One archived IconQA illustration at fixed interface and receiver weights. Top matrices compare every transferred slot with every native slot after subtracting the native-image mean. The diagonal marks matching slot indices. The lower maps show image-normalized, head-mean attention for the labelled candidate. Predictions, gold probabilities and margins are computed from the archived scores. The last two columns contain exactly the same injected vectors in different slots; attention changes are descriptive.}
\label{fig:token-fingerprint}
\end{figure*}

\section{Feature Probes and Visual-Evidence Interventions}\label{sec:supp-probes}

\subsection{Rendered scenes and stage-probe protocol}\label{sec:round4-controls}
A deterministic renderer with seed 202611104 generates 288 images in 72 distinct procedural scenes. Each scene yields counts two, three, four, and five, with a randomized candidate order shared within scene. The canvas, rectangle, placements, and distractors outside the rectangle vary by scene. The two- and four-object variants share background pixels, distractors, marker placement, and the same first two triangles. The four-object variant adds two instances. Left/right questions ask about a separate red circle and blue square. Each scene has both directions, and the 2/4 count-changing pair has the same direction. The splits contain 32 training, 16 calibration, and 24 test scenes. The held-out evaluation contains 48 binary counting items and 96 items each for four-way counting and spatial relation. Qwen transfer, native vision, and LLaVA transfer use the same frozen Open-Jev 27B receiver.

\subsection{Staged count and relation probes}
We capture five tensors on the actual locked LLaVA path. These are the source encoder before its native projector, the projected source tap, the bridge LayerNorm output, the actual resampler output, and the calibrated affine output $Z$. Every stage uses the same pooling rule, concatenating the channel means, standard deviations, maxima, and differences between the first and last sequence halves. We fit channel standardization, whitening of 32 principal components, and a ridge linear readout with penalty one on the 128 training images. The left/right and four-way count targets use separate fits of the same capacity. For two/four classification, we restrict the same four-way probe to those two logits. The learned bridge does not change. Its moment-scaled affine projection has rank 1152 across 1152 input dimensions (smallest and largest singular values 0.070 and 25.370). The real-valued affine map is injective on its input channels. The observed probe differences depend on feature geometry, pooling, and fit, and the receiver casts its inputs to its working precision.
\begin{table}[htbp]
\centering\small
\setlength{\tabcolsep}{4pt}
\caption{Matched linear probe accuracy (\%) on held-out scenes. The same budget is used at each feature stage.}
\label{tab:count-stage-probes}
\sbox{\vjSupplementTableBox}{%
\begin{tabular}{@{}lrrr@{}}
\toprule
Feature & Two/four & Two to five & Left/right \\
\midrule
Before native projector & 89.58 & 54.17 & 51.04 \\
Source tap & 89.58 & 62.50 & 95.83 \\
After LayerNorm & 91.67 & 54.17 & 56.25 \\
After resampling & 95.83 & 62.50 & 71.88 \\
After affine projection & 93.75 & 63.54 & 98.96 \\
\bottomrule
\end{tabular}
}
\ifdim\wd\vjSupplementTableBox>\columnwidth
\resizebox{\columnwidth}{!}{\usebox{\vjSupplementTableBox}}%
\else\usebox{\vjSupplementTableBox}\fi

\end{table}

\subsection{Object-region grafts and reciprocal replacements}\label{sec:count-slot-swap}
On 128 rendered counting images, with 64 examples per answer, we also evaluate the four locked interfaces and native vision. For each target triangle inside the rectangle, we rank receiver cells by the number of true triangle pixels they overlap and take up to four cells. After taking the union, we match each selected cell to the nearest available background cell whose pixels are at least 98\% uniform background. We replace the same number of slots in the object and background conditions, with a mean of 9.41 slots per image. We graft native vectors into the locked LLaVA route and perform the reciprocal replacement in the native route. The question, candidates, positions, scoring weights, and all other slots stay fixed. Object masks come from the renderer and supply oracle locations for this diagnostic.

Compared with background grafts, object grafts correct 35 images and lose two (net $+25.78$ pp, 95\% CI $[19.53,31.25]$). The gold margin rises by 5.159 (CI $[4.324,5.933]$). In the reciprocal contrast, replacing native object slots loses 12 correct decisions and gains none relative to replacing background slots ($-9.38$ pp, CI $[-13.28,-5.47]$). The margin decreases by 5.954 (CI $[-6.991,-4.789]$). Intervals resample 16 whole scenes at fixed weights. The background graft itself improves LLaVA by 18.75 pp, consistent with contextual information outside the masked objects. The contrast identifies a larger effect at object locations. Native tokens have contextual receptive fields, and the swap tests the receiving representation after feature extraction, resampling, and projection.

As a geometric proxy, we record for each true instance the largest, over its selected receiver cells, fraction of sampler weight contributed by source patch centers inside the instance's bounding box. The fraction of small instances with nonzero support is 81.77\% for LLaVA, 67.19\% for InternVL, 36.46\% for Qwen, and 50.00\% for SigLIP2. This uses processor-coordinate geometry for LLaVA and regular 2D geometry for the other encoders, separate from the locked-route predictions. Qwen reaches 100.00\% accuracy despite its lower center-coverage proxy. Center overlap alone cannot explain the ranking across encoders because patch extent and contextual features are unmeasured.
\begin{table}[htbp]
\centering\small
\setlength{\tabcolsep}{4pt}
\caption{Counting accuracy (\%) on 128 rendered images with 64 examples per answer. Graft inserts native features into the locked LLaVA route. Reverse inserts LLaVA features into the native route.}
\label{tab:count-slot-swap}
\sbox{\vjSupplementTableBox}{%
\begin{tabular}{@{}lrrr@{}}
\toprule
Vision / swap & Both classes & Two & Four \\
\midrule
LLaVA & 52.34 & 4.69 & 100.00 \\
InternVL & 75.00 & 50.00 & 100.00 \\
Qwen & 100.00 & 100.00 & 100.00 \\
SigLIP2 & 75.78 & 51.56 & 100.00 \\
Native & 100.00 & 100.00 & 100.00 \\
Graft background & 71.09 & 42.19 & 100.00 \\
Graft object & 96.88 & 93.75 & 100.00 \\
Reverse background & 100.00 & 100.00 & 100.00 \\
Reverse object & 90.62 & 81.25 & 100.00 \\
\bottomrule
\end{tabular}
}
\ifdim\wd\vjSupplementTableBox>\columnwidth
\resizebox{\columnwidth}{!}{\usebox{\vjSupplementTableBox}}%
\else\usebox{\vjSupplementTableBox}\fi

\end{table}

\subsection{Fixed-mask donor and score-correction controls}
We construct a common object mask using the union of the selected receiver slots for the four instances, taking up to four cells per instance by overlap with rendered target pixels. Both 2/4 images in a scene use this mask. A matched background mask selects the same number of nearby slots with at least 98\% background and identical pixels across the pair. All conditions retain the locked interface output outside the intervention, candidate text, and position indices. Same and opposite-count donors supply their vectors at matching positions. The shuffled condition applies a cyclic shift to the same-image donor vectors within the common mask, preserving the multiset. The neutral donor comes from a uniform canvas at the same resolution and color. The background condition swaps the same number of slots from the same-image donor at the matched background locations. These oracle masks are used only for diagnosis.

Relative to the opposite-count donor, the same-image donor gains 45 and loses 0 correct decisions. The mean gold-margin change is 13.999. Confidence intervals resample 24 scenes with their paired items, with 10,000 replicates and fixed model parameters. Other control contrasts and probes are descriptive. Three workers stopped at the image-pair equality gate because the background fraction threshold alone allowed a small number of differing pixels. We constrained the candidate background pool to cells with identical RGB regions across the pair. Previously scored scenes already passed the equality check and their prediction prefixes remain unchanged. The repaired runs completed the missing scenes. The object masks and weights were unchanged.

\subsection{Bias and source score correction}
For binary counting, we select the additive class intercept that maximizes calibration accuracy, breaking ties by the smallest magnitude. For the four-way task, we fit four class intercepts by minimizing calibration cross-entropy with an $\ell_2$ penalty of 0.01. We form a corrected score $s'_k=s_k+b_k+\alpha r_k$, where $r_k$ is the rank-32 ridge output from the actual source tap. The calibration split selects $\alpha$ from $\{0,0.25,0.5,1,2,4\}$, with the smallest weight used for a tie. The binary and four-way selections are 4 and 4. The source cue alone is evaluated separately to measure how much of the gain requires the receiver. Against the intercept-only control, held-out changes are +12.50 pp ($[2.08, 22.92]$) for binary and +26.04 pp ($[15.62, 36.46]$) for four-way counting. The correction uses no native donor, oracle boxes, or native features. Spatial-relation queries use the unchanged scorer by design. The experiment estimates targeted correction on a fixed count protocol.
\begin{table}[htbp]
\centering\small
\setlength{\tabcolsep}{4pt}
\caption{Fixed-mask donor test on 48 binary questions. Accuracy uses the original image labels. Both donor conditions share the exact object mask.}
\label{tab:fixed-donor}
\sbox{\vjSupplementTableBox}{%
\begin{tabular}{@{}lrrr@{}}
\toprule
Donor / position & Overall (\%) & Two & Four \\
\midrule
Same image / object & 100.00 & 24/24 & 24/24 \\
Opposite count / object & 6.25 & 0/24 & 3/24 \\
Shuffled same image / object & 62.50 & 6/24 & 24/24 \\
Uniform canvas / object & 75.00 & 18/24 & 18/24 \\
Same image / background & 89.58 & 19/24 & 24/24 \\
\bottomrule
\end{tabular}
}
\ifdim\wd\vjSupplementTableBox>\columnwidth
\resizebox{\columnwidth}{!}{\usebox{\vjSupplementTableBox}}%
\else\usebox{\vjSupplementTableBox}\fi

\end{table}
Table~\ref{tab:r4-weight-grid} evaluates every previously fixed fusion weight against the source-only cue on the original held-out scenes. The selected weight is four for both the binary and four-way studies. Other weights are shown as sensitivity analyses. The earlier synthetic-to-photo cue and fusion had the same correctness on all 96 photographs and predicted count four on 94 and 95 photos, respectively.
\begin{table*}[tp]
\centering\small
\setlength{\tabcolsep}{4pt}
\caption{Prior correction weight sweep. Gains and losses are relative to the standalone cue on the same items. The calibration-selected fusion weight is 4.}
\label{tab:r4-weight-grid}
\sbox{\vjSupplementTableBox}{%
\begin{tabular}{@{}lrrrrrr@{}}
\toprule
 & \multicolumn{3}{c}{Binary (48 items)} & \multicolumn{3}{c}{Four-way (96 items)} \\
\cmidrule(lr){2-4}\cmidrule(lr){5-7}
Route & Correct & Gains & Losses & Correct & Gains & Losses \\
\midrule
Frozen receiver & 33 & 5 & 15 & 35 & 6 & 31 \\
Class bias & 38 & 5 & 10 & 34 & 10 & 36 \\
Source cue & 43 & 0 & 0 & 60 & 0 & 0 \\
Fusion weight 0.25 & 40 & 5 & 8 & 36 & 9 & 33 \\
Fusion weight 0.5 & 42 & 5 & 6 & 40 & 9 & 29 \\
Fusion weight 1 & 42 & 5 & 6 & 48 & 9 & 21 \\
Fusion weight 2 & 42 & 5 & 6 & 58 & 9 & 11 \\
Fusion weight 4 & 44 & 4 & 3 & 59 & 7 & 8 \\
\bottomrule
\end{tabular}
}
\ifdim\wd\vjSupplementTableBox>\textwidth
\resizebox{\textwidth}{!}{\usebox{\vjSupplementTableBox}}%
\else\usebox{\vjSupplementTableBox}\fi

\end{table*}

\subsection{Exact-area and cross-image donor controls}
The renderer generates 204 images from 51 scenes using seed 202611105. The training, calibration, and test subsets contain 18, 9, and 24 scenes, respectively. Within a scene, two counts and two area levels form four views. Object colors, canvas, candidate order, distractor placement, and the bounding rectangle stay fixed. Foreground masks are constructed with exact pixel budgets. A separate RGB audit checks the total foreground area and the number of four-connected target components within the rectangle. The two counts have identical total target area at each level. The larger level doubles the total area at each fixed count. All four views of a scene use the same target and background slots. Background slots consist of pixels that are background in every view of the scene.

At each scale, the opposite-count donor comes from the same scene and preserves total foreground area. For the different-image, same-count condition, test scenes form disjoint pairs within each canvas layout, so both partners share image-slot dimensions and target coordinates. The source cue fits an image kernel on training features only. We use 32 training principal components, a radial basis bandwidth set by the median training pair distance, and ridge penalty one. The 96 held-out images contain 48 count-changing pairs and 48 fixed-count area changes. The source-cue margin for four over two increases by 1.436 when count changes at fixed area, and by 0.008 on average when area doubles at fixed count. The frozen LLaVA margin changes by 4.414 and 0.229, respectively. These are signed mean changes. Per-instance scale and arrangement remain available to the cue.

The same-minus-opposite count contrast is +89.58 pp at object slots ($[83.33, 95.83]$) and +45.83 pp at background slots ($[41.67, 48.96]$). Under an opposite-count donor, 91.67\% of predictions follow the donor at object slots and 45.83\% at background slots. The different-image, same-count contrast against the same-image donor is +0.00 pp ($[0.00, 0.00]$). We resample whole scenes for within-scene comparisons and 12 paired scene blocks for cross-scene donors. Intervals use 10,000 replicates and are descriptive.
\begin{table}[htbp]
\centering\small
\setlength{\tabcolsep}{4pt}
\caption{Fixed-mask swaps on 96 equal-area test images. Opposite-count donors match total target area.}
\label{tab:r5-donor}
\sbox{\vjSupplementTableBox}{%
\begin{tabular}{@{}lr@{}}
\toprule
Native donor and receiver slots & Accuracy (\%) \\
\midrule
Same image / object & 97.92 \\
Opposite count / object & 8.33 \\
Same image / background & 100.00 \\
Opposite count / background & 54.17 \\
Different image, same count / object & 97.92 \\
\bottomrule
\end{tabular}
}
\ifdim\wd\vjSupplementTableBox>\columnwidth
\resizebox{\columnwidth}{!}{\usebox{\vjSupplementTableBox}}%
\else\usebox{\vjSupplementTableBox}\fi

\end{table}

\subsection{Cross-encoder counting under geometry change}
We repeat the equal-area study with the four locked external interfaces and the same Open-Jev 27B receiver. Each encoder uses the same descriptor pooling and image-kernel ridge recipe as Sec.~\ref{sec:r5-controls}. The fitting set contains 72 views from 18 original training scenes. We evaluate 96 views from 24 held-out scenes. For each encoder we keep the fitted cue fixed for the geometry shift.

The shifted set contains 96 views of 24 new layouts with changed object shapes, positions, and spacing. Each scene has two counts in two regimes. The equal-area regime holds the exact number of foreground pixels fixed across counts. The same-instance-size regime keeps the two existing objects unchanged in size as two more objects are added. Candidate order and prompt stay fixed across paired views. Candidate order is randomized across scenes, and each scene shares its background distractors across counts. RGB audits verify the number of connected components, total pixels, and matched instance sizes. The remaining individual geometry and arrangement can convey count-relevant information. These tests measure robustness to the specified procedural shift.
\begin{table*}[tp]
\centering\small
\setlength{\tabcolsep}{4pt}
\caption{Counting accuracy (\%) for the frozen receiver and standalone cue. All cues are fitted on the original 72 training views. Each shifted regime contains 48 views.}
\label{tab:r6-count}
\sbox{\vjSupplementTableBox}{%
\begin{tabular}{@{}lrrrrrr@{}}
\toprule
 & \multicolumn{2}{c}{Original held-out} & \multicolumn{2}{c}{Shifted, equal area} & \multicolumn{2}{c}{Shifted, same instance sizes} \\
\cmidrule(lr){2-3}\cmidrule(lr){4-5}\cmidrule(lr){6-7}
Encoder & Frozen & Cue & Frozen & Cue & Frozen & Cue \\
\midrule
LLaVA & 84.38 & 100.00 & 85.42 & 54.17 & 81.25 & 54.17 \\
InternVL & 95.83 & 100.00 & 89.58 & 64.58 & 91.67 & 60.42 \\
SigLIP2 & 98.96 & 100.00 & 89.58 & 70.83 & 89.58 & 68.75 \\
Qwen & 100.00 & 100.00 & 100.00 & 52.08 & 100.00 & 52.08 \\
\bottomrule
\end{tabular}
}
\ifdim\wd\vjSupplementTableBox>\textwidth
\resizebox{\textwidth}{!}{\usebox{\vjSupplementTableBox}}%
\else\usebox{\vjSupplementTableBox}\fi

\end{table*}

\subsection{Probe capacity and training-budget controls}\label{sec:r7-controls}
We compare the source tap used by each locked interface with the image embeddings it supplies to the same Open-Jev 27B receiver. Each stage uses 64 sequence bins and a fixed seeded Gaussian projection to 64 channels, scaled by the inverse square root of the source width. Projections are fixed before fitting. The pooled readouts take the mean, standard deviation, channelwise maximum, and difference between the first and last halves of the bins. The attention readout uses the bin sequence directly with one learned content-dependent pooling head. Feature standardization uses only training data. These controls compare information accessible to the specified compact probes.

The linear ridge, RBF kernel ridge, two-layer MLP and attention readout use the same scene splits and the same label budgets. The full budget contains 72 views from 18 original scenes. The smaller budget uses a fixed nine-scene subset with 36 views. A separate 36 views from nine scenes select regularization by cross entropy. Linear and kernel ridge use strengths $\{0.01,0.1,1,10\}$. The MLP uses 64 hidden units and the attention readout uses width 32. Each neural setting is fitted for 120 full-batch AdamW steps at learning rate $0.005$, with weight decays $\{0.001,0.01\}$. Neural predictions average logits from the same three seeds. Validation cross entropy also selects a family for the learning-budget summary. All families are reported for the full budget. Evaluation uses the same 96 original test views and two sets of 48 shifted views. The frozen receiver retains its prior training and receives no labels from these scene splits.
\begin{table*}[tp]
\centering\small
\setlength{\tabcolsep}{4pt}
\caption{Paired shifted equal-area accuracy contrasts (pp), with pointwise 95\% scene-bootstrap intervals. These contrasts compare the listed readouts on the same 48 views.}
\label{tab:r7-paired-probes}
\sbox{\vjSupplementTableBox}{%
\begin{tabular}{@{}lrrr@{}}
\toprule
Encoder & Source attention vs.\ linear & Source attention vs.\ frozen & Slot vs.\ source attention \\
\midrule
LLaVA & +41.67 [33.33, 47.92] & +10.42 [0.00, 20.83] & -4.17 [-12.50, 4.17] \\
InternVL & -22.92 [-33.33, -10.42] & -25.00 [-37.50, -12.50] & +16.67 [8.33, 27.08] \\
SigLIP2 & +20.83 [8.33, 31.25] & +6.25 [-4.17, 16.67] & -10.42 [-20.89, 0.00] \\
Qwen & +20.83 [8.33, 33.33] & -25.00 [-35.42, -14.58] & +0.00 [-12.50, 12.50] \\
\bottomrule
\end{tabular}
}
\ifdim\wd\vjSupplementTableBox>\textwidth
\resizebox{\textwidth}{!}{\usebox{\vjSupplementTableBox}}%
\else\usebox{\vjSupplementTableBox}\fi

\end{table*}
\begin{table*}[tp]
\centering\small
\setlength{\tabcolsep}{4pt}
\caption{Accuracy (\%) on original held-out scenes with 18 training scenes per probe.}
\label{tab:probe-original-families}
\sbox{\vjSupplementTableBox}{%
\begin{tabular}{@{}lrrrrrrrrr@{}}
\toprule
 & \multicolumn{4}{c}{Source tap} & \multicolumn{4}{c}{Mapped image slots} & \\
\cmidrule(lr){2-5}\cmidrule(lr){6-9}
Encoder & Linear & Kernel & MLP & Attn. & Linear & Kernel & MLP & Attn. & Frozen \\
\midrule
LLaVA & 100.00 & 100.00 & 100.00 & 100.00 & 100.00 & 100.00 & 100.00 & 100.00 & 84.38 \\
InternVL & 100.00 & 100.00 & 100.00 & 100.00 & 100.00 & 100.00 & 100.00 & 100.00 & 95.83 \\
SigLIP2 & 100.00 & 100.00 & 100.00 & 100.00 & 100.00 & 100.00 & 100.00 & 100.00 & 98.96 \\
Qwen & 100.00 & 100.00 & 100.00 & 100.00 & 100.00 & 100.00 & 100.00 & 100.00 & 100.00 \\
\bottomrule
\end{tabular}
}
\ifdim\wd\vjSupplementTableBox>\textwidth
\resizebox{\textwidth}{!}{\usebox{\vjSupplementTableBox}}%
\else\usebox{\vjSupplementTableBox}\fi

\end{table*}
\begin{table*}[tp]
\centering\small
\setlength{\tabcolsep}{4pt}
\caption{Accuracy (\%) on shifted equal-area scenes with 18 training scenes per probe.}
\label{tab:probe-equal-area-families}
\sbox{\vjSupplementTableBox}{%
\begin{tabular}{@{}lrrrrrrrrr@{}}
\toprule
 & \multicolumn{4}{c}{Source tap} & \multicolumn{4}{c}{Mapped image slots} & \\
\cmidrule(lr){2-5}\cmidrule(lr){6-9}
Encoder & Linear & Kernel & MLP & Attn. & Linear & Kernel & MLP & Attn. & Frozen \\
\midrule
LLaVA & 54.17 & 79.17 & 77.08 & 95.83 & 89.58 & 91.67 & 81.25 & 91.67 & 85.42 \\
InternVL & 87.50 & 81.25 & 75.00 & 64.58 & 72.92 & 72.92 & 79.17 & 81.25 & 89.58 \\
SigLIP2 & 75.00 & 68.75 & 75.00 & 95.83 & 75.00 & 83.33 & 75.00 & 85.42 & 89.58 \\
Qwen & 54.17 & 50.00 & 50.00 & 75.00 & 66.67 & 60.42 & 54.17 & 75.00 & 100.00 \\
\bottomrule
\end{tabular}
}
\ifdim\wd\vjSupplementTableBox>\textwidth
\resizebox{\textwidth}{!}{\usebox{\vjSupplementTableBox}}%
\else\usebox{\vjSupplementTableBox}\fi

\end{table*}
\begin{table*}[tp]
\centering\small
\setlength{\tabcolsep}{4pt}
\caption{Accuracy (\%) on shifted scenes with unchanged shared-instance sizes with 18 training scenes per probe.}
\label{tab:probe-instance-families}
\sbox{\vjSupplementTableBox}{%
\begin{tabular}{@{}lrrrrrrrrr@{}}
\toprule
 & \multicolumn{4}{c}{Source tap} & \multicolumn{4}{c}{Mapped image slots} & \\
\cmidrule(lr){2-5}\cmidrule(lr){6-9}
Encoder & Linear & Kernel & MLP & Attn. & Linear & Kernel & MLP & Attn. & Frozen \\
\midrule
LLaVA & 54.17 & 64.58 & 68.75 & 89.58 & 91.67 & 83.33 & 79.17 & 91.67 & 81.25 \\
InternVL & 91.67 & 83.33 & 79.17 & 66.67 & 68.75 & 68.75 & 77.08 & 81.25 & 91.67 \\
SigLIP2 & 75.00 & 66.67 & 72.92 & 93.75 & 72.92 & 83.33 & 79.17 & 83.33 & 89.58 \\
Qwen & 52.08 & 52.08 & 50.00 & 79.17 & 72.92 & 64.58 & 62.50 & 70.83 & 100.00 \\
\bottomrule
\end{tabular}
}
\ifdim\wd\vjSupplementTableBox>\textwidth
\resizebox{\textwidth}{!}{\usebox{\vjSupplementTableBox}}%
\else\usebox{\vjSupplementTableBox}\fi

\end{table*}
\begin{table*}[tp]
\centering\small
\setlength{\tabcolsep}{4pt}
\caption{Shifted equal-area accuracy (\%) for the validation-selected family at each training budget. L, K, M and A denote linear, kernel, MLP and attention readouts.}
\label{tab:r7-budget}
\sbox{\vjSupplementTableBox}{%
\begin{tabular}{@{}lrrrr@{}}
\toprule
 & \multicolumn{2}{c}{Source tap} & \multicolumn{2}{c}{Mapped image slots} \\
\cmidrule(lr){2-3}\cmidrule(lr){4-5}
Encoder & 9 scenes & 18 scenes & 9 scenes & 18 scenes \\
\midrule
LLaVA & 97.92 (A) & 77.08 (M) & 83.33 (M) & 81.25 (M) \\
InternVL & 77.08 (M) & 75.00 (M) & 77.08 (M) & 79.17 (M) \\
SigLIP2 & 95.83 (A) & 95.83 (A) & 81.25 (M) & 75.00 (M) \\
Qwen & 50.00 (M) & 75.00 (A) & 68.75 (M) & 54.17 (M) \\
\bottomrule
\end{tabular}
}
\ifdim\wd\vjSupplementTableBox>\textwidth
\resizebox{\textwidth}{!}{\usebox{\vjSupplementTableBox}}%
\else\usebox{\vjSupplementTableBox}\fi

\end{table*}

\subsection{Projection width, partitions and validation selection}\label{sec:r8-controls}
We retain the original 18-scene fitting and nine-scene validation assignment and add three independently seeded repartitions of the same 27 development scenes. Each fit uses 72 views and each validation set uses 36 views. We reuse the original evaluation scenes and add 24 newly rendered scenes with 48 equal-area and 48 same-instance-size views. The new scene RGB hashes are disjoint from all previous count images. The generator preserves the original control design and uses a separate seed for shape, layout and color draws. Neither test cohort supplies labels for fitting or selection.

The source tap and mapped slots use 64 sequence bins and three Gaussian projections per encoder and stage. Widths of 64, 128 and 256 use nested columns from the same projection. The seed varies between repetitions. The channel width changes the input dimension of learned readouts. Four readout families use the protocol in Sec.~\ref{sec:r7-controls}, with three neural initializations averaged within each neural setting. Minimum validation cross entropy selects both the regularization setting and the family within each stage, width, projection and partition. We retain 12 choices per width and stage. Table~\ref{tab:r8-width} reports means and sample standard deviations across these configurations. Standard deviations reflect choices within the shared development and evaluation pools. The selection frequencies indicate how often each family is selected on validation.
\begin{table*}[tp]
\centering\small
\setlength{\tabcolsep}{4pt}
\caption{Validation-selected accuracy (\%) by stage and projection width. Each cell reports mean and SD over 12 configurations on the same 48 test views in its cohort.}
\label{tab:r8-width}
\sbox{\vjSupplementTableBox}{%
\begin{tabular}{@{}llrrrrrr@{}}
\toprule
 & & \multicolumn{3}{c}{Prior equal-area shift} & \multicolumn{3}{c}{New equal-area shift} \\
\cmidrule(lr){3-5}\cmidrule(lr){6-8}
Encoder & Stage & 64 & 128 & 256 & 64 & 128 & 256 \\
\midrule
LLaVA & Source & \(59.55\pm5.51\) & \(65.28\pm7.13\) & \(62.50\pm3.77\) & \(62.67\pm7.19\) & \(69.62\pm5.36\) & \(66.15\pm3.57\) \\
LLaVA & Slots & \(80.03\pm8.21\) & \(75.52\pm8.93\) & \(76.04\pm5.93\) & \(70.66\pm8.36\) & \(66.32\pm8.47\) & \(69.27\pm5.19\) \\
InternVL & Source & \(64.06\pm9.06\) & \(59.38\pm8.40\) & \(58.85\pm7.90\) & \(61.46\pm9.91\) & \(61.46\pm7.35\) & \(61.81\pm9.54\) \\
InternVL & Slots & \(72.74\pm7.19\) & \(73.61\pm4.81\) & \(71.01\pm2.87\) & \(70.49\pm7.58\) & \(70.31\pm3.45\) & \(70.83\pm5.26\) \\
SigLIP2 & Source & \(76.22\pm11.46\) & \(77.95\pm13.83\) & \(75.52\pm14.05\) & \(79.17\pm9.10\) & \(79.17\pm10.77\) & \(77.95\pm13.63\) \\
SigLIP2 & Slots & \(60.94\pm6.16\) & \(66.67\pm10.95\) & \(66.32\pm4.60\) & \(65.45\pm7.97\) & \(72.40\pm9.94\) & \(70.49\pm5.54\) \\
Qwen & Source & \(56.42\pm7.87\) & \(59.20\pm11.43\) & \(56.25\pm11.38\) & \(58.68\pm8.18\) & \(61.63\pm12.73\) & \(56.42\pm12.26\) \\
Qwen & Slots & \(64.06\pm15.79\) & \(54.17\pm3.66\) & \(59.72\pm5.43\) & \(64.41\pm14.34\) & \(52.60\pm3.34\) & \(55.73\pm3.88\) \\
\bottomrule
\end{tabular}
}
\ifdim\wd\vjSupplementTableBox>\textwidth
\resizebox{\textwidth}{!}{\usebox{\vjSupplementTableBox}}%
\else\usebox{\vjSupplementTableBox}\fi

\end{table*}
\begin{table*}[tp]
\centering\small
\setlength{\tabcolsep}{4pt}
\caption{Validation selection counts over 12 configurations per width. Entries follow the order linear, kernel, MLP, attention.}
\label{tab:r8-frequency}
\sbox{\vjSupplementTableBox}{%
\begin{tabular}{@{}llrrr@{}}
\toprule
Encoder & Stage & 64 & 128 & 256 \\
\midrule
LLaVA & Source & 0 / 0 / 12 / 0 & 0 / 0 / 11 / 1 & 0 / 0 / 12 / 0 \\
LLaVA & Slots & 0 / 0 / 11 / 1 & 0 / 0 / 12 / 0 & 0 / 0 / 12 / 0 \\
InternVL & Source & 0 / 0 / 4 / 8 & 0 / 0 / 4 / 8 & 0 / 0 / 2 / 10 \\
InternVL & Slots & 0 / 0 / 7 / 5 & 0 / 0 / 12 / 0 & 0 / 0 / 12 / 0 \\
SigLIP2 & Source & 0 / 0 / 7 / 5 & 0 / 0 / 7 / 5 & 0 / 0 / 7 / 5 \\
SigLIP2 & Slots & 0 / 0 / 12 / 0 & 0 / 0 / 11 / 1 & 0 / 0 / 12 / 0 \\
Qwen & Source & 0 / 0 / 8 / 4 & 0 / 0 / 7 / 5 & 0 / 0 / 8 / 4 \\
Qwen & Slots & 0 / 0 / 2 / 10 & 0 / 0 / 11 / 1 & 0 / 0 / 12 / 0 \\
\bottomrule
\end{tabular}
}
\ifdim\wd\vjSupplementTableBox>\textwidth
\resizebox{\textwidth}{!}{\usebox{\vjSupplementTableBox}}%
\else\usebox{\vjSupplementTableBox}\fi

\end{table*}
\begin{table}[htbp]
\centering\small
\setlength{\tabcolsep}{4pt}
\caption{Source readouts on the new equal-area shift. Values pool all 36 validation choices per encoder. The frozen route uses the same 48 views.}
\label{tab:r8-primary-fresh}
\sbox{\vjSupplementTableBox}{%
\begin{tabular}{@{}lrr@{}}
\toprule
Encoder & Probe mean and SD (\%) & Frozen (\%) \\
\midrule
LLaVA & \(66.15\pm6.13\) & 85.42 \\
InternVL & \(61.57\pm8.75\) & 93.75 \\
SigLIP2 & \(78.76\pm11.01\) & 91.67 \\
Qwen & \(58.91\pm11.13\) & 100.00 \\
\bottomrule
\end{tabular}
}
\ifdim\wd\vjSupplementTableBox>\columnwidth
\resizebox{\columnwidth}{!}{\usebox{\vjSupplementTableBox}}%
\else\usebox{\vjSupplementTableBox}\fi

\end{table}

\subsection{Validation geometry and locked confirmation}\label{sec:r9-controls}
Source and mapped-slot probes share scene labels, 64 sequence bins and seeded Gaussian channel projections, scaled by inverse square root of input width. Pooled probes use the statistics above; attention uses the bin sequence. Four families are tested: linear ridge, RBF ridge, a 64-hidden-unit MLP and width-32 attention pooling. Ridge strengths are $\{0.01,0.1,1,10\}$; RBF bandwidth uses median training distance. Neural fits use 120 full-batch AdamW steps at learning rate 0.005 and weight decays $\{0.001,0.01\}$, averaging three initializations per setting. Validation selects regularization and family. Widths 64/128/256, three projections and four fitting/validation partitions yield 36 choices per encoder/stage, or 288 total configurations, sharing development and evaluation pools.

Changing selection from validation cross entropy to accuracy-first changes none of the 288 families; all families tie on accuracy in 281 configurations. We then select families on 96 views from the earlier geometry shift, lock choices and render 24 new confirmation scenes, giving 48 views per regime. Models, regularizers and receiver weights stay fixed. Reconstructed scores are checked against stored predictions before confirmation.

\begin{table*}[tp]
\centering\small
\setlength{\tabcolsep}{3.5pt}
\caption{Locked confirmation of probe selection. Accuracy averages 36 choices per encoder/stage. Each regime has 48 views; deltas and 95\% intervals pair selection rules by scene.}
\label{tab:r9-confirm}
\sbox{\vjSupplementTableBox}{%
\begin{tabular}{@{}llrrlrrl@{}}
\toprule
 & & \multicolumn{3}{c}{Equal area} & \multicolumn{3}{c}{Same instance sizes} \\
\cmidrule(lr){3-5}\cmidrule(lr){6-8}
Encoder & Stage & Orig. & Geom. & Delta [95\% CI] & Orig. & Geom. & Delta [95\% CI] \\
\midrule
LLaVA & Source & 67.82 & 77.26 & +9.43 [5.27, 13.95] & 61.34 & 70.31 & +8.97 [5.44, 12.56] \\
LLaVA & Slots & 81.08 & 92.19 & +11.11 [5.90, 16.61] & 79.98 & 87.44 & +7.47 [1.39, 13.14] \\
InternVL & Source & 58.74 & 84.32 & +25.58 [21.59, 29.28] & 57.93 & 84.72 & +26.79 [22.74, 30.73] \\
InternVL & Slots & 69.68 & 76.04 & +6.37 [0.06, 12.91] & 68.29 & 75.00 & +6.71 [0.12, 13.31] \\
SigLIP2 & Source & 75.46 & 78.59 & +3.12 [1.50, 4.69] & 74.59 & 77.60 & +3.01 [1.62, 4.34] \\
SigLIP2 & Slots & 68.40 & 90.16 & +21.76 [15.91, 27.72] & 67.59 & 86.28 & +18.69 [11.81, 25.46] \\
Qwen & Source & 58.80 & 64.24 & +5.44 [3.47, 7.52] & 58.45 & 64.47 & +6.02 [3.59, 8.62] \\
Qwen & Slots & 60.13 & 60.88 & +0.75 [\ensuremath{-}0.93, 2.43] & 60.07 & 61.28 & +1.22 [\ensuremath{-}0.29, 2.72] \\
\bottomrule
\end{tabular}
}
\ifdim\wd\vjSupplementTableBox>\textwidth
\resizebox{\textwidth}{!}{\usebox{\vjSupplementTableBox}}%
\else\usebox{\vjSupplementTableBox}\fi
\end{table*}

Geometry-matched validation improves source-probe accuracy, including InternVL's 25.58 pp equal-area gain. It does not establish complete recovery of source information. Before that selection change, source-probe means/SDs on a new equal-area cohort are 66.15$\pm$6.13\%, 61.57$\pm$8.75\%, 78.76$\pm$11.01\% and 58.91$\pm$11.13\% for LLaVA/InternVL/SigLIP2/Qwen, versus frozen accuracies 85.42/93.75/91.67/100.00\%. The selected LLaVA slot probe reaches 92.19\% on confirmation, but its paired advantage over the receiver has interval $[-3.88,18.34]$ pp.

\begin{figure*}[tp]
\centering
\includegraphics[width=0.92\textwidth]{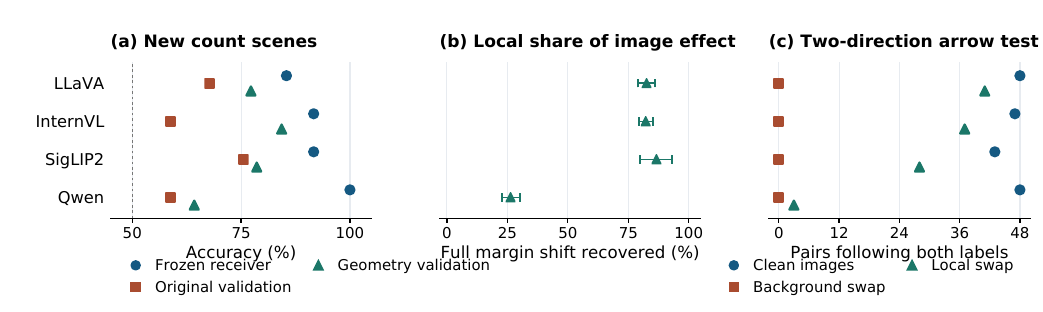}
\caption{\textbf{Decodability and answer revision test different properties.} (a) Probe accuracy under original or geometry-shifted validation. (b) Local-slot margin effect relative to the full-image effect. (c) Both-correct clean pairs and bidirectional donor-following after target/background swaps. Tables~\ref{tab:r9-confirm} and~\ref{tab:r9-arrow} give counts.}
\label{fig:cross-encoder-count}
\end{figure*}

\subsection{Donor controls and label-changing evidence}
Counting interventions replace renderer-defined object slots or an equally sized background mask, retaining prompts, candidates, positions and other slots. Native donor vectors are contextualized, so background cells can carry wider-scene information. Exact-area partners keep foreground pixels fixed while count changes. Four encoders share donor IDs and masks.

\begin{table}[htbp]
\centering\small
\setlength{\tabcolsep}{4pt}
\caption{Same-image minus opposite-count native-donor effects on 48 equal-area views, in pp. Intervals resample 24 scenes.}
\label{tab:r6-donor}
\sbox{\vjSupplementTableBox}{%
\begin{tabular}{@{}lrr@{}}
\toprule
Encoder & Object [95\% CI] & Background [95\% CI] \\
\midrule
LLaVA & +95.83 [89.58, 100.00] & +41.67 [33.33, 47.92] \\
InternVL & +66.67 [58.33, 77.08] & +27.08 [16.67, 37.50] \\
SigLIP2 & +68.75 [58.33, 79.17] & +33.33 [22.92, 43.75] \\
Qwen & +60.42 [52.08, 68.75] & +29.17 [18.75, 39.58] \\
\bottomrule
\end{tabular}
}
\ifdim\wd\vjSupplementTableBox>\columnwidth
\resizebox{\columnwidth}{!}{\usebox{\vjSupplementTableBox}}%
\else\usebox{\vjSupplementTableBox}\fi
\end{table}

Object effects exceed background effects, but the latter remain nonzero. In the earlier fixed-mask test, same-image and opposite-count object donors yield 100.00\% and 6.25\% accuracy on 48 binary items; shuffling the same donor vectors gives 62.50\%. These tests intervene on receiving representations, without locating where source information was first encoded.

The arrow study renders 48 separate pairs. Reflecting only the target glyph changes its orientation and label while preserving the background, RGB histogram, prompt and candidates. Target-intersecting slots are paired with equally many nearby background slots. Both sets are swapped in both directions at fixed weights. Donor-following requires both predictions to follow donor labels. The local margin share divides the mean local effect by the full-image effect within each route.

\begin{table*}[tp]
\centering\small
\setlength{\tabcolsep}{4pt}
\caption{Label-changing arrow pairs. Both-correct and donor-following counts use 48 pairs. The local share is a margin effect, not a fraction of all visual information.}
\label{tab:r9-arrow}
\sbox{\vjSupplementTableBox}{%
\begin{tabular}{@{}lrrrrr@{}}
\toprule
Encoder & Clean both & Local donor both & Background donor both & Local share (\%) & 95\% CI (\%) \\
\midrule
LLaVA & 48 & 41 & 0 & 82.55 & [78.91, 86.17] \\
InternVL & 47 & 37 & 0 & 82.20 & [79.29, 85.08] \\
SigLIP2 & 43 & 28 & 0 & 86.62 & [79.88, 93.21] \\
Qwen & 48 & 3 & 0 & 26.31 & [22.80, 30.24] \\
\bottomrule
\end{tabular}
}
\ifdim\wd\vjSupplementTableBox>\textwidth
\resizebox{\textwidth}{!}{\usebox{\vjSupplementTableBox}}%
\else\usebox{\vjSupplementTableBox}\fi
\end{table*}

Qwen answers every clean pair correctly but follows both donor labels in only three local swaps. Its partial margin effect reverses few top choices. Other routes show more answer revision; no background swap follows both labels. Score sensitivity and appropriate revision therefore require separate tests.

\subsection{Matched partial covers and background changes}
For the same-instance-size regime, we add three image variants for each of the 48 shifted views. The first covers 30--55\% of one object shared by both counts. The second uses an equal-size cover with the same color on a nearby background location. The third changes the background color while preserving the foreground and distractors. In every variant, a connected-component audit verifies that all originally visible objects still have visible support. Both covers change the same number of pixels. We hold the candidates, slot grid, checkpoints and weights fixed. We score the original images in the same run and verify that their predicted choices reproduce the previous run. The contrast compares the gold margin under target and background covers. Raw margin magnitudes depend on each scoring function, so we interpret changes within a route. The pointwise intervals use 10,000 paired resamples of the 24 scenes.
\begin{table*}[tp]
\centering\small
\setlength{\tabcolsep}{4pt}
\caption{Frozen receiver results on 48 shifted views with matched partial covers. The gold-margin contrast subtracts the background-cover margin from the target-cover margin.}
\label{tab:r7-cover}
\sbox{\vjSupplementTableBox}{%
\begin{tabular}{@{}lrrrrr@{}}
\toprule
Encoder & Original (\%) & Target cover (\%) & Background cover (\%) & Recolor (\%) & Margin [95\% CI] \\
\midrule
LLaVA & 81.25 & 83.33 & 85.42 & 81.25 & -0.279 [-0.649, 0.077] \\
InternVL & 91.67 & 91.67 & 91.67 & 93.75 & +0.376 [0.098, 0.725] \\
SigLIP2 & 89.58 & 87.50 & 89.58 & 87.50 & +0.210 [-0.217, 0.601] \\
Qwen & 100.00 & 100.00 & 100.00 & 100.00 & -0.288 [-0.824, 0.364] \\
\bottomrule
\end{tabular}
}
\ifdim\wd\vjSupplementTableBox>\textwidth
\resizebox{\textwidth}{!}{\usebox{\vjSupplementTableBox}}%
\else\usebox{\vjSupplementTableBox}\fi

\end{table*}

\subsection{Linked occlusion and slot interventions}
For each of the 48 same-instance-size views from the prior shift, we encode the clean image and its partial target cover with the same frozen interface. We identify receiver grid cells whose projected footprints intersect the covered rectangle. Each is matched to the nearest unused grid cell whose image footprint is entirely background in both views. The comparisons hold image identity, question, label, candidate order, grid and weights fixed. Starting from covered features, we restore clean values at intersecting cells or at matched background cells. Starting from clean features, we insert the corresponding covered values at either set. Each comparison replaces the same number of slots. A cell footprint specifies the intervention location, while the encoder's contextualized value can carry evidence from other regions. The pointwise intervals resample 24 scenes.

\begin{table*}[tp]
\centering\small
\setlength{\tabcolsep}{4pt}
\caption{Linked image/slot controls. Margin contrasts subtract background from target-intersecting interventions; intervals resample scenes.}
\label{tab:r8-patches}
\sbox{\vjSupplementTableBox}{%
\begin{tabular}{@{}lrrrr@{}}
\toprule
Encoder & Clean (\%) & Cover (\%) & Restore clean [95\% CI] & Insert cover [95\% CI] \\
\midrule
LLaVA & 81.25 & 83.33 & -0.239 [-0.540, 0.055] & -0.019 [-0.437, 0.389] \\
InternVL & 91.67 & 91.67 & +0.037 [-0.044, 0.117] & +0.004 [-0.084, 0.092] \\
SigLIP2 & 89.58 & 87.50 & +0.206 [-0.120, 0.560] & -0.331 [-0.721, 0.023] \\
Qwen & 100.00 & 100.00 & +0.988 [0.552, 1.451] & -0.379 [-0.744, -0.016] \\
\bottomrule
\end{tabular}
}
\ifdim\wd\vjSupplementTableBox>\textwidth
\resizebox{\textwidth}{!}{\usebox{\vjSupplementTableBox}}%
\else\usebox{\vjSupplementTableBox}\fi
\end{table*}

For Qwen, restoring intersecting clean values has a larger margin effect than restoring background values, although clean and covered accuracy both remain 100.00\%. Effects vary across encoders and often include zero. Slot-level sensitivity does not guarantee an accuracy change.

\subsection{Naturally changing image labels}\label{sec:matched-image-transfer}
Natural ScienceQA/IconQA pairs share exact questions and ordered choices, with one use per pixel cluster and at most one pair per template/task/label stratum. Membership is fixed before saved predictions are read. The public source splits were previously evaluated, and natural pairs can differ in multiple properties.

\begin{table}[htbp]
\centering\small
\setlength{\tabcolsep}{4pt}
\caption{Natural pairs with both answers correct. Label-changing and same-label pairs use the locked benchmark interfaces.}
\label{tab:natural-pair-transfer}
\sbox{\vjSupplementTableBox}{%
\begin{tabular}{@{}lrr@{}}
\toprule
Route & Changes (478) & Same (311) \\
\midrule
Native vision & 449 & 294 \\
Qwen & 435 & 281 \\
LLaVA & 285 & 208 \\
InternVL & 330 & 241 \\
SigLIP2 & 304 & 228 \\
\bottomrule
\end{tabular}
}
\ifdim\wd\vjSupplementTableBox>\columnwidth
\resizebox{\columnwidth}{!}{\usebox{\vjSupplementTableBox}}%
\else\usebox{\vjSupplementTableBox}\fi
\end{table}

On changing-label pairs, Qwen's both-correct difference from native vision is $-12.28$ pp on 57 ScienceQA pairs ($[-22.81,-3.51]$) and $-1.66$ pp on 421 IconQA pairs ($[-4.28,0.95]$). These differences qualify the aggregate system gains.

\section{Natural-Photo Validation}\label{sec:supp-photos}

\subsection{Procedural cues on photographs}
TallyQA controls~\cite{acharya2019tallyqa} supply four candidates, two through five, and differ from the official open-ended benchmark. The first test applies a procedural cue to 96 photos without refitting. Its failure is retained alongside the synthetic gain.

\begin{table}[htbp]
\centering\small
\setlength{\tabcolsep}{4pt}
\caption{Procedural count correction and transfer to 96 TallyQA photographs. The same procedural cue/calibration is applied without refitting.}
\label{tab:count-mechanism-main}
\sbox{\vjSupplementTableBox}{%
\begin{tabular}{@{}lrrr@{}}
\toprule
Route & Two/four & Two to five & TallyQA \\
\midrule
LLaVA & 68.75 & 36.46 & 38.54 \\
+ Class bias & 79.17 & 35.42 & 32.29 \\
+ Class bias and visual cue & 91.67 & 61.46 & 25.00 \\
Qwen & 100.00 & 82.29 & 51.04 \\
Native vision & 100.00 & 97.92 & 57.29 \\
\bottomrule
\end{tabular}
}
\ifdim\wd\vjSupplementTableBox>\columnwidth
\resizebox{\columnwidth}{!}{\usebox{\vjSupplementTableBox}}%
\else\usebox{\vjSupplementTableBox}\fi
\end{table}

The cue and intercept use training/calibration labels, without native donors or oracle object masks. Synthetic gains show useful count evidence in that protocol, rather than a generally transferable photo correction.

\subsection{Earlier synthetic-to-photo diagnostic}
We select 96 TallyQA test questions~\cite{acharya2019tallyqa} before scoring, with 12 photos per count in each of the official simple/complex strata. Selection uses a seeded UID hash with one question per photo and exact RGB deduplication. We retain the original questions and labels and provide the fixed four candidates two through five, in a hash-determined order. This is a four-choice diagnostic subset of an open-ended benchmark. The source cue, intercepts, and weight trained on procedural scenes are applied without refitting. The change from the original LLaVA route is -13.54 pp (95\% photo-bootstrap interval $[-27.08, 0.00]$).

The supplementary evidence records the rendering rules, scene split, image hashes, matched donor slots, candidate scores, pooled descriptors, and correction analysis. The natural-photo manifest carries public question IDs and pixel hashes. Rendered images are included separately.
\begin{table}[htbp]
\centering\small
\setlength{\tabcolsep}{4pt}
\caption{Natural counting accuracy (\%) on 96 TallyQA photos. The correction was fitted on procedural scenes and transferred as is.}
\label{tab:tallyqa-diagnostic}
\sbox{\vjSupplementTableBox}{%
\begin{tabular}{@{}lrrr@{}}
\toprule
Route & All & Simple & Complex \\
\midrule
LLaVA & 38.54 & 37.50 & 39.58 \\
+ Class bias & 32.29 & 37.50 & 27.08 \\
+ Class bias and visual cue & 25.00 & 25.00 & 25.00 \\
Source cue only & 25.00 & 25.00 & 25.00 \\
Qwen & 51.04 & 62.50 & 39.58 \\
Native vision & 57.29 & 70.83 & 43.75 \\
\bottomrule
\end{tabular}
}
\ifdim\wd\vjSupplementTableBox>\columnwidth
\resizebox{\columnwidth}{!}{\usebox{\vjSupplementTableBox}}%
\else\usebox{\vjSupplementTableBox}\fi

\end{table}

\subsection{Photo development, difficulty shift and calibration}\label{sec:r5-controls}
We draw new balanced four-choice subsets from the public TallyQA test population, with 128 fitting, 64 calibration, and 64 fresh evaluation images. All have gold counts in $\{2,3,4,5\}$. The eight strata are formed by count and official simple/complex status. We select by seeded UID hash and exclude both repeated image IDs and repeated RGB hashes. We also exclude the 96 previously inspected photos from all new subsets and keep their original question and options for external checking. The resulting evaluation is a selected four-choice study. It uses the original public test population for experimental fitting and should be interpreted separately from the benchmark's official open-ended protocol.

We fit a kernel ridge cue on the same 128 examples for all cue variants. The image kernel uses 32 principal components of frozen source descriptors, with standardization and radial basis scale fitted on training photos. The question kernel uses normalized hashed word and bigram vectors after removing common question words. For image kernel $K_I$ and question kernel $K_q$, the joint kernel is $K_I(0.5+0.5K_q)+0.5K_q$, with products taken elementwise. We fit a receiver class intercept on calibration images. We center the two scores per question, scale them by their calibration median standard deviations, and select a convex cue weight from $\{0,0.25,0.5,0.75,1\}$ on calibration accuracy. Ties favor the cue-only endpoint. The final selected cue weight is 0.25. The fresh paired difference between calibrated score and cue is +15.62 pp ($[0.00, 31.25]$), and against the frozen receiver it is +9.38 pp ($[-3.12, 21.88]$). Against the intercept-only receiver, fusion gains 4 and loses 6 correct decisions, a change of -3.12 pp ($[-12.50, 6.25]$). The previously inspected photo set yields +5.21 pp ($[-3.12, 13.54]$) against the frozen receiver. A separate fit and calibration on simple questions only yields 43.75\% on the held-out complex questions, compared with 25.00\% for the frozen route and 34.38\% for the standalone cue. This is a difficulty shift within the benchmark.

The supplementary records include exact scene and photo manifests, RGB audits, donor identities, selected slots, candidate scores, and the readout analysis. Original photographs remain under the dataset's distribution terms.
\begin{table}[htbp]
\centering\small
\setlength{\tabcolsep}{4pt}
\caption{Photo controls (\%). The all-stratum fit uses 128 photos. The difficulty-shift column fits and calibrates on simple questions only.}
\label{tab:r5-photo}
\sbox{\vjSupplementTableBox}{%
\begin{tabular}{@{}lrrr@{}}
\toprule
Route & Fresh & Prior & Simple $\to$ complex \\
\midrule
Frozen receiver & 43.75 & 38.54 & 25.00 \\
Class intercept & 56.25 & 39.58 & 40.62 \\
Question only & 29.69 & 16.67 & 28.12 \\
Image only & 25.00 & 25.00 & 25.00 \\
Joint source cue & 37.50 & 22.92 & 34.38 \\
Calibrated score & 53.12 & 43.75 & 43.75 \\
\bottomrule
\end{tabular}
}
\ifdim\wd\vjSupplementTableBox>\columnwidth
\resizebox{\columnwidth}{!}{\usebox{\vjSupplementTableBox}}%
\else\usebox{\vjSupplementTableBox}\fi

\end{table}
\begin{table}[htbp]
\centering\small
\setlength{\tabcolsep}{4pt}
\caption{Natural-photo score weights. All weight settings share the same fit and calibration data. Gains and losses are paired against the standalone cue.}
\label{tab:r5-photo-weights}
\sbox{\vjSupplementTableBox}{%
\begin{tabular}{@{}lrrr@{}}
\toprule
Cue weight & Fresh (\%) & Gains & Losses \\
\midrule
0 & 56.25 & 24 & 12 \\
0.25 & 53.12 & 19 & 9 \\
0.5 & 50.00 & 14 & 6 \\
0.75 & 48.44 & 10 & 3 \\
1 & 37.50 & 0 & 0 \\
\bottomrule
\end{tabular}
}
\ifdim\wd\vjSupplementTableBox>\columnwidth
\resizebox{\columnwidth}{!}{\usebox{\vjSupplementTableBox}}%
\else\usebox{\vjSupplementTableBox}\fi

\end{table}
\begin{table*}[tp]
\centering\small
\setlength{\tabcolsep}{4pt}
\caption{Counting accuracy (\%) with exact area control and natural photo splits. Photo fitting and calibration use disjoint images.}
\label{tab:r5-count}
\sbox{\vjSupplementTableBox}{%
\begin{tabular}{@{}lrrr@{}}
\toprule
Route & Equal area & Fresh photos & Prior photos \\
\midrule
Frozen LLaVA route & 84.38 & 43.75 & 38.54 \\
Class intercept & -- & 56.25 & 39.58 \\
Source cue & 100.00 & 37.50 & 22.92 \\
Calibrated score & -- & 53.12 & 43.75 \\
\bottomrule
\end{tabular}
}
\ifdim\wd\vjSupplementTableBox>\textwidth
\resizebox{\textwidth}{!}{\usebox{\vjSupplementTableBox}}%
\else\usebox{\vjSupplementTableBox}\fi

\end{table*}

\subsection{Official training splits and calibration sensitivity}\label{sec:r6-controls}
We use the original TallyQA train annotations for 128 fitting and 64 calibration questions on distinct COCO train2014 images. The locked test set uses 128 distinct Visual Genome photographs from the TallyQA test population, balanced across four numeric counts and official simple/complex flags. Both training subsets exclude all official test image IDs. The 224 audited test questions comprise 128 accuracy items, 48 items from question-fixed pairs, and 48 items from image-fixed pairs, spanning 200 distinct photographs. All items match an official annotation group. The 14 items with more than one candidate image ID comprise 12 accuracy items and two question-fixed items. They retain their recorded labels and image hashes in the original analyses. The sensitivity analysis in Sec.~\ref{sec:r7-controls} restricts accuracy to uniquely matched items and pair results to pairs with two unique matches. We also exclude images used in the earlier photo development and diagnostic sets by ID and exact RGB match. The four candidates are two through five, so the result is reported separately from open-ended benchmark results. Source-only, image-only and question-only cues use the same kernel ridge setup and fit budget as Sec.~\ref{sec:r5-controls}. We fit class intercepts and select the mixture from $\{0,0.25,0.5,0.75,1\}$ on calibration images, with ties favoring the smaller cue weight. The selected weight is 0.00. Results use exact content disjointness across the selected training and test images.

The frozen receiver with class intercepts and source cue both answer 19 items correctly. The receiver alone answers 46 correctly, the cue alone answers 14, and both miss 49. A selector with access to labels could answer 79 of 128 items correctly. The observed mixture gains 0 correct answers and loses 0 against the intercept-only receiver, a paired difference of +0.00 pp ($[0.00, 0.00]$). Its difference against the cue is +25.00 pp ($[14.06, 35.94]$).
\begin{table}[htbp]
\centering\small
\setlength{\tabcolsep}{4pt}
\caption{Official-split weight sensitivity. Gains and losses are relative to the intercept-only receiver. Calibration alone selects the weight.}
\label{tab:r6-photo-sweep}
\sbox{\vjSupplementTableBox}{%
\begin{tabular}{@{}lrrrr@{}}
\toprule
Cue weight & Cal. correct & Test (\%) & Gains & Losses \\
\midrule
0 & 37 & 50.78 & 0 & 0 \\
0.25 & 37 & 48.44 & 8 & 11 \\
0.5 & 34 & 46.09 & 13 & 19 \\
0.75 & 28 & 38.28 & 15 & 31 \\
1 & 23 & 25.78 & 14 & 46 \\
\bottomrule
\end{tabular}
}
\ifdim\wd\vjSupplementTableBox>\columnwidth
\resizebox{\columnwidth}{!}{\usebox{\vjSupplementTableBox}}%
\else\usebox{\vjSupplementTableBox}\fi

\end{table}
\begin{table}[htbp]
\centering\small
\setlength{\tabcolsep}{4pt}
\caption{Natural-photo accuracy on 128 locked four-choice TallyQA test questions. Calibration selects zero cue weight for the mixture.}
\label{tab:r6-photo}
\sbox{\vjSupplementTableBox}{%
\begin{tabular}{@{}lrrr@{}}
\toprule
Route & Overall (\%) & Simple (\%) & Complex (\%) \\
\midrule
Frozen receiver & 50.00 & 53.12 & 46.88 \\
Class intercept & 50.78 & 53.12 & 48.44 \\
Image cue & 27.34 & 29.69 & 25.00 \\
Question cue & 26.56 & 26.56 & 26.56 \\
Joint source cue & 25.78 & 25.00 & 26.56 \\
Selected mixture & 50.78 & 53.12 & 48.44 \\
\bottomrule
\end{tabular}
}
\ifdim\wd\vjSupplementTableBox>\columnwidth
\resizebox{\columnwidth}{!}{\usebox{\vjSupplementTableBox}}%
\else\usebox{\vjSupplementTableBox}\fi

\end{table}

\subsection{Official-split fitting and traceable tests}
The later control fits on 128 TallyQA training questions and calibrates on 64 others, using distinct COCO train2014 images. The original 128-item test uses Visual Genome photos, balanced by count and official simple/complex status. Training excludes official test IDs; all cohorts exclude earlier photo IDs and exact RGB matches. Fourteen original items have multiple candidate annotation matches. The sensitivity analysis keeps 116 uniquely matched accuracy items.

A new 256-question test requires unique original image/question matches and excludes every earlier candidate image ID and RGB hash, with 32 items per count/difficulty stratum. It retains the previous training-only fits and calibration. Image-only, question-only and joint cues share the kernel-ridge budget. Calibration selects a mixture weight from $\{0,0.25,0.5,0.75,1\}$, ties favoring the smaller cue weight; the selected weight is zero.

Image descriptors use training-only standardization, 32 principal components and a median-distance RBF kernel $K_I$. Question kernels $K_q$ use normalized hashed words/bigrams after common-word removal. The joint kernel is $K_I(0.5+0.5K_q)+0.5K_q$, with elementwise products. Candidate scores are centered per question and scaled by calibration median standard deviations before mixing.

\begin{table}[htbp]
\centering\small
\setlength{\tabcolsep}{4pt}
\caption{Four-choice photo accuracy on original, uniquely matched and new test cohorts. Calibration selects zero cue weight, so the mixture equals the intercept-only receiver.}
\label{tab:r7-photo}
\sbox{\vjSupplementTableBox}{%
\begin{tabular}{@{}lrrr@{}}
\toprule
Route & Original 128 & Unique 116 & New 256 \\
\midrule
Frozen receiver & 50.00 & 49.14 & 42.19 \\
Class intercept & 50.78 & 49.14 & 44.53 \\
Image cue & 27.34 & 28.45 & 24.61 \\
Question cue & 26.56 & 26.72 & 27.73 \\
Joint source cue & 25.78 & 28.45 & 26.17 \\
Selected mixture & 50.78 & 49.14 & 44.53 \\
\bottomrule
\end{tabular}
}
\ifdim\wd\vjSupplementTableBox>\columnwidth
\resizebox{\columnwidth}{!}{\usebox{\vjSupplementTableBox}}%
\else\usebox{\vjSupplementTableBox}\fi
\end{table}

On the new cohort, the intercept-only receiver gains 86 answers and loses 39 relative to the joint cue: +18.36 pp ($[10.16,26.56]$). The cue's 26.17\% accuracy supplies no useful correction. Permuting image descriptors or questions changes many choices but gives mean accuracies 26.94\% and 24.39\%, close to matched inputs. Responsiveness alone does not establish useful evidence extraction.

\subsection{Original photo-pair cohorts}
From unused TallyQA test photos, we also select 24 pairs sharing exactly the same question but differing in photograph and count, and 24 pairs sharing a photograph but differing in question and count. Both members share candidate order. No pair contributes to fitting, calibration, or the 128-item accuracy evaluation. We compare the change in the high-count candidate score minus the low-count candidate score across each pair. A positive change means the route increases the relative score of the candidate supported by the annotation. The joint source cue changes the relative score in the annotated direction on 14 image-changing pairs and 13 question-changing pairs. The intercept-only frozen route does so on 21 and 23, respectively. The mean margin shifts for the class-intercept receiver are 2.601 (95\% CI [1.505, 3.735]) with the question fixed and 2.611 ([1.868, 3.446]) with the image fixed. For the joint cue, the shifts are 0.041 ([$-0.005$, 0.090]) and 0.018 ([$-0.044$, 0.085]) in its own score units. The pairs are naturally occurring comparisons with labeled answers.

The records include input hashes, the scene and photo manifests, fixed donor positions, frozen scores, descriptors, and analysis scripts. Benchmark photographs are obtained from their public sources.
\begin{table}[htbp]
\centering\small
\setlength{\tabcolsep}{4pt}
\caption{Photo pair sensitivity. Counts show pairs with a positive score shift or both answers correct, out of 24 in each group. The image-only cue is invariant to question changes, and the question-only cue is invariant to image changes by construction.}
\label{tab:r6-pairs}
\sbox{\vjSupplementTableBox}{%
\begin{tabular}{@{}lrrrr@{}}
\toprule
 & \multicolumn{2}{c}{Question fixed} & \multicolumn{2}{c}{Image fixed}\\
\cmidrule(lr){2-3}\cmidrule(lr){4-5}
Route & Positive & Both & Positive & Both\\
\midrule
Class intercept & 21 & 8 & 23 & 4 \\
Image cue & 15 & 3 & 0 & 0 \\
Question cue & 0 & 0 & 14 & 4 \\
Joint source cue & 14 & 1 & 13 & 2 \\
Selected mixture & 21 & 8 & 23 & 4 \\
\bottomrule
\end{tabular}
}
\ifdim\wd\vjSupplementTableBox>\columnwidth
\resizebox{\columnwidth}{!}{\usebox{\vjSupplementTableBox}}%
\else\usebox{\vjSupplementTableBox}\fi

\end{table}

\subsection{Question-fixed and image-fixed pairs}
Additional pairs hold the exact question or photograph fixed while the annotated count changes. Each original group has 24 pairs, disjoint from fitting, calibration and accuracy items. Unique matching retains 22 question-fixed and 24 image-fixed pairs. Positive margin shifts favor the newly labelled count.

\begin{table}[htbp]
\centering\small
\setlength{\tabcolsep}{4pt}
\caption{Uniquely traced photo pairs: positive score shifts / pairs with both answers correct.}
\label{tab:r7-pair-provenance}
\sbox{\vjSupplementTableBox}{%
\begin{tabular}{@{}lrr@{}}
\toprule
Route & Question fixed (22) & Image fixed (24) \\
\midrule
Class intercept & 19 / 8 & 23 / 4 \\
Joint source cue & 13 / 1 & 13 / 2 \\
\bottomrule
\end{tabular}
}
\ifdim\wd\vjSupplementTableBox>\columnwidth
\resizebox{\columnwidth}{!}{\usebox{\vjSupplementTableBox}}%
\else\usebox{\vjSupplementTableBox}\fi
\end{table}

The receiver shifts margins in the labelled direction more often than the cue, but both-correct rates remain limited. These photo controls bound conclusions from rendered probes and donors.

\subsection{Image/question matching and cue responsiveness}
On the 256 uniquely traced four-choice questions, the joint cue and the intercept-only receiver choose the same candidate on 22.27\% of items. Their mean within-item Spearman rank correlation over the four candidates is -0.10. We permute the image descriptors or the questions across test items in 500 fixed-seed permutations, retaining the fitted cue, the other modality and the original evaluation labels. Re-pairing images changes 53.93\% of choices on average and yields 26.94\% mean accuracy. Re-pairing questions changes 49.31\% of choices and yields 24.39\% mean accuracy. Matched accuracy is 26.17\%. The cue responds to both inputs, and matching the image descriptors to their original questions offers no observed accuracy gain over the mean of the mismatched draws. The distributions in the records describe sensitivity under mismatched inputs.

\section{Readout, Latency and Token Accounting}\label{sec:supp-efficiency}

\subsection{Full matched-question timing}\label{sec:efficiency-plan}
We time identical questions, images and candidates on H100 GPUs with warm models and synchronized batch-one inference, from local image decoding to selected option. Loading is excluded. Generative routes share Qwen3-VL-4B-Instruct with short-answer/rationale prompts capped at 64/1,024 tokens. Visual-JEV uses Qwen features and the 27B receiver. Each retains its pixel policy; this is a system comparison, not a capacity-matched decoder ablation. Invalid outputs count as errors.

\begin{table*}[tp]
\centering\small
\setlength{\tabcolsep}{4pt}
\caption{Complete matched-question accuracy and latency. Visual-JEV input positions include all serial candidate passes.}
\label{tab:efficiency-qwen-matched}
\sbox{\vjSupplementTableBox}{%
\begin{tabular}{@{}lrrrrrr@{}}
\toprule
 & & \multicolumn{3}{c}{End-to-end latency (s) $\downarrow$} & \multicolumn{2}{c}{Mean tokens / positions} \\
\cmidrule(lr){3-5}\cmidrule(l){6-7}
System & Accuracy (\%) $\uparrow$ & Mean & P50 & P95 & Generated & Input \\
\midrule
Qwen3-VL-4B, short answer & 76.00 & \textbf{0.176} & \textbf{0.157} & \textbf{0.262} & 2.40 & 245.7 \\
Qwen3-VL-4B, explicit rationale & 73.27 & 9.826 & 6.078 & 27.935 & 359.47 & 269.7 \\
Visual-JEV, Qwen vision + Open-Jev 27B & \textbf{87.40} & 0.846 & 0.806 & 1.344 & \textbf{0.00} & 639.2 \\
\bottomrule
\end{tabular}
}
\ifdim\wd\vjSupplementTableBox>\textwidth
\resizebox{\textwidth}{!}{\usebox{\vjSupplementTableBox}}%
\else\usebox{\vjSupplementTableBox}\fi
\end{table*}

\begin{table*}[tp]
\centering\small
\setlength{\tabcolsep}{4pt}
\caption{Per-dataset accuracy and mean latency on identical questions. Speedup divides rationale time by Visual-JEV time.}
\label{tab:efficiency-qwen-by-dataset}
\sbox{\vjSupplementTableBox}{%
\begin{tabular}{@{}lrrrrrr@{}}
\toprule
 & & \multicolumn{2}{c}{Accuracy (\%) $\uparrow$} & \multicolumn{2}{c}{Mean latency (s) $\downarrow$} & \\
\cmidrule(lr){3-4}\cmidrule(lr){5-6}
Dataset & $N$ & Rationale & Visual-JEV & Rationale & Visual-JEV & Speedup \\
\midrule
A-OKVQA & 1,145 & 85.59 & 85.59 & 7.491 & 1.188 & 6.30$\times$ \\
ScienceQA & 4,241 & 91.02 & 93.30 & 8.114 & 0.749 & 10.83$\times$ \\
IconQA text-choice & 6,316 & 85.64 & 93.84 & 6.879 & 0.838 & 8.21$\times$ \\
IconQA image-choice & 11,535 & 58.69 & 82.62 & 11.792 & 0.770 & 15.32$\times$ \\
AI2D & 3,088 & 73.51 & 84.65 & 11.724 & 1.155 & 10.15$\times$ \\
\bottomrule
\end{tabular}
}
\ifdim\wd\vjSupplementTableBox>\textwidth
\resizebox{\textwidth}{!}{\usebox{\vjSupplementTableBox}}%
\else\usebox{\vjSupplementTableBox}\fi
\end{table*}

\begin{table}[htbp]
\centering\small
\setlength{\tabcolsep}{4pt}
\caption{Latency by realized rationale length and supplied candidate count. Length groups compare identical UIDs across systems.}
\label{tab:efficiency-length}
\sbox{\vjSupplementTableBox}{%
\begin{tabular}{@{}rrrrr@{}}
\toprule
Tokens & $N$ & Rationale (s) & Visual-JEV (s) & Ratio \\
\midrule
33--64 & 12 & 1.671 & 0.608 & 2.75$\times$ \\
65--128 & 2,831 & 3.133 & 0.770 & 4.07$\times$ \\
129--256 & 13,180 & 5.175 & 0.833 & 6.21$\times$ \\
257--512 & 5,107 & 8.981 & 0.943 & 9.53$\times$ \\
513--1024 & 5,195 & 26.122 & 0.828 & 31.54$\times$ \\
\bottomrule
\end{tabular}
}
\ifdim\wd\vjSupplementTableBox>\columnwidth
\resizebox{\columnwidth}{!}{\usebox{\vjSupplementTableBox}}%
\else\usebox{\vjSupplementTableBox}\fi
\par\smallskip
\begin{tabular}{@{}rrrr@{}}
\toprule
Candidates & $N$ & Scoring (s) & End-to-end (s) \\
\midrule
2 & 11,748 & 0.543 & 0.571 \\
3 & 5,490 & 0.819 & 0.851 \\
4 & 7,314 & 1.111 & 1.152 \\
5 & 1,773 & 1.363 & 1.399 \\
\bottomrule
\end{tabular}
\end{table}

The $11.61\times$ aggregate speedup is the ratio of mean latencies, 9.826/0.846, not the average per-question ratio. Short-answer generation is faster than serial scoring. On 18,118 items both rationales and Visual-JEV answer correctly, means are 6.055 and 0.860\,s. The shortest length bin has 12 items; candidate count and content vary together, so curves are descriptive group means.

Candidate scoring occupies 95.1--97.4\% of total time across candidate-count groups. All other measured work, including image loading, preprocessing, encoding and bridging, takes about 28--41\,ms; this residual does not isolate the adapter. On 26,112 questions bracketed by single-worker snapshots for all routes, rationales remain 11.62 times slower. Snapshots sample occupancy every 64 items.

\subsection{Output-length groups and repeated candidate input}
Table~\ref{tab:efficiency-qwen-by-dataset} reports timing by dataset. Figure~\ref{fig:vjev-efficiency-overview} compares overall accuracy and latency, latency by rationale length, and candidate-scoring cost.

At 65--128 rationale tokens, each route answered 79 questions correctly that the other missed. The longest output group contains most unparseable rationale responses. Candidate count and question content vary together across the timing groups. In the separate 24-question cached-vision control, serial scalar scoring and one-pass LM-option scoring processed an average of 774.96 and 225.21 input positions per question, respectively, over three interleaved repeats.

\subsection{Pilot timing protocol and device-occupancy check}
The timing cohort contains two image-bearing questions per task (ten unique UIDs) from the common pilot, with identical candidate sets for all twelve systems. ScienceQA timing is image-only. A warmup precedes three measured repeats; repeated measurements are not independent questions. Model loading is reported separately. End-to-end wall timing includes image decoding, processor work, feature extraction, bridge/scoring or native generation, transfers and instrumentation. CUDA is synchronized at stage boundaries. We record GPU slot, actual input tensor shapes and peak allocated memory; filesystem cache is warm. Default native pixel policies and preserved external recipes are retained, so this is a deployed-system comparison, not an equal-resolution encoder study. Table~\ref{tab:efficiency-measured} reports the synchronized results for all twelve routes. Figure~\ref{fig:vjev-efficiency-overview} reports the larger same-question system comparison.

\noindent\textbf{Device-snapshot sensitivity.} During the larger run, the worker records active GPU processes every 64 questions. In the subset of 26,112 common Qwen questions bracketed by single-worker snapshots for all three routes, the explicit rationale route takes 11.62$\times$ as long as Visual-JEV. This is a spot-check sensitivity analysis. The snapshots describe sampled device occupancy.

%
%

\subsection{Input accounting and instrumented processing costs}\label{sec:historical-efficiency}
JEV eliminates autoregressive answer decoding: generated answer tokens are zero. The returned scores or JSON serialization are application outputs, not a model continuation. The serial configuration in the full-split timing study executes one full language sequence per candidate, sharing extracted image features but no prefix KV cache. For full candidate prompt length $L_k$ and bridged visual length $N_v$,
\begin{equation}
 \begin{aligned}
  N_{\mathrm{processed}}&=\sum_{k=1}^{K}L_k,\\
  N_{\mathrm{visual,processed}}&=KN_v.
 \end{aligned}
 \label{eq:historical-token-cost}
\end{equation}
Unique image tokens and repeated downstream processing are separate quantities. Zero answer decoding does not establish lower total input work or latency against a minimal option-letter baseline.

A quality--cost evaluation should distinguish direct option-letter generation, structured probability output and explicit reasoning, with the reasoning setting and actual token counts recorded for each route. The completed timing table below measures the direct-answer comparator. It does not measure a reasoning-enabled baseline.

An exact processor audit on the timing cohort already establishes the input counts (Table~\ref{tab:tokens-measured}). The preserved JEV interface processes 688.8 input positions per question on average, including all candidate passes. Native LLaVA and InternVL process 2,232.0 and 2,253.4 positions, respectively; JEV therefore uses about 69\% fewer input positions for these deployed pipelines. Native Qwen processes only 223.3 positions, so the JEV route instead processes 3.085 times as many. Much of this variation comes from native pixel policies and repeated candidate prefixes. These counts separate genuine input reductions from the universal removal of answer decoding; they do not establish a latency advantage; the completed benchmark below measures that cost.

The completed frozen-model benchmark uses ten identical image-bearing questions and three timed repeats, excluding warmup and model loading. CUDA synchronization bounds each stage; measured wall time includes instrumentation. JEV generates zero continuation tokens, compared with 2.3/2.2/2.8 tokens for native LLaVA/InternVL/Qwen. However, the preserved serial JEV paths are slower: mean end-to-end latency ranges from 427.6 to 479.2 ms for 9B and from 839.7 to 887.5 ms for 27B, compared with 285.4--419.0 ms for the three native generative models. SigLIP2 matching takes 15.1 ms and performs a different task. Different pixel budgets and language-model sizes remain part of these system-level comparisons. Token savings on some routes therefore do not establish an end-to-end speed advantage.


\begin{table*}[tp]
\centering\small
\setlength{\tabcolsep}{4pt}
\caption{Token accounting for a single image and $K$ candidates. $N_v$ is the bridged visual-token count, $L_k$ a full candidate prompt including the image, $L_{\rm joint}$ a native joint-choice prompt, and $R$ the generated continuation length. These are implementation identities; numerical workload measurements are reported separately.}
\label{tab:token-accounting}
\sbox{\vjSupplementTableBox}{%
\begin{tabular}{@{}lcccp{.28\textwidth}@{}}\toprule
Readout & Image extraction & Processed LM input & Generated tokens & Candidate processing\\\midrule
Native generative VLM & Once per request & $L_{\rm joint}$ & $R$ & All choices in one prompt\\
External vision + JEV & Once per request & $\sum_{k=1}^K L_k$ & $0$ & $K$ separate full sequence passes\\
SigLIP2 matching & Once per request & No LM sequence & $0$ & $K$ text-encoder inputs\\
\bottomrule
\end{tabular}
}
\ifdim\wd\vjSupplementTableBox>\textwidth
\resizebox{\textwidth}{!}{\usebox{\vjSupplementTableBox}}%
\else\usebox{\vjSupplementTableBox}\fi

\end{table*}
\begin{table*}[tp]
\centering\small
\setlength{\tabcolsep}{4pt}
\caption{Exact CPU processor/tokenizer counts on identical image-bearing inputs. Means per question; JEV inputs sum all candidate sequences. Native processor defaults and selected external recipes are retained. Different tokenizers and pixel budgets prevent interpreting these counts as FLOPs. Generated answer tokens are zero for JEV; measured native continuation lengths and latency are reported in Table~\ref{tab:efficiency-measured}.}
\label{tab:tokens-measured}
\sbox{\vjSupplementTableBox}{%
\begin{tabular}{@{}lrrrr@{}}\toprule
External visual model & Native input & JEV9B input & JEV27B input & JEV/native input ratio\\\midrule
LLaVA-OneVision & 2232.0 & 688.8 & 688.8 & 0.309\\
InternVL3.5 & 2253.4 & 688.8 & 688.8 & 0.306\\
Qwen3-VL & 223.3 & 688.8 & 688.8 & 3.085\\
SigLIP2 matching & 192.0$^*$ & 688.8 & 688.8 & --\\\bottomrule
\end{tabular}
}
\ifdim\wd\vjSupplementTableBox>\textwidth
\resizebox{\textwidth}{!}{\usebox{\vjSupplementTableBox}}%
\else\usebox{\vjSupplementTableBox}\fi
\par\smallskip\begin{minipage}{\textwidth}\footnotesize
$^*$SigLIP2's padded text-encoder positions are distinct from its 196 image patch tokens. The ten-question cohort contains two image-bearing items per task. The shared receiver grid averages 154.8 unique visual tokens and 520.0 visual positions processed across candidates; per-question grids and candidate counts are retained in the records.
\end{minipage}

\end{table*}
\begin{table*}[tp]
\centering\small
\setlength{\tabcolsep}{4pt}
\caption{Completed processing-cost measurements on ten identical image-bearing questions, with three timed repeats after warmup and loading excluded. Times include synchronized stage instrumentation. JEV inputs sum all full candidate passes (mean $K=3$). Native processor pixel policies differ from preserved bridge policies; SigLIP2 matching is not generative QA.}
\label{tab:efficiency-measured}
\sbox{\vjSupplementTableBox}{%
\begin{tabular}{@{}llrrrr@{}}\toprule
Visual encoder & Readout & Input positions & Generated tokens & Mean E2E (ms) & Peak GPU (GiB)\\\midrule
LLaVA-OneVision & Native & 2232.0 & 2.3 & 296.1 & 3.36 \\
LLaVA-OneVision & Visual-JEV 9B & 688.8 & 0.0 & 479.2 & 18.03 \\
LLaVA-OneVision & Visual-JEV 27B & 688.8 & 0.0 & 887.5 & 51.03 \\
InternVL3.5 & Native & 2253.4 & 2.2 & 419.0 & 4.22 \\
InternVL3.5 & Visual-JEV 9B & 688.8 & 0.0 & 444.1 & 17.89 \\
InternVL3.5 & Visual-JEV 27B & 688.8 & 0.0 & 841.8 & 50.90 \\
Qwen3-VL & Native & 223.3 & 2.8 & 285.4 & 8.60 \\
Qwen3-VL & Visual-JEV 9B & 688.8 & 0.0 & 442.9 & 16.70 \\
Qwen3-VL & Visual-JEV 27B & 688.8 & 0.0 & 849.6 & 49.67 \\
SigLIP2 & Matching & 192.0 & 0.0 & 15.1 & 0.75 \\
SigLIP2 & Visual-JEV 9B & 688.8 & 0.0 & 427.6 & 16.47 \\
SigLIP2 & Visual-JEV 27B & 688.8 & 0.0 & 839.7 & 49.51 \\
\bottomrule\end{tabular}
}
\ifdim\wd\vjSupplementTableBox>\textwidth
\resizebox{\textwidth}{!}{\usebox{\vjSupplementTableBox}}%
\else\usebox{\vjSupplementTableBox}\fi

\end{table*}

\subsection{Readouts at identical hidden states}\label{sec:matched-readout-state}
We compare the released scalar head with the original base LM vocabulary readout on the 179 image-bearing questions of the batching cohort. For each visual route, both readouts receive the last hidden state of each identical released candidate prompt. The LM readout subtracts the logit of the single token \texttt{No} from that of \texttt{Yes} using the original two vocabulary rows. We normalize over candidates for each readout. The comparison shares the frozen 27B backbone, LoRA, positional indices, and the candidate-conditioned forward pass. The earlier comparison with one joint LM-option prompt uses a different readout protocol (Table~\ref{tab:receiver-controls}).

At $T=1$, scalar and LM accuracy are both 89.39\% with native vision. With Qwen features, scalar and LM accuracy are 88.27\% and 89.39\%. The scalar-minus-LM paired accuracy difference is $-1.12$ pp (95\% cluster-bootstrap CI $[-2.79,0.00]$). Raw top-label ECE is 5.81\% and 6.25\% with native vision and 4.37\% and 3.06\% with external vision, using 15 equal-width bins. Applying the released scalar temperature yields ECE of 14.37\% and 15.23\% on the native and external routes. In the external route, the mean shared forward pass takes 438.25 ms, and the scalar and two-row LM operations take 0.064 and 0.046 ms, respectively, including synchronization. This comparison measures the effect of changing the head after the same candidate-conditioned computation. The \href{https://huggingface.co/ZefanCai/Open-Jev-27B-v1.1}{27B release} reports fitting its scalar temperature on 512 calibration rows from the source decision benchmark. We apply that temperature without refitting on our visual evaluation. Positive temperature scaling preserves score order. The pooled ECE values describe this cohort and depend on its task mixture and confidence bins.

\subsection{Matched-capacity Qwen3-VL-4B control}\label{sec:matched-four-billion}
We compare two non-generative readouts on the same frozen Qwen3-VL-4B-Instruct vision and language backbone. Both receive the image, question, and complete ordered choice list. The joint route reads the vocabulary logits of option letters after one prompt. The per-candidate route adds the proposed answer to each prompt and uses the corresponding Yes-minus-No logit. Both reuse the native vision and DeepStack features. For candidate $i$, the readout uses the last hidden state $h_i$ and the relevant vocabulary row or row difference $w_i$. A learned scale $\delta$ changes its score to $\sum_j(1+\delta_j)h_{ij}w_{ij}$. The joint route shares its hidden state across choices. Each route fits exactly 2,560 trainable scales from zero, with 64 AdamW steps on the same 256 labels in the same order. We confirm the reused-image hidden states against the original processor and model forward before training.

Both routes reach 100.00\% on the 120 procedural images and 77.50\% on VSR. The paired overall accuracy difference is 0.00 pp (95\% CI $[-2.50,2.50]$). Compared with the joint route, per-candidate scoring gains three answers and loses three. Raw top-label ECE is 8.13\% and 9.40\%, respectively. This auxiliary control isolates the comparison of two readout designs at fixed capacity and training budget on 4B. The released 27B checkpoint and its external vision interfaces are evaluated separately.
\begin{table}[htbp]
\centering\small
\setlength{\tabcolsep}{4pt}
\caption{Same-capacity readout control on the 200 locked questions. The mean time includes image preprocessing and both vision and language inference after image loading.}
\label{tab:matched-four-billion}
\sbox{\vjSupplementTableBox}{%
\begin{tabular}{@{}lrrrr@{}}
\toprule
Readout & Acc. (\%) & Mean ms & P95 ms & Positions \\
\midrule
Joint letters & 91.00 & 53.97 & 58.79 & 247.59 \\
Per-candidate & 91.00 & 85.90 & 90.95 & 520.90 \\
\bottomrule
\end{tabular}
}
\ifdim\wd\vjSupplementTableBox>\columnwidth
\resizebox{\columnwidth}{!}{\usebox{\vjSupplementTableBox}}%
\else\usebox{\vjSupplementTableBox}\fi

\end{table}

\subsection{Additional different-prompt readout screen}
Using the same frozen 27B backbone and released LoRA, scalar scoring achieved 92.50/79.17/82.92/82.92\% for Qwen/SigLIP2/LLaVA/InternVL interfaces; pretrained LM option-row readout achieved 91.67/77.92/82.08/82.08\%. The native-vision scalar and LM-option results were 91.67 and 93.33\%. The prompts differ between readouts, so this is not a head-only causal ablation. The 0.83--1.25 pp external scalar advantage cannot explain the full system advantage over each small source model's own generation baseline.
\begin{table*}[tp]
\centering\small
\setlength{\tabcolsep}{4pt}
\caption{Same-receiver readout control on the reserved development screen. Accuracy uses 240 common items. Timings use 24 common image-bearing items with three alternating repetitions and cached visual features; they measure scoring only. Scalar and LM-option prompts differ. Both routes generate zero continuation tokens. Native-vision scalar/LM accuracy is 91.67/93.33\%.}
\label{tab:receiver-controls}
\sbox{\vjSupplementTableBox}{%
\begin{tabular}{@{}lrrrrr@{}}\toprule
External encoder & Scalar (\%) & LM option (\%) & Difference (pp) & Scalar (ms) & LM option (ms)\\
\midrule
Qwen & 92.50 & 91.67 & 0.83 & 1078.2 & 311.6\\
SigLIP2 & 79.17 & 77.92 & 1.25 & 1094.7 & 317.2\\
LLaVA & 82.92 & 82.08 & 0.83 & 1098.1 & 317.6\\
InternVL & 82.92 & 82.08 & 0.83 & 1058.7 & 305.8\\
\bottomrule\end{tabular}
}
\ifdim\wd\vjSupplementTableBox>\textwidth
\resizebox{\textwidth}{!}{\usebox{\vjSupplementTableBox}}%
\else\usebox{\vjSupplementTableBox}\fi

\end{table*}
On 24 common items with three alternating, synchronized repetitions, cached-feature scalar scoring averaged 1,058.7--1,098.1 ms and one-pass LM-option scoring 305.8--317.6 ms across encoders. Both produced zero continuation tokens. Scalar scoring processed 774.96 cumulative input positions versus 225.21 for the LM-option route, reflecting repeated candidate passes. These measurements exclude source encoding and do not support an end-to-end acceleration claim or a comparison to proprietary Jev deployments. Zero continuation tokens alone do not imply lower total input computation.

\subsection{Candidate batching at fixed checkpoints}\label{sec:candidate-batching}
We selected 40 questions per task by UID hash from the five full evaluation splits, excluding the fixed-weight LLaVA cohort. Each serial and batched pair used the same Qwen visual features, interface checkpoint, prompts, and positional indices. Within a question, we grouped candidates by exact sequence length. The batched route uses neither padding nor prefix caching. We synchronized CUDA on H100 80\,GB GPUs, alternated timing order across questions, and included input preparation. Table~\ref{tab:candidate-batching} reports the 179 image-bearing items, where both routes share the same timed prompt preparation. Predictions agreed on all 200 questions within each receiver size. Maximum absolute score differences over the 200 questions were 0.203 for 9B and 0.534 for 27B. The tested routes use separate fitted 9B and 27B interfaces.

\noindent\textbf{Probability stability.} Across all 200 questions, subtracting the mean score within each candidate set gives maximum absolute serial-to-batch score differences of 0.150 (9B) and 0.485 (27B). At $T=1$, maximum absolute single-candidate probability changes are 2.90 and 6.55 pp, and mean $\mathrm{KL}(p_{\mathrm{serial}}\Vert p_{\mathrm{batch}})$ is $6.13\times10^{-5}$ and $3.51\times10^{-4}$ nats, respectively. Top-label ECE with 15 equal-width confidence bins changes from 8.53\% to 9.00\% for 9B and from 4.74\% to 3.86\% for 27B. At the published temperatures ($T=1.897$ for 9B and $T=2.534$ for 27B), the maximum candidate probability changes are 1.49 and 6.90 pp. The largest 27B change at both temperatures occurs on an IconQA image-choice item (ID 65772), with three prompts of 224 input positions each and a serial top-two score margin of 2.274. Both routes choose the same distractor. At $T=1$, its probability changes from 86.91\% to 93.46\%. The two routes use the same BF16 backbone and FP32 scalar head. Precision was held fixed across routes.

We resample image or question clusters within each task, pairing the two routes and using 10,000 bootstrap replicates. For batched minus serial ECE, the 95\% intervals at $T=1$ are $[-1.13,2.27]$ pp for 9B and $[-2.06,1.06]$ pp for 27B. At the published temperatures, ECE changes from 3.55\% to 4.20\% and from 17.03\% to 16.54\%, respectively, with intervals $[-0.57,1.71]$ and $[-1.23,0.49]$ pp. The intervals cover zero for both receivers at both temperatures.

Sequential throughput rose from 1.93 to 3.89 questions/s for 9B and from 1.01 to 2.13 questions/s for 27B. On 27B, mean latency fell by 41.9\% for two candidates ($N=38$) and 52.5\% for four ($N=104$). Peak CUDA allocation across the paired runs was 16.89 and 50.03 GiB, respectively. These timings measure how much batching removes within each frozen route. The full-split comparison with generated answers uses the original serial configuration.

\begin{table}[htbp]
\centering\small
\setlength{\tabcolsep}{4pt}
\caption{Accuracy and end-to-end latency on 179 common image-bearing questions. All routes generate zero answer tokens and process the same 812.1 mean input positions.}
\label{tab:candidate-batching}
\sbox{\vjSupplementTableBox}{%
\begin{tabular}{@{}llrrrr@{}}
\toprule
Size & Scoring & Acc.\ (\%) & Mean (ms) & P50 & P95 \\
\midrule
9B & Serial  & 77.09 & 517.8 & 580.9 & 663.8 \\
9B & Batched & 77.09 & 256.9 & 198.8 & 470.8 \\
27B & Serial & 88.27 & 987.6 & 1117.7 & 1272.5 \\
27B & Batched & 88.27 & 469.7 & 375.6 & 887.9 \\
\bottomrule
\end{tabular}
}
\ifdim\wd\vjSupplementTableBox>\columnwidth
\resizebox{\columnwidth}{!}{\usebox{\vjSupplementTableBox}}%
\else\usebox{\vjSupplementTableBox}\fi

\end{table}

\subsection{Shared-prefix cache at fixed checkpoints}\label{sec:prefix-cache}
On a prespecified 40-question subset of the timing cohort, we reused the common candidate prefix only where both input IDs and multimodal positions matched. We branched the full attention KV cache and the convolutional and recurrent states for each suffix. Timing includes cache copying, suffix passes, and input preparation. Cache and serial routes agreed on every decision for both checkpoints. Maximum absolute score differences were 0.139 for 9B and 0.246 for 27B.

With the installed PyTorch linear-attention fallback, the tested cache reduces processed input positions by 63.8\%, but mean end-to-end latency rises by 20.9\% for 9B and 23.2\% for 27B. Equal-length candidate batching reduces latency in our implementation (Table~\ref{tab:candidate-batching}).

\begin{table}[htbp]
\centering\small
\setlength{\tabcolsep}{4pt}
\caption{End-to-end latency and peak CUDA allocation for prefix reuse. All models generate zero answer tokens. The mean number of input positions falls from 734.8 to 266.1.}
\label{tab:prefix-cache}
\sbox{\vjSupplementTableBox}{%
\begin{tabular}{@{}llrrrr@{}}
\toprule
Size & Scoring & Mean (ms) & P50 & P95 & GiB \\
\midrule
9B & Serial & 519.8 & 593.6 & 697.0 & 16.61 \\
9B & Cached & 628.4 & 703.9 & 817.3 & 16.64 \\
27B & Serial & 975.6 & 1128.9 & 1339.1 & 49.63 \\
27B & Cached & 1202.0 & 1370.7 & 1619.9 & 49.80 \\
\bottomrule
\end{tabular}
}
\ifdim\wd\vjSupplementTableBox>\columnwidth
\resizebox{\columnwidth}{!}{\usebox{\vjSupplementTableBox}}%
\else\usebox{\vjSupplementTableBox}\fi

\end{table}

\subsection{Visual substitution and input work}\label{sec:fixed-capacity-timing}
On 35 image-bearing cache-cohort items, native and external Qwen vision share 27B weights, candidates, positions and serial scoring. Both towers are resident; warm timing order alternates. Mean total times are 1.000/1.008\,s, with mean scoring 0.966\,s for both to three decimals. This isolates visual-route substitution in that cohort.

Zero generated answer tokens do not mean zero input work. Serial candidate lengths $L_k$ and $N_v$ visual slots require $\sum_{k=1}^{K}L_k$ input positions and $KN_v$ repeated visual positions. In the earlier ten-question, three-repeat pilot, external serial paths take 427.6--479.2\,ms for 9B and 839.7--887.5\,ms for 27B, versus 285.4--419.0\,ms for short-answer source models. These pilot measurements are not pooled with full timing.

\section{Additional Interface-Training Controls}\label{sec:completed-controls}

\subsection{Fixed-budget alignment controls}\label{sec:alignment-controls}
Two fixed-budget studies test whether candidate supervision can improve A-OKVQA, where Qwen--27B's full-split gain over its source is small. Across four encoders and both receiver sizes, the 24-condition gradient-combination study yields no A-OKVQA gain after locked selection. The 27B feature-MSE, output-KL, and score-Jacobian controls also fall short of the prespecified expansion gate. The training budgets, per-task results, and screened-out follow-ups are reported in Secs.~\ref{sec:additional-screens} and~\ref{sec:completed-controls}.

We completed two additional fixed-budget studies without changing the locked complete-split interfaces or their reported results. The earlier study ran 24 conditions (four encoders, two receivers, three gradient-combination arms), each with 1,024 unique training items and 256 Adam updates. None improved A-OKVQA on the matched development screen after the preregistered selection; all eight conditional confirmations were screened out.

The second study compared three additional anchors under a common supervised and trusted-teacher decision objective. For native image embeddings $U$, external-interface embeddings $Z$, centered native score Jacobian $J_U$ and native probabilities $p$, the sensitivity anchor was
\begin{equation}
\begin{aligned}
 \delta&=J_U(Z-U),\\
 \mathcal L_{\mathrm{sens}}&=\frac12\sum_k p_k
 \left(\delta_k-\sum_jp_j\delta_j\right)^2.
\end{aligned}
\end{equation}
The teacher and Jacobian were detached. The two alternatives used normalized feature MSE or additional output KL. Every arm retained the same cross-entropy and trusted native-teacher KL; all receiving weights and source encoders were frozen. This local quadratic is a tested candidate constraint, not a claimed new approximation theorem. Each condition used 256 unique training items, 64 updates of batch four, learning rate $10^{-5}$, and the same item order within encoder. Selection used 128 separate items.

The reserved screen contains 80 image-bearing items each from A-OKVQA, ScienceQA and IconQA text. UID, exact RGB pixels and question--candidate signatures were excluded from known bridge-training and selection cohorts. These items originate from historical training populations; earlier V3/base exposure and perceptual near-duplicates are unresolved. They are not a new project-wide blind test. Table~\ref{tab:completed-anchor-controls} reports the fixed final budget, separately from selection results. The selected steps for MSE/KL/sensitivity were Qwen 32/48/16, SigLIP2 64/64/64, LLaVA 32/64/0 and InternVL 64/48/64. LLaVA's selected sensitivity condition therefore retained its initial interface.

No encoder met the prespecified A-OKVQA expansion gate against both controls and its parent. The second study completed all 22 mandatory jobs; its 28 conditional confirmation/9B tasks were not executed. This is absence of the required gain in the tested setting, not evidence that the constraint cannot work under any configuration. We did not extend training or retune the gate. Serialized optimizers show all 38 training jobs reached their fixed 64/256 updates with the expected unique-item counts. Native-feature identity, direct versus serial input gradients, candidate permutation and frozen receiving weights passed the recorded runtime gates. CPU record and checkpoint checks independently verified labels, candidates, cluster IDs and accuracy; they do not constitute an independent GPU replication.
\begin{table*}[tp]
\centering\small
\setlength{\tabcolsep}{4pt}
\caption{Completed 27B anchor controls on the reserved development screen. All trained rows report the final 64 updates, not a test-selected checkpoint. Each task has 80 items. Parent denotes the locked starting interface.}
\label{tab:completed-anchor-controls}
\sbox{\vjSupplementTableBox}{%
\begin{tabular}{@{}llrrrr@{}}
\toprule
Encoder & Additional anchor & A-OKVQA & ScienceQA image & IconQA text & Overall\\
\midrule
Qwen & Parent & 87.50 & 97.50 & 92.50 & 92.50 \\
Qwen & MSE & 86.25 & 96.25 & 93.75 & 92.08 \\
Qwen & Output KL & 87.50 & 97.50 & 93.75 & 92.92 \\
Qwen & Jacobian--Fisher & 87.50 & 96.25 & 95.00 & 92.92 \\
SigLIP2 & Parent & 81.25 & 87.50 & 68.75 & 79.17 \\
SigLIP2 & MSE & 81.25 & 90.00 & 68.75 & 80.00 \\
SigLIP2 & Output KL & 80.00 & 90.00 & 70.00 & 80.00 \\
SigLIP2 & Jacobian--Fisher & 81.25 & 91.25 & 68.75 & 80.42 \\
LLaVA & Parent & 80.00 & 92.50 & 76.25 & 82.92 \\
LLaVA & MSE & 78.75 & 93.75 & 78.75 & 83.75 \\
LLaVA & Output KL & 78.75 & 93.75 & 78.75 & 83.75 \\
LLaVA & Jacobian--Fisher & 78.75 & 95.00 & 80.00 & 84.58 \\
InternVL & Parent & 73.75 & 95.00 & 80.00 & 82.92 \\
InternVL & MSE & 73.75 & 91.25 & 86.25 & 83.75 \\
InternVL & Output KL & 73.75 & 93.75 & 90.00 & 85.83 \\
InternVL & Jacobian--Fisher & 73.75 & 92.50 & 86.25 & 84.17 \\
\bottomrule
\end{tabular}
}
\ifdim\wd\vjSupplementTableBox>\textwidth
\resizebox{\textwidth}{!}{\usebox{\vjSupplementTableBox}}%
\else\usebox{\vjSupplementTableBox}\fi

\end{table*}

\label{sec:additional-screens}
\subsection{A decision-loss change does not resolve A-OKVQA}

A separate screen compares the original objective with DKD at fixed model, initialization, sampling order and budget: 512 unique TRAIN questions, 128 updates with batch four, a 64-question TRAIN selection holdout, and 200 common evaluation questions (40/task). Both arms retain feature anchors. DKD uses target/non-target weights 1/8, temperature four and 16-update warmup.

Neither objective improves A-OKVQA over its parent for any encoder: Qwen, LLaVA, InternVL and SigLIP2 remain at 80.0/77.5/70.0/80.0\%. Qwen's control reaches 84.0\% overall versus DKD's 83.5\%; no encoder shows a DKD advantage. All predefined expansion gates fail. Changing distribution-matching loss alone is therefore insufficient under this budget. Loss reduction is not evidence that the correct answer has overtaken competing candidates.

\begin{table*}[tp]
\centering\small
\setlength{\tabcolsep}{4pt}
\caption{Same-budget decision-objective screen with frozen JEV27B and trainable original bridges. Accuracy (\%) on the same development cohort. Feature anchors are retained in both arms. All four encoders have identical A-OKVQA accuracy across the two objectives; the predefined expansion gate was not met.}
\label{tab:loss-screen}
\sbox{\vjSupplementTableBox}{%
\begin{tabular}{@{}llrrrrrr@{}}\toprule
Encoder & Decision objective & A-OKVQA & ScienceQA & IconQA text & IconQA image & AI2D & Overall\\\midrule
Qwen3-VL & CE+trusted KL & 80.00 & 92.50 & 92.50 & 77.50 & 77.50 & 84.00 \\
Qwen3-VL & DKD & 80.00 & 92.50 & 90.00 & 75.00 & 80.00 & 83.50 \\
\midrule
LLaVA-OneVision & CE+trusted KL & 77.50 & 90.00 & 75.00 & 65.00 & 75.00 & 76.50 \\
LLaVA-OneVision & DKD & 77.50 & 90.00 & 75.00 & 65.00 & 75.00 & 76.50 \\
\midrule
InternVL3.5 & CE+trusted KL & 70.00 & 87.50 & 75.00 & 65.00 & 80.00 & 75.50 \\
InternVL3.5 & DKD & 70.00 & 87.50 & 75.00 & 62.50 & 77.50 & 74.50 \\
\midrule
SigLIP2 & CE+trusted KL & 80.00 & 95.00 & 70.00 & 52.50 & 77.50 & 75.00 \\
SigLIP2 & DKD & 80.00 & 92.50 & 70.00 & 55.00 & 75.00 & 74.50 \\
\bottomrule\end{tabular}
}
\ifdim\wd\vjSupplementTableBox>\textwidth
\resizebox{\textwidth}{!}{\usebox{\vjSupplementTableBox}}%
\else\usebox{\vjSupplementTableBox}\fi

\end{table*}

\subsection{Question conditioning and objective conflict}
A parameter-matched follow-up freezes each selected parent bridge and trains only a rank-64 static or question-conditioned residual. Both use the same 256 unique TRAIN examples, 64 Adam updates, a disjoint 64-question TRAIN selection holdout and unchanged losses. On the common 200-question development screen, static residuals change overall accuracy from 76.0 to 77.5\% for LLaVA, 74.5 to 76.5\% for InternVL and 75.5 to 76.5\% for SigLIP2; Qwen remains at 82.5\%. The respective question-conditioned outcomes are 76.0, 74.0, 75.5 and 82.0\%. No question-conditioned arm improves A-OKVQA; all expansion gates fail. Conditional 9B and confirmation branches are therefore unexecuted, rather than successful replications.

A separate diagnostic uses four TRAIN examples per task and encoder. Feature-anchor and decision parameter gradients conflict on 4/12, 6/12, 7/12 and 4/12 probes for Qwen, LLaVA, InternVL and SigLIP2, respectively. These probes motivated the completed matched intervention reported in Sec.~\ref{sec:completed-controls}; they do not establish the dominant cause of the accuracy gap.

\clearpage
\endgroup